\pdfoutput=1
\documentclass[a4paper,fleqn]{cas-sc}

\usepackage[numbers]{natbib}
\usepackage{amsmath,amssymb}
\usepackage{booktabs}
\usepackage{subcaption}
\usepackage{float}
\usepackage{placeins}
\usepackage{needspace}
\usepackage{graphicx}
\usepackage{multirow}
\usepackage{bm}
\usepackage{algorithm}
\usepackage{algpseudocode}
\algrenewcommand\algorithmicrequire{\textbf{Input:}}
\algrenewcommand\algorithmicensure{\textbf{Output:}}

\ExplSyntaxOn
\cs_gset:Npn \__first_footerline:
{
  \group_begin:
  \small
  \sffamily
  \ifnum\theblind>0\relax
  \else
    \__short_authors: :~
  \fi
  { \rmfamily \itshape Preprint }
  \group_end:
}
\ExplSyntaxOff

\begin{document}
\def\floatpagepagefraction{1}
\def\textpagefraction{.001}
\shorttitle{GPU-Accelerated Differentiable Wake Modeling and RL-WakeX Framework}
\shortauthors{Guodan Dong et~al.}

\title[mode = title]{GPU-Accelerated Differentiable Wake Modeling and Reinforcement Learning-Guided Multi-Objective Layout Optimization for Floating Offshore Wind Farms}

\author[1,2]{Guodan Dong}[style=chinese, orcid=0000-0001-8488-8294]
\ead{gd.dong@hhu.edu.cn}
\credit{Conceptualization, Methodology, Software, Validation, Writing -- original draft}

\affiliation[1]{organization={College of Renewable Energy, Hohai University},
                city={Changzhou},
                postcode={213200},
                country={China}}
\affiliation[2]{organization={National Technology Innovation Center for Wind Power, Hohai University},
                city={Changzhou},
                postcode={213200},
                country={China}}
\affiliation[3]{organization={College of Electrical, Energy and Power Engineering, Yangzhou University},
                city={Yangzhou},
                postcode={225127},
                country={China}}

\author[1]{Jianhua Qin}[style=chinese, orcid=0000-0002-9932-400X]
\cormark[1]
\ead{J.Qin@hhu.edu.cn}
\cortext[cor1]{Corresponding author}
\credit{Methodology, Software, Writing -- review \& editing}

\author[1,2]{Chang Xu}[style=chinese]
\credit{Supervision, Funding acquisition, Writing -- review \& editing}

\author[3]{Wenzhong Shen}[style=chinese]
\credit{Supervision, Methodology, Writing -- review \& editing}

\begin{abstract}
Planning floating offshore wind farms requires jointly optimizing annual energy production, balance of system (BoS) cost, and damage equivalent load (DEL) under mooring and site constraints. However, existing wake solvers are CPU-bound without differentiable floating coupling, discrete cable routing blocks gradients, and evolutionary algorithms converge slowly in high dimensions. This study develops a GPU-accelerated differentiable floating wake library (\texttt{WakeX}) and a reinforcement learning-guided hybrid multi-objective optimizer (RL-WakeX). \texttt{WakeX} unifies steady analytical and dynamic wake models with quasi-static surge, sway, and pitch equilibrium across 5, 15, and 22~MW turbines. RL-WakeX adaptively coordinates evolutionary search, clearance repair, and projected Adam refinement using exact GPU minimum spanning tree routing, a smooth cable model, and a monotonic Palmgren--Miner DEL model. \texttt{WakeX} matches FLORIS and PyWake at a $95.7\times$ CPU speedup over FLORIS, delivers $35.1\times$ forward and $33.9\times$ gradient GPU speedup at 100 turbines (RTX~5090D), and outperforms IEA Wind Task~37 baselines. Across 16 to 100 IEA~15~MW turbines (0.24 to 1.5~GW) and a nonconvex 36-direction site, RL-WakeX raises 3D hypervolume by $23.4\%$ to $40.9\%$ over NSGA-II (100 turbines in $67.8~\mathrm{s}$) and yields $2.5\times$ to $5.4\times$ denser, $50\%$ to $74\%$ more uniform fronts than Multi-Start Adam. Upscaling from 15 to 22~MW cuts BoS cost by $28.5\%$ and DEL by $4.0\%$ at comparable levelized cost of energy. This framework enables minute-scale deep-water siting, wake-model uncertainty screening, and future layout and control co-design.
\end{abstract}


\maketitle
% Line numbers disabled for arXiv submission

%% ============================================================================
\section{Introduction}
\label{sec:Intro}
%% ============================================================================

More than 70\% of global offshore wind energy resources lie in water depths exceeding 60~m, making floating offshore wind turbines (FOWTs) indispensable for large-scale offshore wind expansion~\citep{GWEC2025Report}. In these deeper waters, the structural mass, piling complexity, and installation costs of bottom-fixed monopile and jacket foundations rise sharply, shifting the economic balance toward compliant floating platforms~\citep{martinez2022mapping}. Within utility-scale arrays, aerodynamic wake interactions reduce annual energy production (AEP) by 10\% to 40\% overall (and by 40\% to 80\% along aligned wind directions)~\citep{barthelmie2007modelling,stevens2017flow}, with rotor blade design further governing wake recovery in tandem configurations~\citep{dong2026impacts}, while wake-added turbulence intensifies cyclic fatigue loads on downstream rotors, towers, and moorings~\citep{crespo1996turbulence,peng2025layout}. For floating offshore wind farms (FOWFs), layout planning is more tightly coupled than for bottom-fixed installations~\citep{yang2026wind,sant2026progress}. Steady aerodynamic thrust and yaw misalignment displace floating platforms in downwind surge, lateral yaw-induced turbine repositioning (YITuR), and pitch tilt~\citep{kheirabadi2020yitur}. These platform excursions alter effective turbine spacing, wake overlap, and rotor inflow, while deep-water mooring spreads introduce large anchor footprints together with bathymetry-dependent mooring and dynamic inter-array cable (IAC) costs~\citep{mahfouz2024dynamic,hall2024floating}.

Capturing these coupled flow interactions reliably depends first on the fidelity and scope of the underlying wake model. Analytical wake formulations have progressed from the top-hat Jensen model~\citep{jensen1983note} to self-similar Gaussian models~\citep{bastankhah2014new,bastankhah2016experimental}, curl-informed formulations such as the Gauss-Curl Hybrid (GCH) model~\citep{king2021control}, turbulence-driven deep-array models such as TurbOPark~\citep{pedersen2022turbopark}, and empirical Gaussian formulations such as Ishihara--Qian~\citep{ishihara2018new}. Widely adopted open-source libraries including FLORIS~\citep{floris2024} and PyWake~\citep{pywake2023} implement these analytical models for bottom-fixed farms and serve as community benchmarks. More recently, floating-specific wake studies have investigated three-dimensional wind and wave coupling~\citep{huanqiang2024investigation}, analytical pitch-induced vertical wake deflection~\citep{he2025novel}, dynamic wake responses under periodic heave, surge, and pitch oscillations~\citep{wenfeng2025investigation}, reduced-order wake dynamics across utility-scale floating turbines under coupled surge--pitch motion~\citep{dong2027wake}, and multi-scale dynamic wake prediction using physics-informed neural networks and Fourier neural operators~\citep{dong2026multiscale}. Nevertheless, a practical modeling gap persists between farm-scale analytical suites and floating-specific wake studies. Mature engineering tools such as FLORIS and PyWake enable multi-model farm comparisons, yet they remain designed primarily for bottom-fixed foundations and lack native two-way aerodynamic and platform equilibrium across wake formulations. Conversely, existing floating wake studies~\citep{kheirabadi2020yitur,mahfouz2024dynamic,he2025novel,wenfeng2025investigation} generally focus on a single wake formulation or short-horizon dynamic simulations, making it difficult to assess wake-model uncertainty consistently under coupled floating equilibrium across full wind-rose layout optimization while maintaining compatibility with future dynamic wake extensions.

Beyond physical fidelity, scaling coupled floating wind farm layout optimization (WFLO) to commercial and gigawatt-scale arrays (64 to 100 turbines) creates a severe computational and differentiability bottleneck. Existing analytical wake libraries are predominantly CPU-oriented, which imposes substantial computational overhead in large-scale workflows such as gigawatt-scale layout optimization, multi-model uncertainty screening, and real-time farm-level active control. Tuning the continuous planar coordinates of $N$ turbines involves $2N$ coupled decision variables (128 variables at 64 turbines and 200 variables at 100 turbines) over a highly nonlinear, multimodal wake landscape. Gradient-free search converges slowly in such dimensions, while finite-difference gradient estimators require at least $2N+1$ full wind-rose evaluations per step and suffer from truncation errors near wake edges. Modern differentiable scientific computing frameworks built in JAX~\citep{bradbury2018jax}, exemplified by JAX-Fluids~2.0 in computational fluid dynamics~\citep{bezgin2025jaxfluids}, demonstrate that array-level GPU parallelism and exact reverse-mode automatic differentiation (autodiff) can compute all $2N$ gradients in a single backward pass whose cost is independent of $N$. Achieving smooth, numerically stable differentiability for coupled floating arrays remains challenging because conventional wake codes often rely on discontinuous wake-rotor overlaps, singular square-root derivatives at zero velocity deficit, and non-differentiable sequential routines. While recent JAX-based tools such as DiffWake~\citep{bankestad2025diffwake} have demonstrated differentiable AEP evaluation for bottom-fixed farms, differentiable GPU frameworks that integrate two-way floating platform coupling across multiple wake formulations remain limited.

Even with a fast differentiable flow solver, deep-water FOWF layout planning requires balancing three competing techno-economic objectives under strict spatial constraints. First, maximizing AEP favors dispersing turbines across the lease to reduce wake overlap, accounting for thrust-driven surge, sway, and pitch shifts~\citep{kheirabadi2020yitur,mahfouz2024dynamic,he2025novel}. Second, wider dispersion lengthens dynamic lazy-wave IACs and pushes platforms into deeper waters where mooring and anchor expenses rise rapidly~\citep{martinez2022mapping,hall2024floating,song2023optimization}, while preventing mooring-footprint overlap imposes $N(N-1)/2$ pairwise clearance constraints (4,950 constraints at 100 turbines) alongside irregular lease boundaries and marine exclusion zones. Conventional IAC estimation relies on discrete minimum spanning tree (MST) solvers~\citep{prim1957shortest} or integer-programming cable routing~\citep{cazzaro2020heuristic,cazzaro2023combined,song2023optimization} executed on CPUs via SciPy~\citep{virtanen2020scipy} or NetworkX~\citep{hagberg2008networkx}, which disrupts batched GPU execution and blocks continuous gradient flow. Third, clustering turbines near the offshore substation reduces balance of system (BoS) cost at the expense of stronger wake-added turbulence and elevated structural fatigue. Recent studies underscore the need to integrate fatigue damage equivalent loads (DELs) directly into layout optimization~\citep{peng2025layout} and farm control~\citep{wang2025fatigue}, as well as to develop fast floating DEL surrogates because time-domain aero-hydro-servo-elastic simulations remain prohibitive inside layout loops~\citep{singh2025probabilistic}. Bridging this gap requires pairing exact GPU cable evaluation with a smooth differentiable cable formulation and a monotonic Palmgren--Miner DEL model grounded in IEC~61400-1 effective turbulence fatigue theory~\citep{frandsen2007turbulence}, enabling joint tri-objective optimization without sacrificing gradient accuracy or physical fidelity.

Solving this tightly constrained, high-dimensional three-objective problem also exposes complementary limitations in existing WFLO algorithms. Pure gradient-based optimizers~\citep{stanley2019coupled,baker2019best,thomas2023comparison} converge rapidly in smooth spaces, yet they remain sensitive to initial layouts, struggle to traverse nonconvex exclusion barriers, and tend to yield sparse, uneven Pareto fronts concentrated near single-objective corners. Conversely, multi-objective evolutionary algorithms (MOEAs) such as Non-dominated Sorting Genetic Algorithm II (NSGA-II)~\citep{deb2002nsga2} and Multi-Objective Evolutionary Algorithm based on Decomposition (MOEA/D)~\citep{zhang2007moead} explore multimodal spaces globally and handle complex constraints flexibly, but their gradient-free operators stall in 100- to 200-dimensional spaces. In evolutionary optimization, bandit and reinforcement learning (RL) adaptive operator selection methods improve convergence by dynamically matching search operators to optimization progress~\citep{li2014bandits,ming2024constrained}. Building on our previous reinforcement learning-enhanced genetic algorithm (RLGA) for single-objective fixed-bottom AEP maximization~\citep{dong2026reinforcement}, coordinating global evolutionary exploration, vectorized mooring-clash repair, and preference-weighted GPU gradient refinement over a tightly constrained three-dimensional floating Pareto front remains an open challenge.

To address these modeling, computational, and algorithmic challenges, this study develops a GPU-accelerated differentiable floating wake library (\texttt{WakeX}) and a reinforcement learning-guided hybrid multi-objective optimization framework (RL-WakeX). Specifically, four main contributions are made:
\begin{enumerate}
    \item A GPU-accelerated differentiable floating wake library (\texttt{WakeX}) is developed in JAX to couple five steady wake models with two-way quasi-static platform equilibrium across 5~MW to 22~MW turbines, delivering rapid GPU evaluation and exact gradients verified against FLORIS, PyWake, and IEA Wind Task~37, with an extensible architecture for dynamic wake modeling.
    \item A constrained tri-objective floating layout formulation is established to co-optimize AEP, bathymetry-dependent BoS cost, and monotonic Palmgren--Miner fatigue DEL under mooring-buffer and nonconvex site constraints, pairing exact GPU Prim MST routing with a smooth log-sum-exp cable model to preserve continuous differentiability with zero surrogate bias in the reported Pareto fronts.
    \item An adaptive hybrid multi-objective optimizer (RL-WakeX) is proposed to coordinate GPU-parallel constrained NSGA-II search, vectorized mooring-clash repair, and projected Adam refinement via an online Q-learning and Upper Confidence Bound (UCB) scheduler, overcoming high-dimensional evolutionary stalling to generate dense, uniform three-dimensional Pareto fronts within minutes up to gigawatt-scale farms.
    \item Multi-scale engineering investigations are conducted across 5~MW to 22~MW turbines, five wake models, and a realistic nonconvex deep-water site, establishing the necessity of two-way platform coupling for mooring feasibility and fatigue fidelity, the dominance of wake-model selection over steady pitch lift in large arrays, and the BoS cost and fatigue advantages of 22~MW upscaling.
\end{enumerate}

The remainder of this paper is organized as follows. Section~\ref{sec:Methods} formulates the differentiable \texttt{WakeX} floating wind farm physics, the constrained tri-objective problem, and the GPU-accelerated RL-WakeX optimization framework. Section~\ref{sec:Verifications} verifies \texttt{WakeX} wake accuracy against FLORIS and PyWake, benchmarks single-objective optimization on IEA Wind Task~37, and validates tri-objective RL-WakeX on a 16-turbine floating farm. Section~\ref{sec:Results} investigates floating platform coupling across 5~MW to 22~MW turbines, GPU acceleration and multi-objective scaling from 36 to 100 turbines, wake-model sensitivity at 64 turbines, and an application to a complex nonconvex site comparing 15~MW and 22~MW upscaling. Section~\ref{sec:Conclusions} summarizes the main conclusions, and Appendix~\ref{sec:Appendix} reports controlled physics and RL scheduler ablations together with independent external verification of the optimized Pareto fronts.

\section{Methods}
\label{sec:Methods}
%% ============================================================================

\begin{figure}[pos=htbp]
    \centering
    \includegraphics[width=0.98\textwidth]{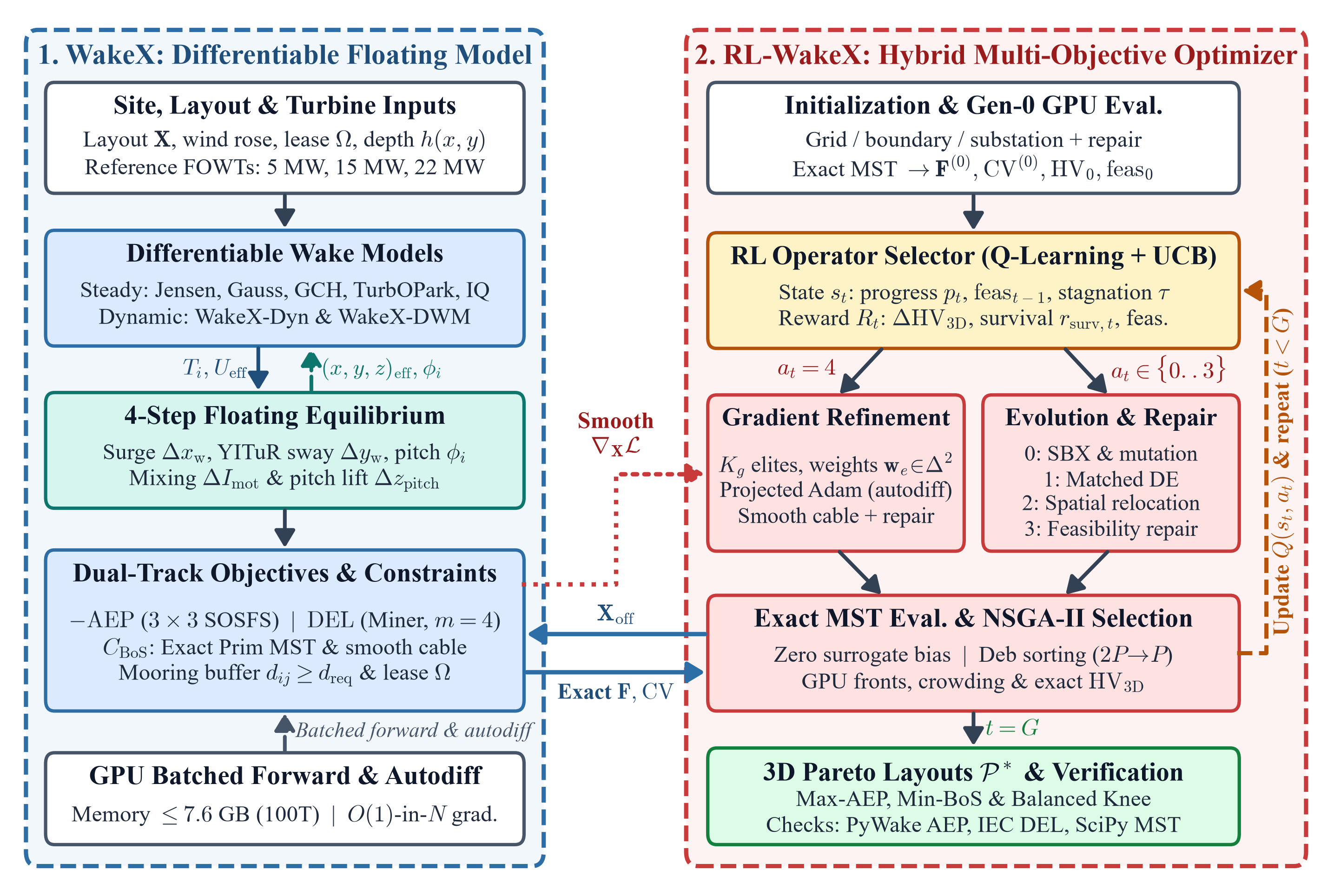}
    \caption{Overall architecture of the coupled \texttt{WakeX} GPU differentiable floating wind farm model (left) and the closed-loop RL-WakeX hybrid multi-objective optimization framework (right).}
    \label{fig:framework}
\end{figure}

This section presents the differentiable physical modeling, tri-objective problem formulation, and GPU-accelerated hybrid optimization framework developed in this study. Fig.~\ref{fig:framework} illustrates the overall architecture coupling the \texttt{WakeX} differentiable floating wind farm model with the closed-loop RL-WakeX hybrid multi-objective optimizer. Section~\ref{sec:Physics} introduces the coordinate transformations, rotor averaging, steady analytical wake models, and two-way quasi-static floating platform coupling. Section~\ref{subsec:objectives} defines the constrained three-objective optimization problem spanning energy yield, dual-track balance of system cost, fatigue damage equivalent load, and mooring clearance constraints. Section~\ref{sec:MOEA} then details the RL-WakeX optimization framework coordinating GPU-vectorized evolutionary search, gradient refinement, and adaptive operator selection.

\subsection{Differentiable Floating Wind Farm Physics (\texttt{WakeX})}
\label{sec:Physics}

Consider an offshore wind farm of $N$ turbines with coordinates $\{(x_i, y_i)\}_{i=1}^{N}$, hub height $H$, rotor diameter $D$, and yaw misalignment angles $\{\gamma_i\}_{i=1}^{N}$. Under a meteorological wind direction $\theta_{\mathrm{wd}}$ measured in degrees clockwise from North, global coordinates are rotated into a wind-aligned frame $(x_{\mathrm{w}}, y_{\mathrm{w}})$ via $\theta = \frac{\pi}{180}(270^\circ - \theta_{\mathrm{wd}})$:
\begin{equation}
    x_{\mathrm{w},i} = x_i \cos\theta + y_i \sin\theta, \qquad
    y_{\mathrm{w},i} = -x_i \sin\theta + y_i \cos\theta,
    \label{eq:wind_frame}
\end{equation}
so that a westerly wind ($\theta_{\mathrm{wd}} = 270^\circ$) corresponds to $\theta = 0^\circ$ and blows along the $+x_{\mathrm{w}}$ axis, while a positive yaw angle $\gamma_i > 0$ deflects the wake toward $+y_{\mathrm{w}}$. Turbines are sorted in ascending order of $x_{\mathrm{w},i}$ and evaluated sequentially from upstream to downstream within a compiled differentiable loop to preserve wake causality while retaining exact reverse-mode gradients. To avoid singular derivatives at zero arguments of $\sqrt{\cdot}$, every square root uses the smooth safeguard $\mathrm{sqrt}_\varepsilon(s) = \sqrt{\max(s, \varepsilon)}$ for any scalar argument $s \in \mathbb{R}$, with $\varepsilon = 10^{-12}$.

Following standard rotor-plane quadrature~\citep{floris2024}, each downstream rotor disk is discretized into a $3 \times 3$ uniform grid of lateral and vertical offsets $\{(r_{y,q}, r_{z,q})\}_{q=1}^{9} = \{-0.25D, 0, +0.25D\}^2$ relative to hub center. Let $U_\infty$ denote the freestream wind speed and $\Delta U_{i\to j,q}$ the velocity deficit induced by upstream turbine $i$ at quadrature point $q$ of downstream turbine $j$, with normalized deficit $\delta u_{i\to j,q} = \Delta U_{i\to j,q} / U_\infty$. Local velocities $u_{j,q}$ are combined via freestream sum-of-squares superposition (SOSFS)~\citep{katic1986simple} and averaged over the rotor disk using a cubic mean to obtain the effective rotor wind speed $U_{\mathrm{eff},j}$:
\begin{equation}
    u_{j,q} = U_\infty \left(1 - \sqrt{\sum_{i:\, x_{\mathrm{w},i} < x_{\mathrm{w},j}} \delta u_{i\to j,q}^2}\right), \qquad
    U_{\mathrm{eff},j} = \left(\frac{1}{9}\sum_{q=1}^{9} u_{j,q}^3\right)^{1/3}.
    \label{eq:sosfs_cubic}
\end{equation}
Power output $P_j$ and aerodynamic thrust $T_j$ are computed from $U_{\mathrm{eff},j}$ using piecewise-linear differentiable power and thrust coefficient curves $C_P(u)$ and $C_T(u)$~\citep{floris2024}:
\begin{equation}
    P_j = \min\!\left(\tfrac{1}{2}\rho A\, C_P\!\left(U_{\mathrm{eff},j}\cos^{p_P/3}\gamma_j\right)\left(U_{\mathrm{eff},j}\cos^{p_P/3}\gamma_j\right)^3,\; P_{\mathrm{rated}}\right), \qquad
    T_j = \tfrac{1}{2}\rho A\, C_T(U_{\mathrm{eff},j})\cos^{p_T}(\gamma_j)\, U_{\mathrm{eff},j}^2,
    \label{eq:power_thrust}
\end{equation}
where $\rho = 1.225~\mathrm{kg/m^3}$ is air density, $A = \pi D^2/4$ is the rotor swept area, $P_{\mathrm{rated}}$ is rated power, and $p_P = 1.88$ and $p_T = 1.0$ are the yaw cosine-loss exponents for power and thrust, respectively. In the wake equations below, $C_{T,i} = C_T(U_{\mathrm{eff},i})\cos^{p_T}(\gamma_i)$ denotes the yaw-adjusted thrust coefficient of upstream turbine $i$, and $a_i = \tfrac{1}{2}(1 - \sqrt{1 - C_{T,i}})$ denotes its axial induction factor.

\paragraph{Steady Analytical and Unified Dynamic Wake Models.}
Within one unified JAX library, \texttt{WakeX} implements five differentiable analytical steady wake models for wind-rose layout optimization together with two differentiable dynamic wake modules for future unsteady farm control. Among the steady formulations, the classical \textbf{Jensen} model~\citep{jensen1983note} assumes a linearly expanding top-hat wake with normalized velocity deficit $\delta u = (1 - \sqrt{1 - C_{T,i}}) / (1 + 2 k_w \Delta x / D)^2$, where $k_w = 0.04$ is the wake expansion coefficient and $\Delta x = x_{\mathrm{w},j} - x_{\mathrm{w},i}$ is the streamwise separation. Its rotor-averaged deficit is weighted by the smooth analytical overlap area between the wake disk of radius $r_w = D/2 + k_w\Delta x$ and the downstream rotor disk of radius $D/2$, paired with the yaw deflection relation of Jim{\'e}nez et~al.~\citep{jimenez2010application} (deflection expansion coefficient $k_d = 0.05$). To resolve smooth spatial velocity gradients, the \textbf{Bastankhah--Gaussian} model~\citep{bastankhah2016experimental} represents the far wake as a self-similar three-dimensional Gaussian deficit beyond the potential core length $x_0$ (with empirical constants $\alpha = 0.58$ and $\beta = 0.077$). Within the near wake ($\Delta x < x_0$), the wake width ramps linearly from $\sigma_{\mathrm{start}} = 0.501 D\sqrt{C_{T,i}/2}$, whereas in the far wake ($\Delta x \ge x_0$), lateral and vertical wake widths grow linearly as $\sigma_{y,z} = \sigma_{y0,z0} + (k_a I_i + k_b)(\Delta x - x_0)$ from initial widths $\sigma_{y0,z0}$ at $x_0$, where $I_i$ is the local inflow turbulence intensity at turbine $i$, $k_a = 0.38$, $k_b = 0.004$, and lateral deflection $\delta_y$ follows the analytical Bastankhah relations.

\begin{figure}[pos=htbp]
    \centering
    \includegraphics[width=0.7\textwidth]{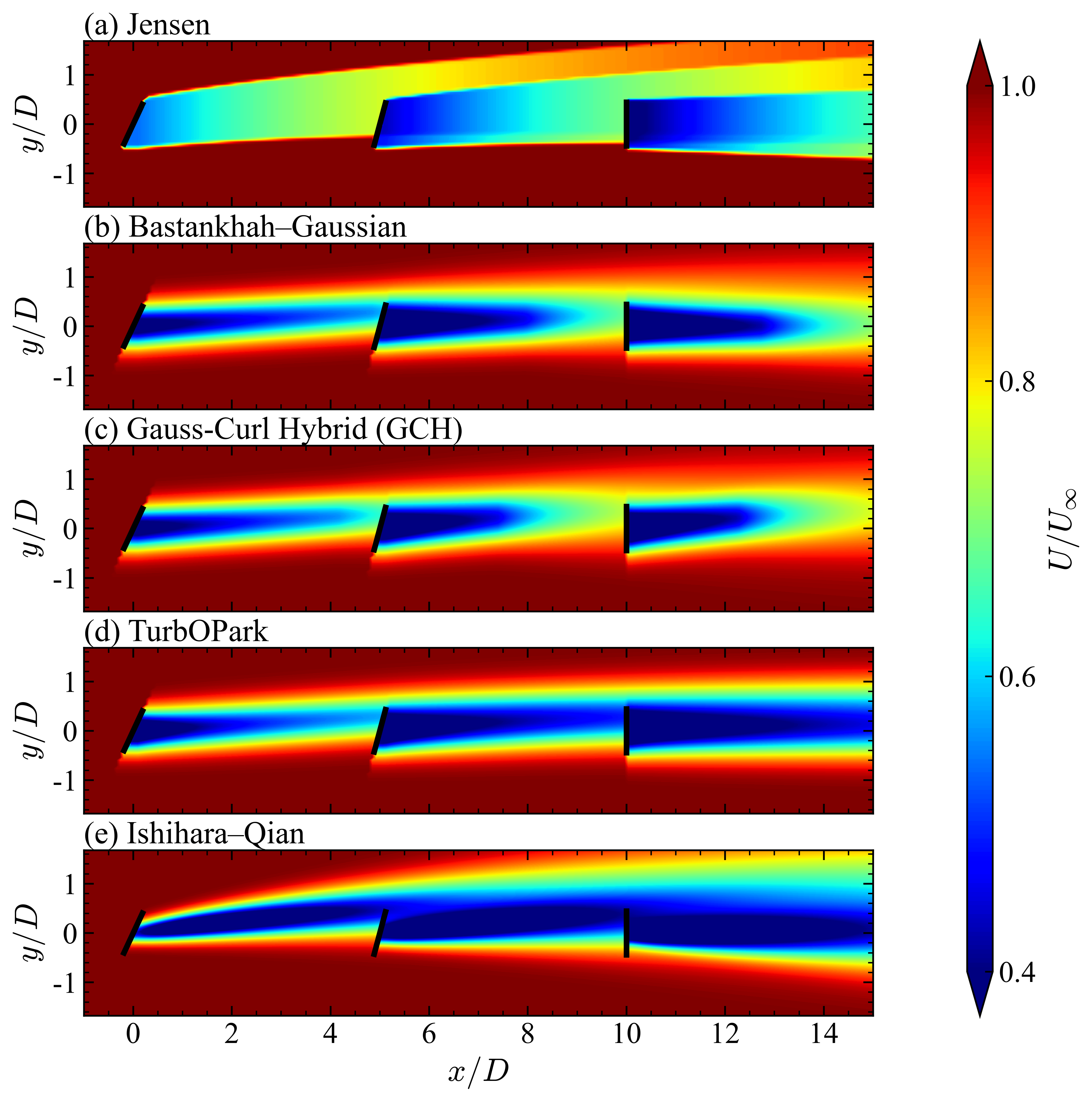}
    \caption{Hub-height horizontal velocity contours ($U/U_\infty$) computed by \texttt{WakeX} for a three-turbine $5D$-spaced IEA~15~MW row under yaw steering $[25^\circ, 15^\circ, 0^\circ]$ ($U_\infty = 9~\mathrm{m/s}$, $I_\infty = 6\%$): (a) Jensen, (b) Bastankhah--Gaussian, (c) Gauss-Curl Hybrid (GCH), (d) TurbOPark, and (e) Ishihara--Qian. Black bars denote yawed wind turbine rotor planes.}
    \label{fig:wake_contours}
\end{figure}

Building on the Bastankhah--Gaussian formulation, the \textbf{Gauss-Curl Hybrid (GCH)} model~\citep{king2021control} adds counter-rotating yaw-induced tip vortices of circulation $\Gamma_{\mathrm{top}} = -\Gamma_{\mathrm{bot}} = \frac{\pi}{8} D U_\infty C_{T,i} \sin\gamma_i\cos\gamma_i$, a clockwise wake-rotation vortex $\Gamma_{\mathrm{rot}} = \frac{\pi}{2} D (a_i - a_i^2) U_{\mathrm{eff},i} / \mathrm{TSR}$ (with tip-speed ratio $\mathrm{TSR}=8.0$) capturing $\pm\gamma_i$ steering asymmetry, and three ground-plane mirror vortices. The accumulated spanwise and vertical vortex-induced velocities $(V_i, W_i)$ produce secondary steering through an effective yaw angle $\gamma_{\mathrm{eff},i} = \gamma_i + \gamma_{\mathrm{ss}}(V_i)$ (with secondary steering angle $\gamma_{\mathrm{ss}}$) and yaw-added recovery (YAR) through an augmented wake turbulence intensity $I_{\mathrm{wake},i} = I_i + g_{\mathrm{YAR}}\big(\sqrt{I_i^2 + (V_i^2 + W_i^2)/(3 U_{\mathrm{eff},i}^2)} - I_i\big)$ governed by recovery gain $g_{\mathrm{YAR}} = 2.0$. To capture alternative offshore wake-recovery physics, \texttt{WakeX} also incorporates \textbf{TurbOPark}~\citep{pedersen2022turbopark}, which pairs a Gaussian profile with nonlinear turbulence-driven wake expansion integrated analytically from $\mathrm{d}\sigma/\mathrm{d}x$ (constants $A_{\mathrm{TP}} = 0.04$, $c_1 = 1.5$, $c_2 = 0.8$) to represent slower recovery in deep arrays, and \textbf{Ishihara--Qian}~\citep{ishihara2018new}, which formulates an empirical three-dimensional Gaussian deficit and wake width parameterized directly by $C_{T,i}$ and $I_i$. Fig.~\ref{fig:wake_contours} illustrates the qualitative behavior of all five steady models for a three-turbine $5D$-spaced IEA~15~MW row under yaw steering $[25^\circ, 15^\circ, 0^\circ]$: crisp top-hat boundaries for Jensen, smooth Gaussian expansion for Bastankhah--Gaussian, visible secondary steering and faster recovery on the unyawed third turbine in GCH, slower deep-array recovery in TurbOPark, and wider far-wake spreading in Ishihara--Qian. Their quantitative accuracy is verified in Section~\ref{subsec:validation}.

For streamwise separations $\Delta x \le 15D$, wake-added turbulence intensity follows the Crespo--Hern{\'a}ndez correlation~\citep{crespo1996turbulence}, $I_{\mathrm{CH},i\to j} = 0.73\, a_i^{0.8325} I_\infty^{0.1} (\Delta x/D)^{-0.32}$. It is weighted by a smooth differentiable nine-point wake-rotor overlap factor $\bar{w}_{\mathrm{TI},i\to j}$ and combined with the ambient turbulence intensity $I_\infty$ as
\begin{equation}
    \bar{w}_{\mathrm{TI},i\to j} = \frac{1}{9}\sum_{q=1}^{9} \sigma_{\mathrm{sig}}\!\left(40(\delta u_{i\to j,q} U_\infty - 0.05)\right), \qquad
    I_j = \sqrt{I_\infty^2 + \max_{i} \big(\bar{w}_{\mathrm{TI},i\to j} I_{\mathrm{CH},i\to j}\big)^2},
    \label{eq:ti_comb}
\end{equation}
where $\sigma_{\mathrm{sig}}(z) = (1 + e^{-z})^{-1}$ denotes the logistic sigmoid function. Beyond these steady formulations used for multi-decade layout optimization, \texttt{WakeX} also integrates two end-to-end differentiable dynamic wake modules sharing the same JAX turbine and floating platform interfaces: a Lagrangian wake particle-chain advection model (\texttt{WakeX-Dyn}) based on dynamic observation-point wake propagation theory~\citep{becker2022floridyn}, which advects wake states and yaw deflections downstream while coupling first-order floating platform surge and sway inertia with YITuR repositioning~\citep{kheirabadi2020yitur}, and a differentiable Dynamic Wake Meandering model (\texttt{WakeX-DWM}) grounded in the pragmatic DWM framework~\citep{larsen2008wake}, which pairs an implicit-Euler axisymmetric thin-shear-layer Ainslie wake-deficit solver~\citep{ainslie1988calculating} with Madsen's filtered ambient and shear-layer eddy-viscosity closure~\citep{madsen2010calibration} and passive-tracer turbulent wake meandering. Housing both steady and dynamic wake modules within one unified differentiable codebase ensures consistent physics between layout planning and future seconds-scale active farm control.

\paragraph{Quasi-Static Coupled Floating Platform Equilibrium.}
\label{subsec:floating_coupling}

Under steady aerodynamic thrust $T_i$ and yaw angle $\gamma_i$, a floating wind turbine experiences a downwind surge force $F_{\mathrm{surge},i} = T_i \cos\gamma_i$, a lateral sway force $F_{\mathrm{sway},i} = -T_i \sin\gamma_i$ (pushing the platform opposite to the deflected wake by Newton's third law), and a hub-height pitching moment $M_{\mathrm{pitch},i} = F_{\mathrm{surge},i} H$. Using linearized mooring and hydrostatic restoring stiffnesses $(k_{\mathrm{surge}}, k_{\mathrm{sway}}, k_{\mathrm{pitch}})$, the quasi-static equilibrium platform pitch angle $\phi_i$ and unsaturated horizontal wind-frame displacements $(\Delta x_{\mathrm{w},i}^{\mathrm{raw}}, \Delta y_{\mathrm{w},i}^{\mathrm{raw}})$ are given by
\begin{equation}
    \phi_i = \phi_{\max}\tanh\!\left(\frac{F_{\mathrm{surge},i} H}{k_{\mathrm{pitch}}\phi_{\max}}\right), \qquad
    \Delta x_{\mathrm{w},i}^{\mathrm{raw}} = \frac{F_{\mathrm{surge},i}}{k_{\mathrm{surge}}} + H\sin\phi_i, \qquad
    \Delta y_{\mathrm{w},i}^{\mathrm{raw}} = \frac{F_{\mathrm{sway},i}}{k_{\mathrm{sway}}},
    \label{eq:floating_eq}
\end{equation}
where $\phi_{\max} = 10^\circ$ is the maximum permissible pitch angle and the hyperbolic tangent provides smooth saturation. Likewise, the raw horizontal watch-circle offset $r_i^{\mathrm{raw}} = \sqrt{(\Delta x_{\mathrm{w},i}^{\mathrm{raw}})^2 + (\Delta y_{\mathrm{w},i}^{\mathrm{raw}})^2}$ is smoothly saturated via $r_i = r_{\max}\tanh(r_i^{\mathrm{raw}} / r_{\max})$ and rescaled as $(\Delta x_{\mathrm{w},i}, \Delta y_{\mathrm{w},i}) = (r_i / r_i^{\mathrm{raw}})(\Delta x_{\mathrm{w},i}^{\mathrm{raw}}, \Delta y_{\mathrm{w},i}^{\mathrm{raw}})$, ensuring $r_i \le r_{\max}$. Rotating $(\Delta x_{\mathrm{w},i}, \Delta y_{\mathrm{w},i})$ back into global coordinates yields the effective rotor position $(x_{\mathrm{eff},i}, y_{\mathrm{eff},i}, z_{\mathrm{eff},i})$ with vertical hub drop $z_{\mathrm{eff},i} = -H(1-\cos\phi_i)$. Platform-motion-enhanced wake mixing is represented by augmenting the ambient turbulence intensity to $I_{\mathrm{eff},\infty} = I_\infty + \Delta I_{\mathrm{mot}}$, where $\Delta I_{\mathrm{mot}} = c_{\mathrm{mot}} \overline{|\phi|}$, $c_{\mathrm{mot}} = 0.08~\mathrm{rad}^{-1}$ is a motion-mixing gain, and $\overline{|\phi|} = \frac{1}{N}\sum_{i=1}^{N}|\phi_i|$ is the farm-mean pitch magnitude. In addition, \texttt{WakeX} includes an optional steady pitch-induced vertical wake-center offset $\Delta z_{\mathrm{pitch},i} = g_z \phi_i D$ (added to $z_{\mathrm{eff},i}$, with lift gain $g_z$ in $\mathrm{rad}^{-1}$), motivated by recent floating pitch-wake studies~\citep{he2025novel,wenfeng2025investigation} and analyzed in Section~\ref{subsec:multi_wake}. Because wake inflow determines $T_i$ while $T_i$ governs $(x_{\mathrm{eff},i}, y_{\mathrm{eff},i}, z_{\mathrm{eff},i})$, \texttt{WakeX} solves this two-way aerodynamic and floating equilibrium through a differentiable four-step fixed-point iteration, converging below $10^{-4}~\mathrm{m}$ residual while preserving exact reverse-mode derivatives with respect to $(x_i, y_i, \gamma_i)$.

Table~\ref{tab:turbines} lists the aerodynamic and floating parameters of the three reference floating wind turbines implemented in \texttt{WakeX}: the NREL~5~MW~\citep{jonkman2009definition}, IEA~15~MW~\citep{gaertner2020iea15mw}, and IEA~22~MW~\citep{zahle2024iea22mw} reference turbines (calibrated to their corresponding floating platform definitions~\citep{robertson2014definition,allen2020volturnus}). The tabulated parameters include rated power $P_{\mathrm{rated}}$, rotor diameter $D$, hub height $H$, rated wind speed $U_{\mathrm{rated}}$, linearized restoring stiffnesses $k_{\mathrm{surge}} = k_{\mathrm{sway}}$ and $k_{\mathrm{pitch}}$, mooring-buffer radius $R_{\mathrm{moor,buf}}$, and maximum horizontal watch-circle radius $r_{\max}$.

\begin{table}[pos=htbp]
\centering
\caption{Aerodynamic and quasi-static floating parameters of the three reference FOWTs in \texttt{WakeX}.}
\label{tab:turbines}
\footnotesize
\begin{tabular}{lccccccc}
\toprule
Reference Turbine & $P_{\mathrm{rated}}$ & $D$ & $H$ & $U_{\mathrm{rated}}$ & $k_{\mathrm{surge}}=k_{\mathrm{sway}}$ & $k_{\mathrm{pitch}}$ & $R_{\mathrm{moor,buf}}$ / $r_{\max}$ \\
 & [MW] & [m] & [m] & [m/s] & [kN/m] & [GN$\cdot$m/rad] & [m] \\
\midrule
NREL 5~MW~\citep{jonkman2009definition} & 5.0 & 126.0 & 90.0 & 11.40 & 70.8 & 1.25 & 600.0 / 25.0 \\
IEA 15~MW~\citep{gaertner2020iea15mw} & 15.0 & 240.0 & 150.0 & 10.59 & 135.0 & 3.80 & 850.0 / 30.0 \\
IEA 22~MW~\citep{zahle2024iea22mw} & 22.0 & 284.0 & 170.0 & 10.90 & 195.0 & 6.20 & 1000.0 / 35.0 \\
\bottomrule
\end{tabular}
\end{table}

\subsection{Tri-Objective Problem Formulation and Dual-Track BoS Cost}
\label{subsec:objectives}

Given a discrete wind rose $\{(U_k, \theta_k, I_k, p_k)\}_{k=1}^{K}$ (representing freestream wind speed, direction, ambient turbulence intensity, and occurrence probability satisfying $\sum_{k=1}^{K} p_k = 1$) over an offshore lease domain $\Omega$ with spatially varying seabed water depth $h(x, y)$ (modeled as a linearly sloping seabed $\max(h_0 + s_x x + s_y y, 50~\mathrm{m})$ with baseline depth $h_0$ and slopes $s_x, s_y$ in the standard scaling benchmarks, and as an undulating bathymetry field in Section~\ref{subsec:complex_site}), floating layout optimization is formulated as the constrained three-objective minimization problem for layout coordinates $\mathbf{X} = \{(x_i, y_i)\}_{i=1}^{N} \in \Omega^N$:
\begin{equation}
    \min_{\mathbf{X} \in \Omega^N} \; \mathbf{F}(\mathbf{X}) = \big[\, -\mathrm{AEP}(\mathbf{X}), \; C_{\mathrm{BoS}}(\mathbf{X}), \; \mathrm{DEL}(\mathbf{X}) \,\big]^\top,
    \label{eq:mo_problem}
\end{equation}
subject to $\mathrm{CV}(\mathbf{X}) = 0$, where $\mathrm{CV}(\mathbf{X})$ denotes the total constraint violation. Although \texttt{WakeX} retains full yaw differentiability for floating yaw-steering coupling analysis (Section~\ref{subsec:yitur_scale}) and future layout and control co-design, the layout optimization problem in Eq.~\eqref{eq:mo_problem} evaluates greedy turbine operation ($\gamma_i = 0$), where downwind platform surge, pitch tilt, motion-enhanced wake mixing, and mooring clearance govern farm performance.

\paragraph{Objective 1: Annual Energy Production (AEP).} Evaluated in parallel across all $K$ wind states:
\begin{equation}
    \mathrm{AEP}(\mathbf{X}) = 8760 \times 10^{-6} \sum_{k=1}^{K} p_k \sum_{i=1}^{N} P_{k,i}(\mathbf{X}) \quad [\mathrm{MWh/yr}],
    \label{eq:aep}
\end{equation}
where $P_{k,i}$ (in $\mathrm{W}$) is the electrical power output of turbine $i$ under wind state $k$.

\paragraph{Objective 2: Dual-Track Floating BoS CAPEX ($C_{\mathrm{BoS}}$).} Floating balance of system capital expenditure (CAPEX) sums depth-dependent mooring and anchor cost with lazy-wave dynamic IAC cost:
\begin{equation}
    C_{\mathrm{BoS}}(\mathbf{X}) = \sum_{i=1}^{N} c_{\mathrm{moor},0}\,\max\!\Big(1 + \alpha_h\big(h(x_i,y_i) - h_{\mathrm{ref}}\big),\, 0.5\Big)
    + c_{\mathrm{cab}}\,10^{-3}\!\left(\lambda_{\mathrm{dyn}} L_{\mathrm{IAC}}(\mathbf{X}) + 2\sum_{i=1}^{N} h(x_i, y_i)\right),
    \label{eq:bos}
\end{equation}
where $c_{\mathrm{moor},0} = 4.5~\mathrm{M\$}$ (millions of US dollars) per turbine at reference depth $h_{\mathrm{ref}} = 200~\mathrm{m}$, $\alpha_h = 0.008~\mathrm{m}^{-1}$ is the depth cost sensitivity slope, $c_{\mathrm{cab}} = 0.85~\mathrm{M\$/km}$ is the dynamic cable unit cost, $\lambda_{\mathrm{dyn}} = 1.25$ accounts for lazy-wave catenary slack, and $L_{\mathrm{IAC}}(\mathbf{X})$ (in $\mathrm{m}$) is the total horizontal inter-array cable length~\citep{martinez2022mapping,hall2024floating}. Because discrete cable routing is non-differentiable, \texttt{WakeX} uses a \emph{dual-track} evaluation strategy:
\begin{itemize}
    \item \emph{Exact GPU Prim MST (evolutionary evaluation and final reporting):} Prim's algorithm~\citep{prim1957shortest} is executed directly on the GPU over the $(N+1)$-node graph (offshore substation plus $N$ turbines), matching SciPy's exact MST length within $10^{-5}$ without CPU--GPU data transfers. At the macro layout screening stage, the MST provides a fast, consistent topological lower bound on inter-array cable length; detailed string capacity, cable sizing, and no-crossing electrical routing~\citep{cazzaro2020heuristic,cazzaro2023combined,song2023optimization} can be performed downstream once candidate Pareto layouts are selected.
    \item \emph{Smooth Differentiable Cable Formulation (gradient refinement only):} During projected Adam local search, the discrete MST is temporarily replaced by a smooth soft-minimum nearest-neighbor cable length using log-sum-exp smoothing ($\beta = 0.005~\mathrm{m}^{-1}$):
    \begin{equation}
        L_{\mathrm{IAC}}^{\mathrm{soft}}(\mathbf{X}) = -\frac{1}{\beta}\sum_{i=1}^{N} \log\!\sum_{j \ne i} e^{-\beta d_{ij}} - \frac{1}{\beta}\log\!\sum_{i=1}^{N} e^{-\beta d_{i,\mathrm{sub}}},
        \label{eq:soft_cable}
    \end{equation}
    where $d_{ij}$ is the Euclidean distance between turbines $i$ and $j$ and $d_{i,\mathrm{sub}}$ is the distance from turbine $i$ to the offshore substation. Every gradient-refined candidate is immediately re-evaluated with the exact GPU Prim MST before evolutionary survival selection, ensuring zero surrogate bias in the final Pareto front.
\end{itemize}
For economic comparison, diagnostic levelized cost of energy (LCOE, in $\mathrm{\$/MWh}$) is computed as $\mathrm{LCOE} = 10^{6}\big((c_{\mathrm{fixed}} P_{\mathrm{farm}} + C_{\mathrm{BoS}})\,\mathrm{FCR} + c_{\mathrm{opex}} P_{\mathrm{farm}}\big)/\mathrm{AEP}$, where $P_{\mathrm{farm}} = N P_{\mathrm{rated}}$ is the installed farm capacity (in $\mathrm{MW}$), $c_{\mathrm{fixed}} = 3.2~\mathrm{M\$/MW}$ is the unit turbine, platform, and installation capital cost, $\mathrm{FCR} = 0.075~\mathrm{yr}^{-1}$ is the fixed charge rate, and $c_{\mathrm{opex}} = 0.085~\mathrm{M\$/(MW\cdot yr)}$ is the unit annual operating expenditure~\citep{martinez2022mapping}.

\paragraph{Objective 3: Physics-Informed Lifetime Fatigue DEL Model.} Invoking coupled time-domain aero-hydro-servo-elastic simulations inside a 100-turbine multi-objective layout loop is computationally prohibitive. Grounded in the IEC~61400-1 / Frandsen effective turbulence fatigue principle~\citep{frandsen2007turbulence}, where structural fatigue loads scale primarily with effective inflow turbulence intensity alongside below-rated wind-speed loading, we formulate a dimensionless, differentiable instantaneous fatigue DEL model combining four monotonic physical drivers:
\begin{equation}
    \mathrm{DEL}_{k,i} = \left(\frac{U_{\mathrm{eff},k,i}}{U_{\mathrm{rated}}}\right)^{0.4}\left(\frac{I_{k,i}}{0.06}\right)^{1.2}\!\big(1 + 0.65\sin^2\gamma_{k,i}\big)\!\left(1 + 1.5|\phi_{k,i}| + 0.3\left(\frac{r_{k,i}}{r_{\max}}\right)^2\right),
    \label{eq:del_inst}
\end{equation}
where $U_{\mathrm{rated}}$ is the turbine rated wind speed, $I_{k,i}$ is the effective inflow turbulence intensity at turbine $i$ under wind state $k$, $\phi_{k,i}$ is platform pitch, and $r_{k,i}$ is radial watch-circle offset. Normalized to unity for a fixed-bottom turbine at rated freestream ($U_{\mathrm{eff}} = U_{\mathrm{rated}}$, $I = 6\%$, $\gamma = 0$), Eq.~\eqref{eq:del_inst} satisfies all key physical monotonicity conditions simultaneously: DEL strictly increases with freestream wind speed ($5$ to $10.5~\mathrm{m/s}$), downstream wake DEL at $5D$ exceeds upstream freestream DEL and decreases monotonically as streamwise spacing widens ($5D$ to $15D$), and both yaw misalignment and floating platform pitch/excursion increase fatigue. Per-state values are aggregated via Palmgren--Miner's rule (W\"ohler slope $m = 4$ for steel tower and mooring structures): $\mathrm{DEL}(\mathbf{X}) = \frac{1}{N}\sum_{i=1}^{N}\left(\sum_{k=1}^{K} p_k\,\mathrm{DEL}_{k,i}^{m}\right)^{1/m}$. Importantly, the DEL module is implemented as a decoupled differentiable component whose parameters can be calibrated offline against OpenFAST/FAST.Farm simulations or directly swapped with a trained differentiable probabilistic DEL surrogate~\citep{singh2025probabilistic} without changing the optimization framework.

\paragraph{Floating Mooring-Buffer and Boundary Constraints.} Every turbine pair $(i, j)$ must satisfy the minimum separation $d_{ij} \ge d_{\mathrm{req}}$, where $d_{\mathrm{req}} = \max(s_{\min} D,\; R_{\mathrm{moor,buf}} + 2 r_{\max})$. This coupled clearance threshold prevents both severe near-wake fatigue loading (minimum spacing factor $s_{\min}=5$, i.e., $5D$) and mooring-footprint or watch-circle collisions between neighboring floating platforms. To guide both evolutionary feasibility ranking and gradient-based separation smoothly, all spacing, lease-boundary, and exclusion-zone violations are combined into a single differentiable quadratic penalty $\mathrm{CV}(\mathbf{X}) = \mathrm{CV}_{\mathrm{bnd}}(\mathbf{X}) + \sum_{i<j}\big(\max(d_{\mathrm{req}} - d_{ij}, 0)/d_{\mathrm{req}}\big)^2$, where $\mathrm{CV}_{\mathrm{bnd}}(\mathbf{X})$ penalizes squared distances outside the lease boundary or inside marine exclusion zones, so that $\mathrm{CV}(\mathbf{X}) = 0$ if and only if the layout is strictly feasible. Algorithm~\ref{alg:wakex} summarizes the complete differentiable \texttt{WakeX} forward evaluation executed on the GPU via batched vectorization and differentiated via reverse-mode automatic differentiation.

\begin{algorithm}[!htbp]
\caption{\texttt{WakeX}: GPU-vectorized differentiable coupled floating wind farm evaluation.}
\label{alg:wakex}
\footnotesize
\begin{algorithmic}[1]
\Require Layout coordinates $\mathbf{X} = \{(x_i,y_i)\}_{i=1}^{N}$, yaw angles $\{\gamma_{k,i}\}$, wind rose $\{(U_k,\theta_k,I_k,p_k)\}_{k=1}^{K}$, seabed depth $h(x,y)$, wake model $\mathcal{M}$, cable mode $\in \{\mathrm{MST}, \mathrm{soft}\}$.
\Ensure Objectives $\mathbf{F}(\mathbf{X}) = [-\mathrm{AEP}, C_{\mathrm{BoS}}, \mathrm{DEL}]^\top$ and constraint violation $\mathrm{CV}(\mathbf{X})$.
\For{\textbf{each} wind state $k \in \{1,\dots,K\}$ \textbf{in parallel} (batched on GPU)}
    \State Initialize rotor coordinates $(x_{\mathrm{eff}}, y_{\mathrm{eff}}, z_{\mathrm{eff}}) \leftarrow (x, y, 0)$ and platform pitch $\phi \leftarrow 0$.
    \For{$\ell = 1$ to $4$} \Comment{Differentiable fixed-point floating equilibrium}
        \State Rotate $(x_{\mathrm{eff}}, y_{\mathrm{eff}})$ into wind-aligned frame $(x_{\mathrm{w}}, y_{\mathrm{w}})$ via Eq.~\eqref{eq:wind_frame} and sort upstream to downstream.
        \State Update motion-enhanced ambient turbulence $I_{\mathrm{eff},\infty} \leftarrow I_k + c_{\mathrm{mot}}\overline{|\phi|}$.
        \For{each turbine $j$ in upstream-to-downstream order}
            \State Evaluate wake deficits $\delta u_{i\to j,q}$ at $3\times 3$ rotor quadrature points using wake model $\mathcal{M}$ (with smooth zero-deficit regularization).
            \State Combine deficits via SOSFS and cubic rotor averaging in Eq.~\eqref{eq:sosfs_cubic} to obtain $U_{\mathrm{eff},j}$; update $I_j$ via Eq.~\eqref{eq:ti_comb}.
            \State Compute power $P_{k,j}$ and thrust $T_{k,j}$ via Eq.~\eqref{eq:power_thrust}.
        \EndFor
        \State Compute equilibrium pitch $\phi$, surge $\Delta x_{\mathrm{w}}$, and YITuR sway $\Delta y_{\mathrm{w}}$ via Eq.~\eqref{eq:floating_eq}, saturate within $(\phi_{\max}, r_{\max})$, and rotate back to update $(x_{\mathrm{eff}}, y_{\mathrm{eff}}, z_{\mathrm{eff}})$ (including optional pitch lift $\Delta z_{\mathrm{pitch}}$).
    \EndFor
    \State Perform final consistent wake and floating evaluation at the converged pose $(x_{\mathrm{eff}}, y_{\mathrm{eff}}, z_{\mathrm{eff}}, I_{\mathrm{eff},\infty})$ to obtain $P_{k,j}$, $U_{\mathrm{eff},k,j}$, $I_{k,j}$, and equilibrium pose.
    \State Compute instantaneous turbine fatigue indices $\mathrm{DEL}_{k,i}$ via Eq.~\eqref{eq:del_inst}.
\EndFor
\State Aggregate $\mathrm{AEP}(\mathbf{X})$ via Eq.~\eqref{eq:aep} and Palmgren--Miner lifetime $\mathrm{DEL}(\mathbf{X})$ ($m=4$).
\State Compute horizontal cable length $L_{\mathrm{IAC}}(\mathbf{X})$ via exact GPU Prim MST (selection/reporting) or smooth log-sum-exp Eq.~\eqref{eq:soft_cable} (autodiff), and evaluate $C_{\mathrm{BoS}}(\mathbf{X})$ via Eq.~\eqref{eq:bos}.
\State Evaluate mooring-buffer and lease-boundary violation $\mathrm{CV}(\mathbf{X})$.
\State \Return $\mathbf{F}(\mathbf{X}) = [-\mathrm{AEP}(\mathbf{X}), C_{\mathrm{BoS}}(\mathbf{X}), \mathrm{DEL}(\mathbf{X})]^\top$ and $\mathrm{CV}(\mathbf{X})$.
\end{algorithmic}
\end{algorithm}

%% ============================================================================
\subsection{GPU-Accelerated RL-WakeX Optimization Framework}
\label{sec:MOEA}
%% ============================================================================

To solve the constrained $2N$-dimensional (up to 200-variable at 100 turbines) three-objective layout problem efficiently, RL-WakeX adopts a three-layer cooperative architecture combining GPU-vectorized constrained NSGA-II evolutionary search, reverse-mode automatic differentiation with projected Adam local refinement, and a closed-loop reinforcement learning (RL) adaptive operator selector. Each layer addresses a distinct bottleneck of utility-scale floating WFLO. As the evolutionary backbone, constrained NSGA-II maintains global exploration and Pareto front diversity across multimodal wake landscapes and nonconvex lease boundaries. All population evaluations execute in parallel on the GPU with bounded batch sizes, keeping peak GPU memory below $8~\mathrm{GB}$ on a single $24~\mathrm{GB}$ GPU even at 100 turbines (Table~\ref{tab:gpu_scalability}). Survival selection from the combined $2P$ parent and offspring pool (population size $P$) follows Deb's feasibility-first constrained domination rules~\citep{deb2002nsga2}, where feasible solutions strictly dominate infeasible ones, smaller $\mathrm{CV}$ dominates among infeasible solutions, and standard Pareto dominance applies among feasible solutions, with exact non-dominated sorting and per-front crowding distance computed entirely on the GPU. Complementing global search, projected Adam exploits exact $2N$-dimensional gradients from \texttt{WakeX} to accelerate continuous convergence where stochastic crossover stalls. Coordinating both layers across generations, the RL scheduler dynamically selects among evolutionary, feasibility-repair, and gradient refinement operators according to search progress, feasibility, and stagnation, building on bandit and RL-assisted adaptive operator selection~\citep{li2014bandits,ming2024constrained} and extending our prior single-objective RLGA~\citep{dong2026reinforcement}. The complete closed-loop workflow is summarized in Algorithm~\ref{alg:rl_wakex} and illustrated on the right side of Fig.~\ref{fig:framework}.

\paragraph{Physics-Informed Initialization and Five-Operator Action Portfolio.}
To span the three-dimensional Pareto front from generation~0, the initial population $\mathbf{X}^{(0)}$ combines 50\% jittered stratified grids, 25\% boundary-biased layouts (high-AEP prior), and 25\% substation-clustered compact layouts (low-BoS prior), followed by vectorized pairwise repulsion repair whose iteration count scales adaptively with farm size ($\max(16, \lfloor 0.8N \rfloor)$) and an initial exact-MST GPU evaluation via \texttt{WakeX}. To ensure a strictly fair comparison across all turbine scales up to 100 turbines (4,950 pairwise constraints), all compared algorithms share identical initial populations, and all purely evolutionary baselines (NSGA-II, MOEA/D, and the gradient-free RL-MOEA ablation) incorporate the same lightweight vectorized spacing repair (4 iterations per generation) so performance differences reflect genuine multi-objective search and gradient convergence rather than initialization failure.

At each generation $t$, the RL scheduler selects one operator $a_t$ from a five-operator action portfolio $\mathcal{A} = \{0, 1, 2, 3, 4\}$ designed to balance global exploration, geometric adaptation, constraint recovery, and local gradient convergence. Action~0 performs crowded binary tournament selection followed by bounded Simulated Binary Crossover (SBX, distribution index $\eta_c = 15$, crossover probability $p_{\mathrm{cx}} = 0.9$)~\citep{deb1995sbx} and polynomial mutation (distribution index $\eta_m = 20$) for broad recombination. Action~1 applies vectorized nearest-neighbor matched differential evolution (DE, scaling factor $F_{\mathrm{DE}} = 0.45$, crossover rate $\mathrm{CR} = 0.35$) with polynomial mutation to tournament-selected parents, pairing each target turbine with its spatially closest donor turbines to preserve permutation invariance over unordered wind farm layouts. Action~2 performs domain-specific spatial turbine relocation on tournament-selected parents, combining local Gaussian wake-escape perturbations (50\% probability on $\max(1, \lfloor N/8 \rfloor)$ turbines), gentle outward radial expansion for wake relief and higher AEP (25\%), and gentle contraction toward the offshore substation for lower cable and mooring BoS cost (25\%). Action~3 passes SBX offspring through 6 iterations of vectorized pairwise repulsion (safety margin $1.005$) and boundary projection to eliminate mooring-buffer clashes. Finally, Action~4 conducts differentiable memetic gradient refinement on $K_g$ elite layouts (the 3 extreme objective anchors for $-\mathrm{AEP}$, $C_{\mathrm{BoS}}$, and $\mathrm{DEL}$ plus $K_g - 3$ randomly sampled rank-0 or top-half interior elites) while filling the remaining $P - K_g$ offspring slots with SBX layouts.

For each elite $e \in \{1,\dots,K_g\}$ selected by Action~4, a normalized preference weight vector $\mathbf{w}_e$ on the three-dimensional unit simplex $\Delta^2$ is assigned (extreme anchors $[0.90, 0.05, 0.05]^\top$ and permutations for $e \le 3$; inverse-normalized geometry weights $w_{e,m} \propto (\tilde{F}_{e,m} + 0.15)^{-1}$ for interior elites, where $\tilde{F}_{e,m}$ is the normalized $m$-th objective value) so gradient descent pushes the entire three-dimensional Pareto front outward without collapsing into corners. GPU-accelerated projected Adam~\citep{kingma2015adam} minimizes the dynamically normalized augmented objective (iteration count $n_{\mathrm{steps}} = 10$, step size $0.09D$, global gradient norm clip $5.0$, constraint penalty weight $\rho_{\mathrm{CV}} = 25.0$):
\begin{equation}
    \mathcal{L}(\mathbf{X}; \mathbf{w}_e) = \sum_{m=1}^{3} w_{e,m}\frac{F_m^{\mathrm{soft}}(\mathbf{X}) - F_m^{\min}}{s_m} + \rho_{\mathrm{CV}}\,\mathrm{CV}(\mathbf{X}),
    \label{eq:grad_loss}
\end{equation}
where $F_m^{\min}$ and $s_m$ are the current feasible population minimum and normalization span of objective $m$ (falling back to the full population if no feasible layout exists yet), and $F_m^{\mathrm{soft}}$ uses the smooth cable formulation in Eq.~\eqref{eq:soft_cable}. The loop tracks the best iterate, applies 4 spacing-repair steps, and re-evaluates every refined layout with the \emph{exact} GPU Prim MST prior to NSGA-II survival, ensuring zero surrogate bias in the final Pareto front.

\paragraph{Adaptive Operator Selection via Q-Learning and UCB.}
Following bandit and RL-assisted adaptive operator selection principles~\citep{li2014bandits,ming2024constrained} and extending our earlier RLGA framework~\citep{dong2026reinforcement} to multi-objective memetic search, a tabular Q-learning agent~\citep{watkins1992qlearning} observes a compact 12-state representation $s_t \in \{0,\dots,11\}$. This compact tabular formulation is chosen over deep RL to ensure sample-efficient online adaptation within $60$ to $100$ generations without offline pre-training. Specifically, $s_t$ encodes normalized optimization progress ($p_t = (t-1)/(G-1) \in \{[0,0.33), [0.33,0.67), [0.67,1]\}$, where $t$ is the current generation and $G$ is total generations), current population feasibility ratio ($\mathrm{feas}_{t-1} < 0.80$ vs.\ $\ge 0.80$), and hypervolume stagnation ($<3$ vs.\ $\ge 3$ consecutive non-improving generations). After trying each unvisited operator once in state $s_t$, action selection takes a random operator with linearly decaying probability $\epsilon$ ($0.25 \to 0.05$) and otherwise selects via an Upper Confidence Bound (UCB) policy~\citep{auer2002ucb}:
\begin{equation}
    a_t = \arg\max_{a \in \mathcal{A}} \left( Q(s_t, a) + c_{\mathrm{UCB}}\sqrt{\frac{\ln(N(s_t) + 1)}{\max(N(s_t, a), 1)}} \right),
    \label{eq:ucb_select}
\end{equation}
where $Q(s_t, a)$ is the action-value estimate, $c_{\mathrm{UCB}} = 0.35$ is the exploration weight, $N(s_t) = \sum_{a \in \mathcal{A}} N(s_t, a)$ is the visit count of state $s_t$, and $N(s_t, a)$ is the count of selecting action $a$ in state $s_t$. At the end of generation $t$, the agent receives a scale-invariant multi-objective reward $R_t$ combining exact 3D hypervolume gain ($\mathrm{HV}_t$), feasible rank-0 offspring rate ($r_{\mathrm{surv},t}$), and feasibility recovery (feasibility increment $\Delta\mathrm{feas}_t = \max(\mathrm{feas}_t - \mathrm{feas}_{t-1}, 0)$ and population-mean violation reduction $\Delta\overline{\mathrm{CV}}_t = \max(\overline{\mathrm{CV}}_{t-1} - \overline{\mathrm{CV}}_t, 0)$, gated by the indicator function $\mathbb{I}(\mathrm{feas}_{t-1} < 1)$):
\begin{equation}
    R_t = \min\!\left(10\,\frac{\max(\mathrm{HV}_t - \mathrm{HV}_{t-1}, 0)}{\max(\mathrm{HV}_{t-1}, 10^{-12})},\; 2.0\right) + 0.5\,r_{\mathrm{surv},t} + \mathbb{I}(\mathrm{feas}_{t-1} < 1)\!\left(\Delta\mathrm{feas}_t + 0.5\,\frac{\Delta\overline{\mathrm{CV}}_t}{\overline{\mathrm{CV}}_{t-1}}\right),
    \label{eq:rl_reward}
\end{equation}
updating $Q(s_t, a_t) \leftarrow Q(s_t, a_t) + \alpha_{\mathrm{RL}}\big(R_t + \gamma_{\mathrm{RL}}\max_{a'} Q(s_{t+1}, a') - Q(s_t, a_t)\big)$ with learning rate $\alpha_{\mathrm{RL}} = 0.25$ and discount factor $\gamma_{\mathrm{RL}} = 0.85$.

Multi-objective performance is evaluated using exact 3D Hypervolume ($\mathrm{HV}_{3\mathrm{D}}$)~\citep{zitzler2003performance} computed via deterministic $z$-plane sweep and exact 2D staircase integration (zero Monte Carlo variance), normalized Inverted Generational Distance ($\mathrm{IGD}$, lower is better) against the combined non-dominated front across all compared algorithms, and Schott's normalized Spacing (lower indicates a more uniform Pareto distribution).

\begin{algorithm}[!htbp]
\caption{RL-WakeX: GPU-accelerated reinforcement learning-guided hybrid multi-objective floating wind farm layout optimization.}
\label{alg:rl_wakex}
\footnotesize
\begin{algorithmic}[1]
\Require Wind rose $\{(U_k,\theta_k,I_k,p_k)\}_{k=1}^{K}$, lease domain $\Omega$, bathymetry $h(x,y)$, turbine parameters, population size $P$, generations $G$, gradient elite batch size $K_g$.
\Ensure Feasible three-dimensional Pareto-optimal floating layout set $\mathcal{P}^*$.
\State Generate physics-informed initial population $\mathbf{X}^{(0)} \in \Omega^{P \times N \times 2}$ (50\% jittered grid, 25\% boundary-biased, 25\% substation-clustered) and apply $\max(16,\lfloor 0.8N \rfloor)$ vectorized repulsion-repair steps.
\State Evaluate $\mathbf{X}^{(0)}$ in parallel on GPU via \texttt{WakeX} (Algorithm~\ref{alg:wakex}, using exact GPU Prim MST) to obtain $\mathbf{F}^{(0)}$ and $\mathrm{CV}^{(0)}$.
\State Initialize Q-table $Q(s,a) \leftarrow 0$, visit counts $N(s,a) \leftarrow 0$ for all $s \in \{0,\dots,11\}$, $a \in \mathcal{A}$; compute initial hypervolume $\mathrm{HV}_0$, feasibility ratio $\mathrm{feas}_0$, mean violation $\overline{\mathrm{CV}}_0$, and stagnation counter $\tau \leftarrow 0$.
\For{$t = 1$ to $G$}
    \State Compute constrained non-dominated ranks and per-front crowding distances on GPU.
    \State Encode discrete state $s_t$ from progress $p_t = (t-1)/(G-1)$, feasibility ratio $\mathrm{feas}_{t-1}$, and stagnation $\tau$.
    \State Select operator $a_t \in \{0,1,2,3,4\}$ via decaying $\epsilon$-greedy and UCB policy in Eq.~\eqref{eq:ucb_select}.
    \If{$a_t = 0$}
        \State Generate $P$ offspring $\mathbf{X}_{\mathrm{off}}$ via crowded binary tournament, SBX, and polynomial mutation.
    \ElsIf{$a_t = 1$}
        \State Generate $P$ offspring from tournament-selected parents via nearest-neighbor matched DE and polynomial mutation.
    \ElsIf{$a_t = 2$}
        \State Generate $P$ offspring from tournament-selected parents via local wake-escape jitter (50\%), outward expansion (25\%), and substation contraction (25\%).
    \ElsIf{$a_t = 3$}
        \State Generate SBX offspring and apply 6 vectorized spacing-repair and boundary-projection iterations.
    \ElsIf{$a_t = 4$}
        \State Select $K_g$ elites (3 extreme objective anchors and $K_g-3$ interior elites) and assign preference weights $\mathbf{w}_e \in \Delta^2$.
        \State Run $n_{\mathrm{steps}}$ reverse-mode autodiff projected Adam steps minimizing smooth-cable loss $\mathcal{L}(\mathbf{X};\mathbf{w}_e)$ in Eq.~\eqref{eq:grad_loss}, followed by 4 light spacing-repair steps; combine with $P - K_g$ SBX offspring to form $\mathbf{X}_{\mathrm{off}}$.
    \EndIf
    \State Evaluate $\mathbf{X}_{\mathrm{off}}$ on GPU via \texttt{WakeX} (Algorithm~\ref{alg:wakex}) with \emph{exact} Prim MST to obtain $(\mathbf{F}_{\mathrm{off}}, \mathrm{CV}_{\mathrm{off}})$.
    \State Select next population $(\mathbf{X}^{(t)}, \mathbf{F}^{(t)}, \mathrm{CV}^{(t)})$ of size $P$ from parent $\cup$ offspring ($2P$) via Deb's feasibility-first constrained non-dominated sorting and crowding distance.
    \State Compute $\mathrm{HV}_t$, feasible rank-0 offspring rate $r_{\mathrm{surv},t}$, feasibility ratio $\mathrm{feas}_t$, update stagnation $\tau$, and encode next state $s_{t+1}$.
    \State Compute multi-objective reward $R_t$ via Eq.~\eqref{eq:rl_reward}, increment $N(s_t, a_t)$, and update $Q(s_t, a_t)$ via tabular Q-learning.
\EndFor
\State \Return Feasible rank-0 non-dominated Pareto layouts $\mathcal{P}^* \subseteq \mathbf{X}^{(G)}$.
\end{algorithmic}
\end{algorithm}
\FloatBarrier

\section{Verifications}
\label{sec:Verifications}

To establish the reliability of both the physical wake model module and the optimization framework prior to large-scale engineering studies, this section conducts a three-stage verification. Sections~\ref{subsec:validation} and~\ref{subsec:iea37_val} validate \texttt{WakeX} wake physics and its single-objective differentiable hybrid optimizer against FLORIS, PyWake, and IEA Wind Task~37. Section~\ref{subsec:moea_bench} then verifies the complete tri-objective RL-WakeX framework on a 16-turbine floating wind farm.
\subsection{Validation of \texttt{WakeX} Against FLORIS and PyWake}
\label{subsec:validation}

The steady wake physics of \texttt{WakeX} is validated against two open-source reference codes, NREL FLORIS~v4.7~\citep{floris2024} and DTU PyWake~2.6~\citep{pywake2023}. All three codes share identical NREL~5~MW $C_P/C_T$ tables, $U_\infty = 9.0~\mathrm{m/s}$, and $I_\infty = 6\%$. The NREL~5~MW turbine is chosen because it is natively available in both reference codes, so any discrepancy can be attributed to the wake implementation rather than to turbine data. The validation follows a bottom-up sequence in which each test relies on the accuracy established by the previous one: single-turbine wake profiles, multi-turbine superposition and yaw steering in a three-turbine row, farm-level power over a full wind rose together with computational cost, and finally the accuracy of the gradients used by the optimizer. Throughout this section, rotor-averaged wind-speed accuracy is quantified by the mean absolute error (MAE) $U_{\mathrm{MAE}} = \frac{1}{N}\sum_{i=1}^{N}|U_{\mathrm{eff},i} - U_{\mathrm{eff},i}^{\mathrm{ref}}|$, and normalized spanwise velocity profile accuracy by $\mathrm{MAE} = \frac{1}{M}\sum_{m=1}^{M}|\hat{u}_m - u_m^{\mathrm{ref}}|$ across $y/D \in [-1.8, +1.8]$, where $\hat{u}_m = U_m / U_\infty$ and $u_m^{\mathrm{ref}}$ denote the \texttt{WakeX} and reference normalized velocities.

\begin{figure}[pos=htbp]
    \centering
    \includegraphics[width=0.75\textwidth]{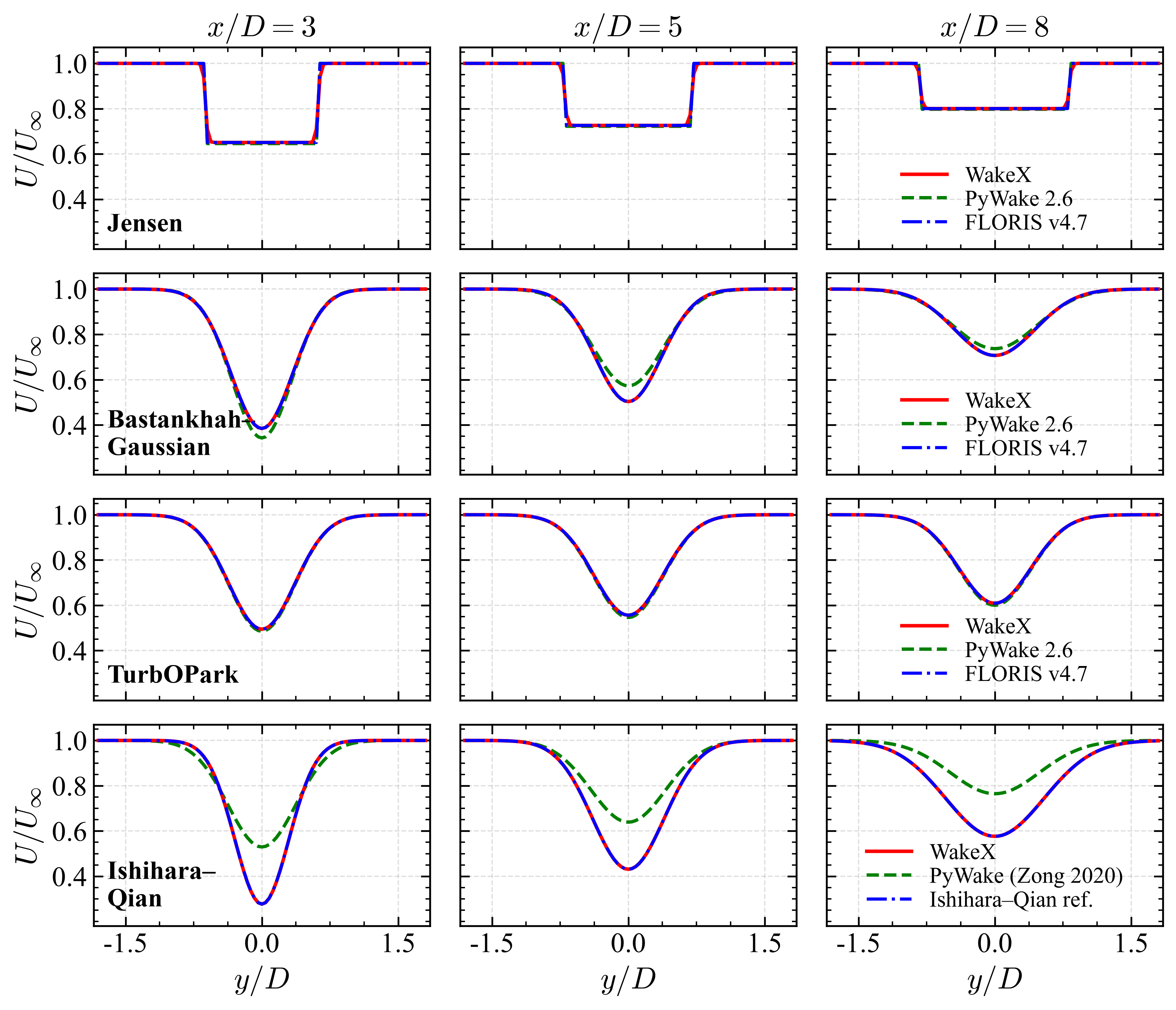}
    \caption{Spanwise velocity profiles ($U/U_\infty$) of a single NREL~5~MW turbine predicted by \texttt{WakeX}, FLORIS (or the exact Ishihara--Qian analytical solution), and PyWake at downstream distances $x/D = 3, 5,$ and $8$ ($U_\infty = 9~\mathrm{m/s}$, $I_\infty = 6\%$).}
    \label{fig:three_way}
\end{figure}

\textbf{Single-turbine wake profiles.} Fig.~\ref{fig:three_way} and the left half of Table~\ref{tab:three_way} compare spanwise velocity profiles at $x/D \in \{3, 5, 8\}$ for all five steady wake models against FLORIS (or the exact Ishihara--Qian~\citep{ishihara2018new} analytical formula) and PyWake. The present \texttt{WakeX} achieves normalized velocity $\mathrm{MAE} < 10^{-4}$ for Gauss, GCH, TurbOPark, and Ishihara--Qian, and $0.0016$ to $0.0027$ for the smoothed top-hat Jensen model, where the slight difference stems from the differentiable edge smoothing introduced to eliminate step discontinuities across the wake boundary. Under zero yaw ($\gamma = 0^\circ$), single-turbine GCH collapses identically to Bastankhah--Gaussian because yaw-induced tip-vortex circulation vanishes ($\Gamma_{\mathrm{top}} \propto \sin\gamma = 0$). Fig.~\ref{fig:three_way} therefore displays four distinct profile families, while Table~\ref{tab:three_way} reports all five models. PyWake does not provide the GCH model, and neither FLORIS nor PyWake implements the Ishihara--Qian deficit. \texttt{WakeX} is therefore verified directly against the exact Ishihara--Qian equations, while the empirical Gaussian model of Zong and Port{\'e}-Agel~\citep{zong2020momentum} available in PyWake is shown in Fig.~\ref{fig:three_way} only as an additional reference.
\begin{table}[pos=htbp]
\centering
\caption{Spanwise wake profile errors and three-turbine $5D$ aligned row power predicted by \texttt{WakeX}, FLORIS, and PyWake (NREL~5~MW, $U_\infty = 9~\mathrm{m/s}$, $I_\infty = 6\%$, $\gamma = 0^\circ$).}
\label{tab:three_way}
\footnotesize
\setlength{\tabcolsep}{4pt}
\begin{tabular}{llcccccc}
\toprule
\multirow{2}{*}{Wake model} & \multirow{2}{*}{Profile reference} & \multicolumn{3}{c}{Profile MAE [--]} & \multicolumn{3}{c}{Row power [MW]} \\
\cmidrule(lr){3-5}\cmidrule(lr){6-8}
 & & $x/D=3$ & $x/D=5$ & $x/D=8$ & \texttt{WakeX} & FLORIS & PyWake \\
\midrule
Jensen & FLORIS & 0.0027 & 0.0021 & 0.0016 & 4.169 & 4.195 & 4.172 \\
Bastankhah--Gaussian & FLORIS & $<10^{-4}$ & $<10^{-4}$ & $<10^{-4}$ & 4.039 & 4.070 & 4.034 \\
GCH & FLORIS & $<10^{-4}$ & $<10^{-4}$ & $<10^{-4}$ & 4.047 & 4.077 & --- \\
TurbOPark & FLORIS & $<10^{-4}$ & $<10^{-4}$ & $<10^{-4}$ & 3.719 & 3.731 & 3.153 \\
Ishihara--Qian & Analytical~\citep{ishihara2018new} & $<10^{-4}$ & $<10^{-4}$ & $<10^{-4}$ & 3.177 & --- & --- \\
\bottomrule
\end{tabular}
\end{table}

\begin{figure}[pos=htbp]
    \centering
    \includegraphics[width=0.84\textwidth]{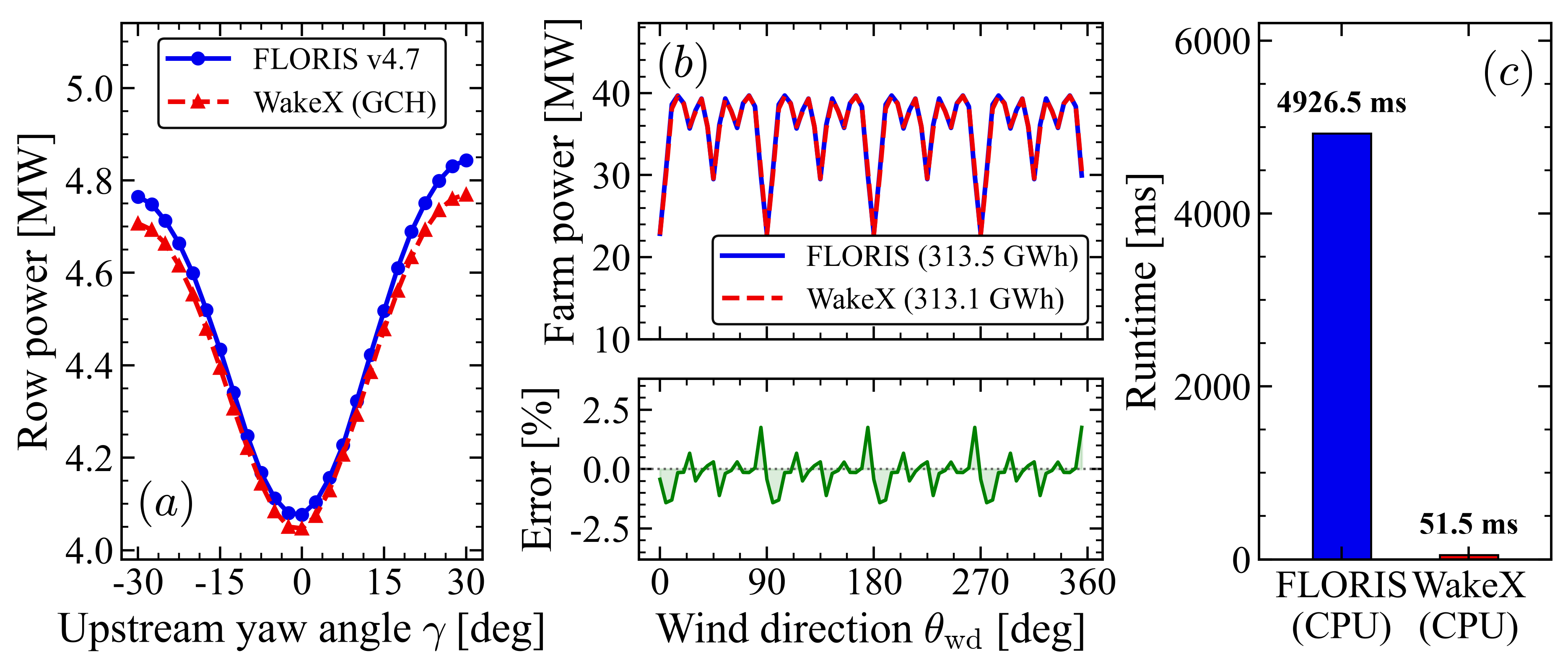}
    \caption{Comparison of \texttt{WakeX} and FLORIS for NREL~5~MW turbines ($U_\infty = 9~\mathrm{m/s}$, $I_\infty = 6\%$): (a) three-turbine $5D$ row power versus upstream yaw angle (GCH), (b) 16-turbine $4\times 4$ farm power and relative error across 72 wind directions, and (c) CPU runtime for 64 layouts $\times$ 12 directions $\times$ 16 turbines.}
    \label{fig:floris_val}
\end{figure}

\textbf{Multi-turbine superposition and yaw steering.} Building on the single-wake accuracy, the right half of Table~\ref{tab:three_way} and Table~\ref{tab:floris_val} test wake superposition and rotor averaging in a three-turbine $5D$ aligned row, where Rel.\ error in Table~\ref{tab:floris_val} reports the relative power difference of \texttt{WakeX} with respect to FLORIS. \texttt{WakeX} reproduces FLORIS row power within $-0.62\%$ to $-0.74\%$ for Jensen, Bastankhah--Gaussian, and GCH with $U_{\mathrm{MAE}} < 10^{-3}~\mathrm{m/s}$. This small residual arises from linear interpolation of $C_P$ in \texttt{WakeX} compared with direct interpolation of the power table in FLORIS. The larger difference from PyWake for TurbOPark reflects a different model parameterization in PyWake rather than an implementation error, because the corresponding single-wake profile already matches the reference equations. Likewise, the Zong--Port{\'e}-Agel model in PyWake predicts faster near-wake recovery and therefore a higher row power ($4.169~\mathrm{MW}$) than the Ishihara--Qian model in \texttt{WakeX} ($3.177~\mathrm{MW}$). Because yaw steering is the mechanism later coupled to floating YITuR (Section~\ref{subsec:yitur_scale}), a full $-30^\circ$ to $+30^\circ$ GCH yaw sweep is also performed (Fig.~\ref{fig:floris_val}a). Both codes predict higher row power for positive than for negative yaw angles because of the clockwise rotation of the wake. Specifically, the power difference between $+30^\circ$ and $-30^\circ$ is $0.063~\mathrm{MW}$ in \texttt{WakeX} and $0.079~\mathrm{MW}$ in FLORIS.

\textbf{Farm-level power and computational cost.} Combining validated wake fields and superposition, a 16-turbine $4\times 4$ farm is evaluated over 72 wind directions ($5^\circ$ resolution) with GCH. The directional power agrees with FLORIS across the full wind rose (Fig.~\ref{fig:floris_val}b), and the resulting AEP differs by only $-0.15\%$ ($313.1~\mathrm{GWh}$ vs.\ $313.5~\mathrm{GWh}$, Table~\ref{tab:floris_val}). For the same physics, \texttt{WakeX} evaluates 64 layouts $\times$ 12 directions $\times$ 16 turbines in $51.5~\mathrm{ms}$ versus $4926.5~\mathrm{ms}$ for FLORIS on a single CPU (Fig.~\ref{fig:floris_val}c), a $95.7\times$ speedup before any GPU acceleration (GPU scaling is reported in Section~\ref{subsec:scalability_5090d}).

\begin{table}[pos=htbp]
\centering
\caption{Comparison of \texttt{WakeX} and FLORIS power predictions for the three-turbine $5D$ row and the 16-turbine $4\times 4$ farm (NREL~5~MW, $U_\infty = 9~\mathrm{m/s}$, $I_\infty = 6\%$).}
\label{tab:floris_val}
\footnotesize
\setlength{\tabcolsep}{4.5pt}
\begin{tabular}{lcccc}
\toprule
Case & FLORIS power [MW] & \texttt{WakeX} power [MW] & Rel.\ error [\%] & $U_{\mathrm{MAE}}$ [m/s] \\
\midrule
Three-turbine row, Jensen ($\gamma=0^\circ$) & 4.195 & 4.169 & $-0.62$ & $<10^{-3}$ \\
Three-turbine row, Bastankhah--Gaussian ($\gamma=0^\circ$) & 4.070 & 4.039 & $-0.74$ & $<10^{-3}$ \\
Three-turbine row, GCH ($\gamma=0^\circ$) & 4.077 & 4.047 & $-0.74$ & $<10^{-3}$ \\
16-turbine farm, GCH (72-direction mean) & 35.792 & 35.739 & $-0.15$ & $<10^{-3}$ \\
\bottomrule
\end{tabular}
\end{table}

\textbf{Gradient verification.} Because RL-WakeX refines layouts using gradients obtained by reverse-mode automatic differentiation, the gradients of all wake models and of the coupled floating equilibrium solver are compared with central finite-difference estimates computed in double precision. The relative differences remain below $10^{-4}$, and the gradients stay finite everywhere, including at zero velocity deficit where the square-root term of Eq.~\eqref{eq:sosfs_cubic} is singular. In addition, rotating the entire farm through eight wind directions ($0^\circ$ to $315^\circ$) changes the total farm power by less than $6~\mathrm{W}$ out of $18~\mathrm{MW}$ (relative difference of about $3\times 10^{-7}$), confirming the consistency of the coordinate transformation in Eq.~\eqref{eq:wind_frame}. Taken together, these tests show that \texttt{WakeX} reproduces the reference wake fields and farm power and provides accurate gradients at a much lower computational cost, which forms the basis for the optimizer verification in Section~\ref{subsec:iea37_val}.
\FloatBarrier

\subsection{Single-Objective Optimizer Verification on IEA Wind Task~37}
\label{subsec:iea37_val}

To independently verify the optimization framework against established external benchmarks rather than solely internal baselines, we evaluate \texttt{WakeX} on the official IEA Wind Task~37 Case Study~1 suite~\citep{baker2019best} comprising 16, 36, and 64 IEA~3.35~MW turbines (denoted 16T, 36T, and 64T, with $D=130~\mathrm{m}$) within circular boundaries of radius $R = 1.3$, $2.0$, and $3.0~\mathrm{km}$ ($2D = 260~\mathrm{m}$ minimum spacing, 16-sector wind rose at $9.8~\mathrm{m/s}$). On the official circular initial layouts, \texttt{WakeX} reproduces the official PyWake IEA Wind Task~37 Case Study~1 AEP to within $0.00002\%$ across all three scales, indicating exact aerodynamic parity with the reference wake model and power curve and ensuring a fair comparison of the optimization algorithms. Then, we validate \texttt{WakeX}'s GPU differentiable hybrid optimizer against two widely used external optimization tools, a constrained genetic algorithm (GA) in \texttt{pymoo}~\citep{blank2020pymoo} and a TOPFARM-style gradient optimizer pairing PyWake automatic differentiation (Autograd) derivatives with SciPy Sequential Least Squares Programming (SLSQP)~\citep{virtanen2020scipy}, with every final layout independently cross-evaluated by PyWake.

\begin{figure}[pos=htbp]
    \centering
    \includegraphics[width=0.90\textwidth]{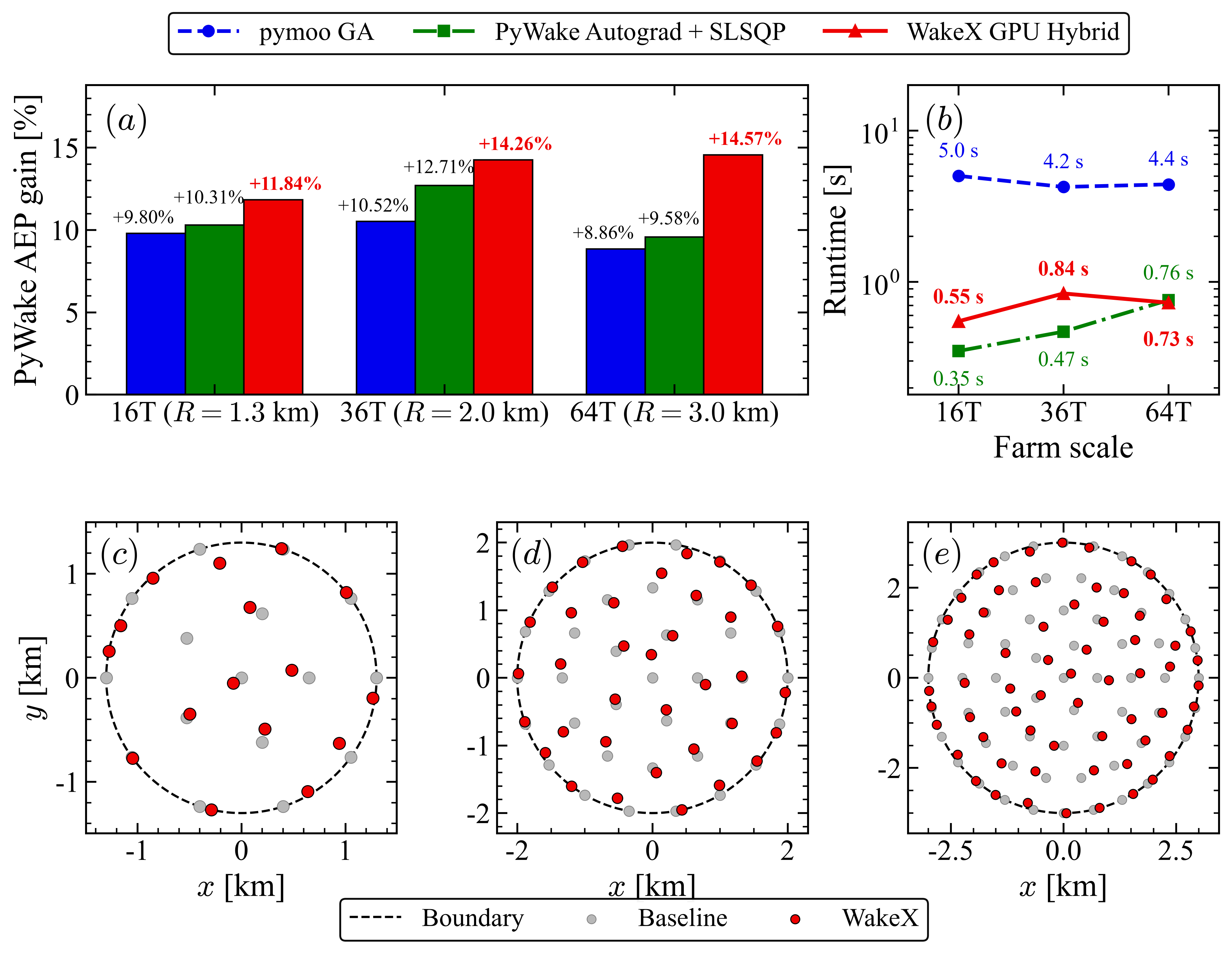}
    \caption{Verification on IEA Wind Task~37 Case Study~1: (a) PyWake-verified AEP gain over official baseline layouts, (b) wall-clock optimization runtime, and (c--e) optimized layouts obtained by \texttt{WakeX}.}
    \label{fig:iea37_val}
\end{figure}

As summarized in Table~\ref{tab:iea37_val} and Fig.~\ref{fig:iea37_val}, all compared methods strictly satisfy the circular boundary and $2D$ minimum-spacing constraints (zero maximum constraint violation, $0.000~\mathrm{m}$). In Table~\ref{tab:iea37_val}, PyWake AEP reports the final energy yield cross-evaluated in PyWake, Gain vs.\ Base denotes the percentage AEP increase over the official IEA37 baseline layout, Wake Eff.\ denotes wake efficiency (the ratio of actual farm AEP to ideal wake-free AEP), and Time gives the wall-clock optimization runtime. Across all three scales, \texttt{WakeX} achieves the highest PyWake-verified AEP gain (Fig.~\ref{fig:iea37_val}a): $+11.84\%$ at 16T ($410.39~\mathrm{GWh}$, $87.40\%$ wake efficiency), $+14.26\%$ at 36T ($843.11~\mathrm{GWh}$), and $+14.57\%$ at 64T ($1483.70~\mathrm{GWh}$, outperforming PyWake Autograd with SLSQP by $+64.7~\mathrm{GWh/yr}$ and pymoo GA by $+73.9~\mathrm{GWh/yr}$). In terms of wall-clock runtime (Fig.~\ref{fig:iea37_val}b), single-start PyWake Autograd with SLSQP terminates slightly earlier at 16T and 36T ($0.35~\mathrm{s}$ and $0.47~\mathrm{s}$ vs.\ $0.55~\mathrm{s}$ and $0.84~\mathrm{s}$) because it performs only a local search from the initial layout and converges prematurely to local optima, whereas \texttt{WakeX} combines multi-candidate global search with GPU gradient refinement and becomes faster at 64T ($0.73~\mathrm{s}$ vs.\ $0.76~\mathrm{s}$) as problem dimensionality grows. Figs.~\ref{fig:iea37_val}c--e compare the optimized \texttt{WakeX} layouts (red circles) with the official baseline layouts (gray circles), showing that turbines migrate toward the circular boundary and stagger across prevailing wind sectors to minimize multi-turbine wake overlap.

\begin{table}[pos=htbp]
\centering
\caption{Verification on IEA Wind Task~37 Case Study~1 with final AEPs independently cross-evaluated in PyWake.}
\label{tab:iea37_val}
\footnotesize
\setlength{\tabcolsep}{5.5pt}
\begin{tabular}{llcccc}
\toprule
Scale & Method & PyWake AEP & Gain vs.\ Base & Wake Eff. & Time \\
 & & [GWh] & [\%] & [\%] & [s] \\
\midrule
\multirow{4}{*}{16T ($R=1.3~\mathrm{km}$)} & IEA37 Baseline & 366.94 & $+0.00$ & 78.15 & --- \\
 & \texttt{pymoo} GA & 402.89 & $+9.80$ & 85.81 & 5.03 \\
 & PyWake Autograd + SLSQP & 404.77 & $+10.31$ & 86.21 & \textbf{0.35} \\
 & \textbf{\texttt{WakeX} GPU Hybrid} & \textbf{410.39} & \textbf{+11.84} & \textbf{87.40} & 0.55 \\
\midrule
\multirow{4}{*}{36T ($R=2.0~\mathrm{km}$)} & IEA37 Baseline & 737.88 & $+0.00$ & 69.85 & --- \\
 & \texttt{pymoo} GA & 815.52 & $+10.52$ & 77.19 & 4.25 \\
 & PyWake Autograd + SLSQP & 831.67 & $+12.71$ & 78.72 & \textbf{0.47} \\
 & \textbf{\texttt{WakeX} GPU Hybrid} & \textbf{843.11} & \textbf{+14.26} & \textbf{79.81} & 0.84 \\
\midrule
\multirow{4}{*}{64T ($R=3.0~\mathrm{km}$)} & IEA37 Baseline & 1294.97 & $+0.00$ & 68.95 & --- \\
 & \texttt{pymoo} GA & 1409.76 & $+8.86$ & 75.06 & 4.42 \\
 & PyWake Autograd + SLSQP & 1418.97 & $+9.58$ & 75.55 & 0.76 \\
 & \textbf{\texttt{WakeX} GPU Hybrid} & \textbf{1483.70} & \textbf{+14.57} & \textbf{79.00} & \textbf{0.73} \\
\bottomrule
\end{tabular}
\end{table}

\subsection{Tri-Objective RL-WakeX Verification on a 16-Turbine FOWF}
\label{subsec:moea_bench}

Building on the verification of the \texttt{WakeX} wake model (Section~\ref{subsec:validation}) and its single-objective hybrid optimizer (Section~\ref{subsec:iea37_val}), this subsection validates the complete tri-objective RL-WakeX framework on a 16-turbine IEA~15~MW floating wind farm. The square lease spans $27.2D \times 27.2D$ ($6.53 \times 6.53~\mathrm{km}$) over a continuously sloping seabed whose water depth increases linearly from $180~\mathrm{m}$ at the western boundary to $275~\mathrm{m}$ toward the northeast, directly affecting local mooring cost through Eq.~\eqref{eq:bos}. An offshore substation is placed near the shallower western side at $(0.98~\mathrm{km}, 3.26~\mathrm{km})$, and the site is forced by a 12-sector bimodal wind rose with a prevailing west-southwest ($240^\circ$) wind direction ($U \in [8.6, 10.0]~\mathrm{m/s}$, $I_\infty = 6.5\%$) subject to $5D = 1200~\mathrm{m}$ minimum spacing and mooring-buffer constraints. Five algorithms are compared from identical initial populations (population size $P = 32$ and $G = 40$ generations) over five random seeds ($42$--$46$) on an NVIDIA RTX~5090D GPU: NSGA-II, MOEA/D, RL-MOEA (without gradient refinement), equal-gradient-budget Multi-Start Adam (MS-Adam, using 128 layout refinements to match the elite gradient budget of RL-WakeX), and the proposed RL-WakeX. All purely evolutionary baselines include the same lightweight spacing repair so that every method maintains $100\%$ layout feasibility.

\begin{figure}[pos=!t]
    \centering
    \includegraphics[width=0.82\textwidth]{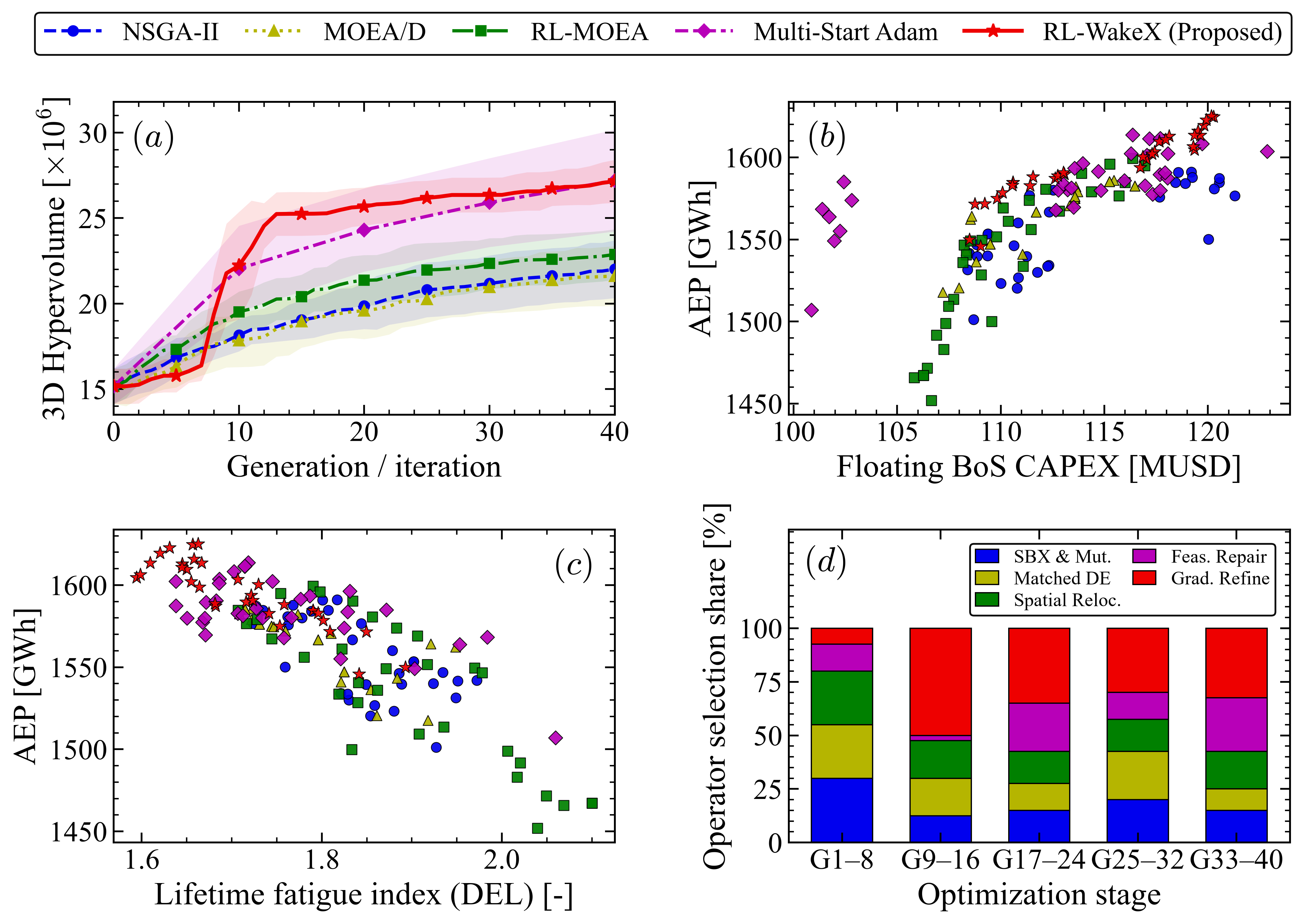}
    \caption{Multi-objective optimization verification on the 16-turbine IEA~15~MW FOWF: (a) exact 3D hypervolume convergence, (b) AEP versus floating BoS CAPEX Pareto projection, (c) AEP versus lifetime DEL projection, and (d) adaptive RL operator selection share across optimization stages.}
    \label{fig:moea_bench}
\end{figure}

Table~\ref{tab:moea_results} and Fig.~\ref{fig:moea_bench} summarize the five-seed comparison, showing that combining RL adaptive scheduling with differentiable gradient refinement achieves the best overall balance of Pareto quality, stability, and speed. In Table~\ref{tab:moea_results}, $\mathrm{HV}_{3\mathrm{D}}$ denotes the exact 3D hypervolume (higher is better), $\Delta\mathrm{HV}$ reports the percentage hypervolume change relative to NSGA-II, and $p$-val gives the one-sided paired Wilcoxon signed-rank test $p$-value comparing each baseline against RL-WakeX across the five seeds (with ``---'' marking the RL-WakeX reference row). The remaining columns report normalized IGD, Schott's Pareto Spacing, the extreme Max AEP, Min DEL, and Min LCOE values achieved along each feasible Pareto front, and end-to-end runtime (Time), where downward arrows ($\downarrow$) indicate metrics for which lower values are better. Under shared lightweight spacing repair, adding RL adaptive operator selection (RL-MOEA) improves mean 3D hypervolume by $+3.91\%$ over NSGA-II ($22.88$ vs.\ $22.01 \times 10^6$, outperforming NSGA-II on all five seeds) and by $+5.83\%$ over MOEA/D ($21.62 \times 10^6$) in nearly identical runtime ($6.3~\mathrm{s}$ vs.\ $5.9~\mathrm{s}$). Coupling differentiable gradient-based refinement in RL-WakeX further lifts mean 3D hypervolume to $27.16 \times 10^6$ (Fig.~\ref{fig:moea_bench}a). This represents gains of $+23.37\%$ over NSGA-II, $+25.64\%$ over MOEA/D, and $+18.72\%$ over RL-MOEA, with one-sided paired Wilcoxon $p = 0.0312 < 0.05$ against all three evolutionary baselines.

Equal-budget MS-Adam attains a similar mean 3D hypervolume ($27.20 \times 10^6$) by pushing a subset of runs into the low-BoS corner (Fig.~\ref{fig:moea_bench}b), but its cross-seed standard deviation is $2.4\times$ larger ($\pm 2.98$ vs.\ $\pm 1.25 \times 10^6$). By contrast, RL-WakeX runs $33\%$ faster ($26.9~\mathrm{s}$ vs.\ $40.2~\mathrm{s}$) and outperforms MS-Adam on every other metric, yielding $16\%$ lower IGD ($0.135$ vs.\ $0.160$), $21\%$ more uniform Pareto spacing ($0.093$ vs.\ $0.118$), $+6.7~\mathrm{GWh/yr}$ higher maximum AEP ($1625.8$ vs.\ $1619.1~\mathrm{GWh}$), lower DEL ($1.574$ vs.\ $1.595$), and lower LCOE ($53.44$ vs.\ $53.68~\mathrm{\$/MWh}$). Physically, Fig.~\ref{fig:moea_bench}c confirms that wake-avoiding high-AEP layouts also experience lower fatigue DEL ($1.57$ to $1.66$), whereas compact substation-clustered layouts suffer stronger wake-added turbulence and higher DEL ($1.85$ to $1.95$). As shown in Fig.~\ref{fig:moea_bench}d, the Q-learning and UCB scheduler adapts naturally across the search, prioritizing global evolutionary exploration in early generations (G1--G8), increasing gradient-based elite refinement during mid-search (G9--G16), and shifting back toward crossover, differential evolution, and feasibility repair in late generations (G25--G40).

\begin{table}[pos=htbp]
\centering
\caption{Comparison of multi-objective optimization algorithms on the 16-turbine IEA~15~MW sloped-seabed FOWF.}
\label{tab:moea_results}
\footnotesize
\setlength{\tabcolsep}{2.0pt}
\begin{tabular}{lccccccccc}
\toprule
Algorithm & $\mathrm{HV}_{3\mathrm{D}}$ & $\Delta\mathrm{HV}$ & $p$-val & IGD & Spacing & Max AEP & Min DEL & Min LCOE & Time \\
 & [$\times 10^6$] & [\%] & & ($\downarrow$) & ($\downarrow$) & [GWh] & ($\downarrow$) & [\$/MWh] & [s] \\
\midrule
NSGA-II & $22.01\!\pm\!1.69$ & $+0.00$ & 0.0312 & $0.305\!\pm\!0.083$ & $0.095\!\pm\!0.007$ & $1593.6\!\pm\!4.4$ & $1.698\!\pm\!0.015$ & $54.47\!\pm\!0.17$ & $5.9\!\pm\!0.1$ \\
MOEA/D & $21.62\!\pm\!1.74$ & $-1.81$ & 0.0312 & $0.370\!\pm\!0.082$ & $0.200\!\pm\!0.042$ & $1593.2\!\pm\!6.4$ & $1.698\!\pm\!0.029$ & $54.43\!\pm\!0.22$ & $5.3\!\pm\!0.2$ \\
RL-MOEA & $22.88\!\pm\!1.48$ & $+3.91$ & 0.0312 & $0.311\!\pm\!0.088$ & $\mathbf{0.060\!\pm\!0.005}$ & $1589.2\!\pm\!5.5$ & $1.701\!\pm\!0.018$ & $54.61\!\pm\!0.20$ & $6.3\!\pm\!1.1$ \\
MS-Adam & $\mathbf{27.20\!\pm\!2.98}$ & $\mathbf{+23.57}$ & 0.7812 & $0.160\!\pm\!0.098$ & $0.118\!\pm\!0.057$ & $1619.1\!\pm\!3.6$ & $1.595\!\pm\!0.028$ & $53.68\!\pm\!0.12$ & $40.2\!\pm\!0.4$ \\
\textbf{RL-WakeX} & $27.16\!\pm\!1.25$ & $+23.37$ & --- & $\mathbf{0.135\!\pm\!0.076}$ & $0.093\!\pm\!0.016$ & $\mathbf{1625.8\!\pm\!2.9}$ & $\mathbf{1.574\!\pm\!0.019}$ & $\mathbf{53.44\!\pm\!0.12}$ & $26.9\!\pm\!1.0$ \\
\bottomrule
\end{tabular}
\end{table}

\begin{figure}[pos=!b]
    \centering
    \includegraphics[width=0.92\textwidth]{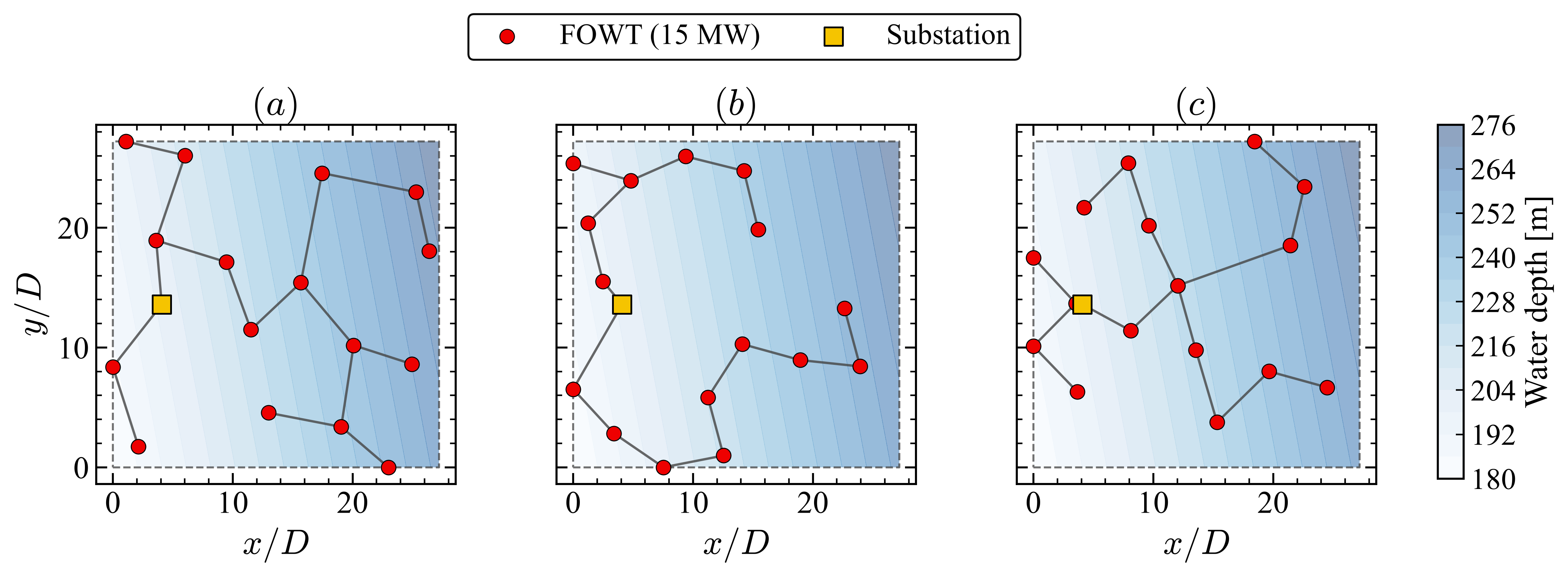}
    \caption{Representative Pareto-optimal 16-turbine IEA~15~MW FOWF layouts obtained by RL-WakeX with exact Prim MST inter-array cable routing over sloped bathymetry (lighter to darker blue background shading indicates water depth increasing from $180$ to $275~\mathrm{m}$): (a) Max-AEP extreme, (b) Min-BoS-Cost extreme, and (c) Balanced Knee layout.}
    \label{fig:pareto_layouts}
\end{figure}

To examine how these tri-objective trade-offs manifest in physical wind farm geometry, Fig.~\ref{fig:pareto_layouts} displays three representative Pareto-optimal layouts obtained by RL-WakeX overlaid on seabed water-depth contours (where lighter to darker blue background shading denotes water depth increasing continuously from $180~\mathrm{m}$ to $275~\mathrm{m}$) and exact Prim MST dynamic cable topologies. The \emph{Max-AEP} design (Fig.~\ref{fig:pareto_layouts}a) disperses turbines toward the lease perimeter to minimize wake overlap across all 12 wind sectors, reaching an AEP of $1625.1~\mathrm{GWh}$, a BoS cost of $120.2~\mathrm{M\$}$, a fatigue index of $\mathrm{DEL} = 1.663$, and an LCOE of $53.5~\mathrm{\$/MWh}$. Conversely, the \emph{Min-BoS-Cost} design (Fig.~\ref{fig:pareto_layouts}b) concentrates turbines over the shallower western seabed ($180$ to $225~\mathrm{m}$, lighter blue region) and closer to the offshore substation, lowering BoS cost by $\$11.7\mathrm{M}$ to $108.5~\mathrm{M\$}$ at the expense of reduced energy yield ($1549.8~\mathrm{GWh}$), elevated wake-induced fatigue ($\mathrm{DEL} = 1.893$), and higher LCOE ($55.6~\mathrm{\$/MWh}$). Between these extremes, the \emph{Balanced Knee} design (Fig.~\ref{fig:pareto_layouts}c) retains low fatigue ($\mathrm{DEL} = 1.681$) while achieving intermediate AEP ($1588.7~\mathrm{GWh}$), BoS cost ($112.7~\mathrm{M\$}$), and LCOE ($54.4~\mathrm{\$/MWh}$).

In summary, the three-stage verification in Section~\ref{sec:Verifications} confirms the reliability of both the physical solver and the optimization framework. \texttt{WakeX} reproduces reference FLORIS and PyWake wake profiles, yaw-steering asymmetry, farm AEP, and double-precision gradients at a $95.7\times$ CPU speedup (Section~\ref{subsec:validation}). On IEA Wind Task~37, its single-objective differentiable hybrid optimizer produces zero-violation layouts with higher PyWake-verified AEP than external \texttt{pymoo} GA and PyWake SLSQP baselines across 16 to 64 turbines (Section~\ref{subsec:iea37_val}). On the 16-turbine floating benchmark, the complete tri-objective RL-WakeX framework also outperforms both evolutionary and multi-start gradient baselines in Pareto convergence, uniformity, stability, and runtime (Section~\ref{subsec:moea_bench}). With wake physics and optimization accuracy established, Section~\ref{sec:Results} presents the coupled floating wind farm results, utility-scale optimization performance, and realistic offshore engineering applications.

%% ============================================================================
\section{Results and Discussion}
\label{sec:Results}
%% ============================================================================

Having verified the \texttt{WakeX} wake model and the RL-WakeX optimization framework in Section~\ref{sec:Verifications}, this section presents the coupled floating wind farm results and evaluates their engineering application potential. We first examine how floating platform motion alters aerodynamic wake steering across 5~MW, 15~MW, and 22~MW turbines (Section~\ref{subsec:yitur_scale}). We then evaluate GPU acceleration and tri-objective Pareto optimization for large floating wind farms from 36 to 100 turbines (Section~\ref{subsec:scalability_5090d}). Next, we assess how wake-model choice and pitch-induced vertical wake lift influence 64-turbine engineering layouts (Section~\ref{subsec:multi_wake}). Finally, we apply the framework to a realistic nonconvex 36-direction offshore site and compare 15~MW and 22~MW turbine upscaling (Section~\ref{subsec:complex_site}).

\subsection{Effects of Floating Platform Motion on Wake Steering Across 5~MW to 22~MW Turbines}
\label{subsec:yitur_scale}

We first examine how two-way quasi-static aerodynamic--platform coupling alters wake steering and effective rotor positions in a two-turbine $5D$ aligned row. To verify whether this coupling behavior holds consistently across different turbine capacities, we compare fixed-bottom and floating-coupled responses for three reference FOWTs (NREL~5~MW, IEA~15~MW, and IEA~22~MW) using the GCH wake model under freestream conditions of $U_\infty = 9~\mathrm{m/s}$ and $I_\infty = 6\%$.

\begin{figure}[pos=htbp]
    \centering
    \includegraphics[width=0.96\textwidth]{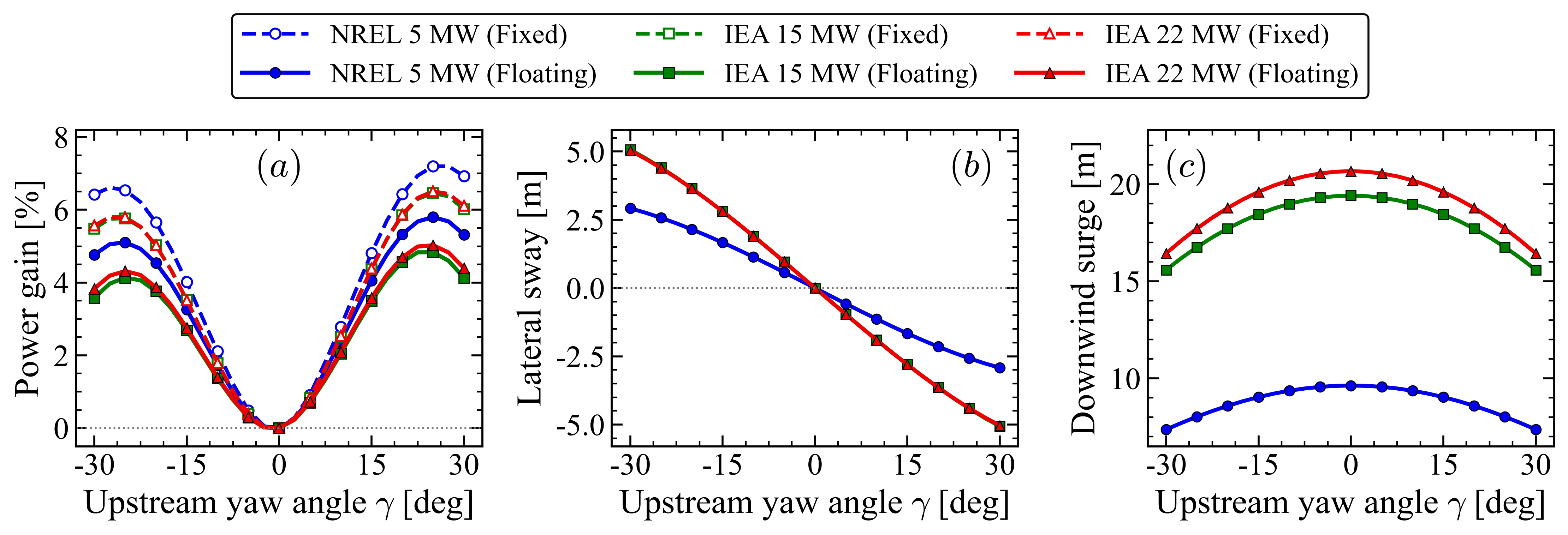}
    \caption{Fixed-bottom versus floating-coupled yaw-steering response for NREL~5~MW, IEA~15~MW, and IEA~22~MW FOWTs in a two-turbine $5D$ aligned row (GCH model, $U_\infty = 9~\mathrm{m/s}$): (a) two-turbine power gain relative to $\gamma = 0^\circ$, (b) yaw-induced lateral platform sway, and (c) downwind platform surge.}
    \label{fig:yitur}
\end{figure}

Table~\ref{tab:yitur_scale} and Fig.~\ref{fig:yitur} summarize the resulting yaw-steering performance and equilibrium platform displacements as the upstream yaw angle $\gamma$ is swept from $-30^\circ$ to $+30^\circ$. In Table~\ref{tab:yitur_scale}, $\gamma_{\mathrm{fix}}^*$ and $\gamma_{\mathrm{fl}}^*$ denote the optimal upstream yaw angles that maximize total two-turbine power for fixed-bottom (Fix) and floating-coupled (Float) turbines, respectively, while Max Gain (Fix) and Max Gain (Float) report the corresponding peak percentage increases relative to the unyawed ($\gamma = 0^\circ$) baseline. Because lateral platform sway peaks near the optimal steering angle whereas platform pitch peaks under maximum axial thrust, equilibrium surge and sway are tabulated at $\gamma = 25^\circ$ and equilibrium pitch is tabulated at $\gamma = 0^\circ$.

\begin{table}[pos=htbp]
\centering
\caption{Fixed-bottom versus floating-coupled wake-steering performance and equilibrium platform displacements for a two-turbine $5D$ aligned row across three reference FOWTs.}
\label{tab:yitur_scale}
\footnotesize
\begin{tabular}{lccccccc}
\toprule
Turbine & $\gamma_{\mathrm{fix}}^*$ & Max Gain (Fix) & $\gamma_{\mathrm{fl}}^*$ & Max Gain (Float) & Surge ($25^\circ$) & Sway ($25^\circ$) & Pitch ($0^\circ$) \\
 & [deg] & [\%] & [deg] & [\%] & [m] & [m] & [deg] \\
\midrule
NREL 5~MW & 26.2 & 7.23 & 25.0 & 5.80 & 8.02 & $-2.57$ & 2.01 \\
IEA 15~MW & 25.0 & 6.46 & 23.8 & 4.86 & 16.75 & $-4.41$ & 3.81 \\
IEA 22~MW & 25.0 & 6.51 & 23.8 & 5.04 & 17.71 & $-4.40$ & 3.71 \\
\bottomrule
\end{tabular}
\end{table}

Under steady inflow, aerodynamic thrust pushes the compliant floating platforms downwind in surge (Fig.~\ref{fig:yitur}c) and tilts them backward in pitch. At $\gamma = 0^\circ$, downwind surge reaches $19.4$ to $20.7~\mathrm{m}$ ($16.75$ to $17.71~\mathrm{m}$ at $\gamma = 25^\circ$) and platform pitch reaches $3.71^\circ$ to $3.81^\circ$ for the 15~MW and 22~MW wind turbines, compared with $9.6~\mathrm{m}$ surge ($8.02~\mathrm{m}$ at $\gamma = 25^\circ$) and $2.01^\circ$ pitch for the 5~MW wind turbine. When the upstream turbine yaws by $+\gamma$ to deflect its wake laterally toward $+y$, the lateral aerodynamic reaction force pushes its platform in the opposite direction ($-y$ YITuR sway, Fig.~\ref{fig:yitur}b). At $\gamma = 25^\circ$, this lateral sway reaches $-2.57~\mathrm{m}$ for the 5~MW turbine, and $-4.41~\mathrm{m}$ and $-4.40~\mathrm{m}$ for the 15~MW and 22~MW turbines, respectively (reaching up to $\pm 5.1~\mathrm{m}$ at $\pm 30^\circ$). Because opposing platform sway shifts the wake origin back toward the downstream rotor, it partially offsets aerodynamic wake deflection. Consequently, Fig.~\ref{fig:yitur}a shows that floating turbines (solid curves) consistently achieve lower two-turbine power gains than fixed-bottom turbines (dashed curves), attenuating peak steering gain by $1.4$ to $1.6$ percentage points (from $6.46\%$ to $7.23\%$ down to $4.86\%$ to $5.80\%$) and lowering the optimal yaw angle by $1.2^\circ$, while retaining the clockwise wake-rotation asymmetry between $+\gamma$ and $-\gamma$~\citep{kheirabadi2020yitur}. Across all three turbine sizes, these results quantify how platform compliance alters both effective rotor positions and wake interactions, establishing the physical basis for coupled floating layout optimization.

%\FloatBarrier

\subsection{GPU Acceleration and Multi-Objective Optimization of Large Floating Wind Farms}
\label{subsec:scalability_5090d}

Scaling floating layout optimization from small test arrays to commercial and gigawatt-class offshore leases requires both fast coupled physics evaluation and effective high-dimensional search. Using a single NVIDIA RTX~5090D GPU (24~GB memory), we first assess the computational efficiency and parallel scaling of \texttt{WakeX} from 16 to 100 IEA~15~MW turbines (0.24 to 1.5~GW), and then investigate tri-objective Pareto optimization across 36-turbine (540~MW), 64-turbine (960~MW), and 100-turbine (1.5~GW) sloped-seabed FOWFs.

\begin{figure}[pos=htbp]
    \centering
    \includegraphics[width=0.90\textwidth]{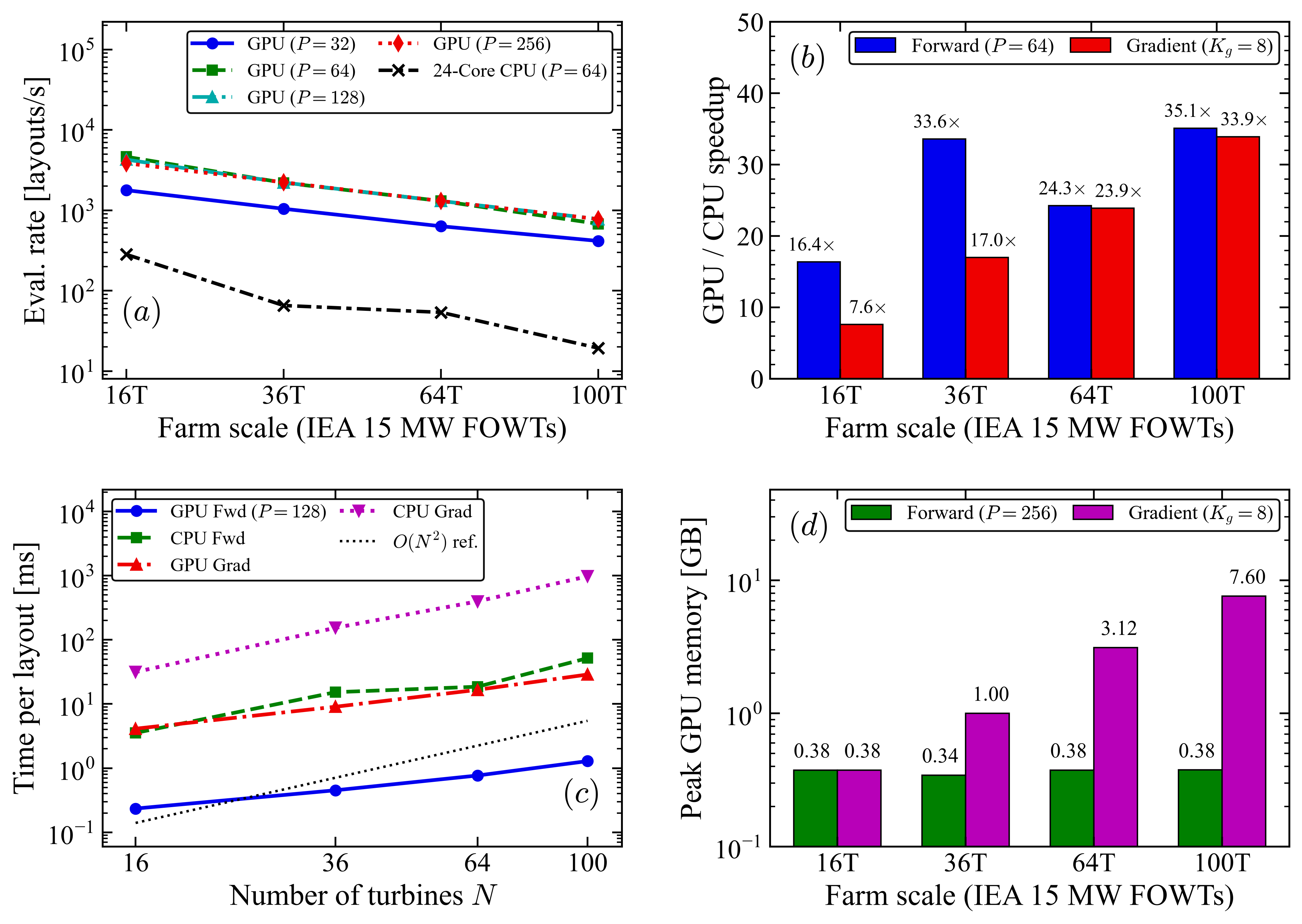}
    \caption{Computational efficiency and parallel scaling of \texttt{WakeX} on an RTX~5090D GPU (24~GB) versus a 24-core CPU across 16 to 100 IEA~15~MW floating turbines: (a) batched forward evaluation rate, (b) forward and reverse-mode gradient speedup ratios, (c) per-layout evaluation time scaling, and (d) peak GPU memory usage under batched evaluation.}
    \label{fig:gpu_scalability}
\end{figure}

Because optimizing a 100-turbine floating farm demands tens of thousands of coupled wake-equilibrium, cable-routing, and gradient evaluations, we first test whether \texttt{WakeX} remains fast enough and within single-GPU memory at gigawatt scale. Table~\ref{tab:gpu_scalability} and Fig.~\ref{fig:gpu_scalability} compare batched coupled physics evaluation (GCH wake model, four-step floating equilibrium, exact GPU Prim MST, fatigue DEL, and mooring-buffer constraints over 12 wind sectors with a batch size of 64 layouts) and 10-step reverse-mode automatic differentiation gradient refinement ($K_g = 8$ elites) on the RTX~5090D GPU against a 24-core CPU. In Table~\ref{tab:gpu_scalability}, $N$ and Cap.\ denote turbine count and installed farm capacity, while GPU Fwd and CPU Fwd report the wall-clock runtime of a batched forward evaluation for $P=64$ layouts, and Eval.\ Rate denotes the sustained forward evaluation speed at $P=256$ layouts. Likewise, GPU Grad and CPU Grad measure the runtime of 10 Adam gradient steps on 8 elite layouts ($8\times 10$), Fwd Speedup and Grad Speedup report the corresponding GPU-to-CPU acceleration ratios, and Peak Mem.\ records maximum GPU memory consumption during forward (Fwd) and gradient (Grad) passes.

On the GPU, the batched forward evaluation rate reaches $3849.2~\mathrm{layouts/s}$ at 16T ($4629.0~\mathrm{layouts/s}$ at $P=64$) and sustains $776.0~\mathrm{layouts/s}$ at 100T (1.5~GW, Fig.~\ref{fig:gpu_scalability}a), yielding $16.4\times$ to $\mathbf{35.1\times}$ forward speedup over the 24-core CPU (Fig.~\ref{fig:gpu_scalability}b). Per-layout evaluation time remains well below $2~\mathrm{ms}$ across all tested scales on the GPU (Fig.~\ref{fig:gpu_scalability}c), enabling thousands of candidate floating layouts to be screened within seconds. Simultaneously, reverse-mode gradient speedup grows monotonically with farm size from $7.6\times$ at 16T to $\mathbf{33.9\times}$ at 100T ($2.30~\mathrm{s}$ on GPU vs.\ $78.12~\mathrm{s}$ on the 24-core CPU, Fig.~\ref{fig:gpu_scalability}b), reflecting higher GPU parallel utilization as pairwise wake interactions scale quadratically with turbine count. Batched vectorization keeps peak GPU memory strictly bounded at $0.34$ to $0.38~\mathrm{GB}$ for forward evaluation and $7.60~\mathrm{GB}$ for 100-turbine gradient refinement (Fig.~\ref{fig:gpu_scalability}d), confirming ample headroom within a single 24~GB GPU. Even under a finer 36-direction wind rose ($N=64$, $P=256$, $K=36$, batch size 16), forward evaluation still sustains $278.2~\mathrm{layouts/s}$ ($920.3~\mathrm{ms}$, $0.55~\mathrm{GB}$ GPU memory), and 10-step gradient refinement ($K_g=4$) completes in $1.45~\mathrm{s}$ ($4.69~\mathrm{GB}$ GPU memory), demonstrating practical readiness for high-resolution directional siting.

\begin{table}[pos=htbp]
\centering
\caption{Computational efficiency and parallel scaling of \texttt{WakeX} on an NVIDIA RTX~5090D GPU versus a 24-core CPU across 16 to 100 IEA~15~MW floating turbines.}
\label{tab:gpu_scalability}
\scriptsize
\setlength{\tabcolsep}{3.0pt}
\begin{tabular}{cccccccccc}
\toprule
$N$ & Cap. & GPU Fwd & Eval.\ Rate & CPU Fwd & Fwd & GPU Grad & CPU Grad & Grad & Peak Mem. \\
 & [MW] & ($P=64$) [ms] & ($P=256$) [lay./s] & ($P=64$) [ms] & Speedup & ($8\times 10$) [ms] & ($8\times 10$) [ms] & Speedup & (Fwd / Grad) [GB] \\
\midrule
16 & 240 & 13.83 & 3849.2 & 226.6 & $16.4\times$ & 329.5 & 2516.4 & $7.6\times$ & 0.38 / 0.38 \\
36 & 540 & 29.10 & 2230.3 & 978.1 & $33.6\times$ & 725.0 & 12324.0 & $17.0\times$ & 0.34 / 1.00 \\
64 & 960 & 49.03 & 1304.3 & 1189.3 & $24.3\times$ & 1329.8 & 31789.0 & $23.9\times$ & 0.38 / 3.12 \\
100 & 1500 & 94.36 & 776.0 & 3314.0 & $\mathbf{35.1\times}$ & 2302.5 & 78121.0 & $\mathbf{33.9\times}$ & 0.38 / 7.60 \\
\bottomrule
\end{tabular}
\end{table}

\begin{figure}[pos=htbp]
    \centering
    \includegraphics[width=0.95\textwidth]{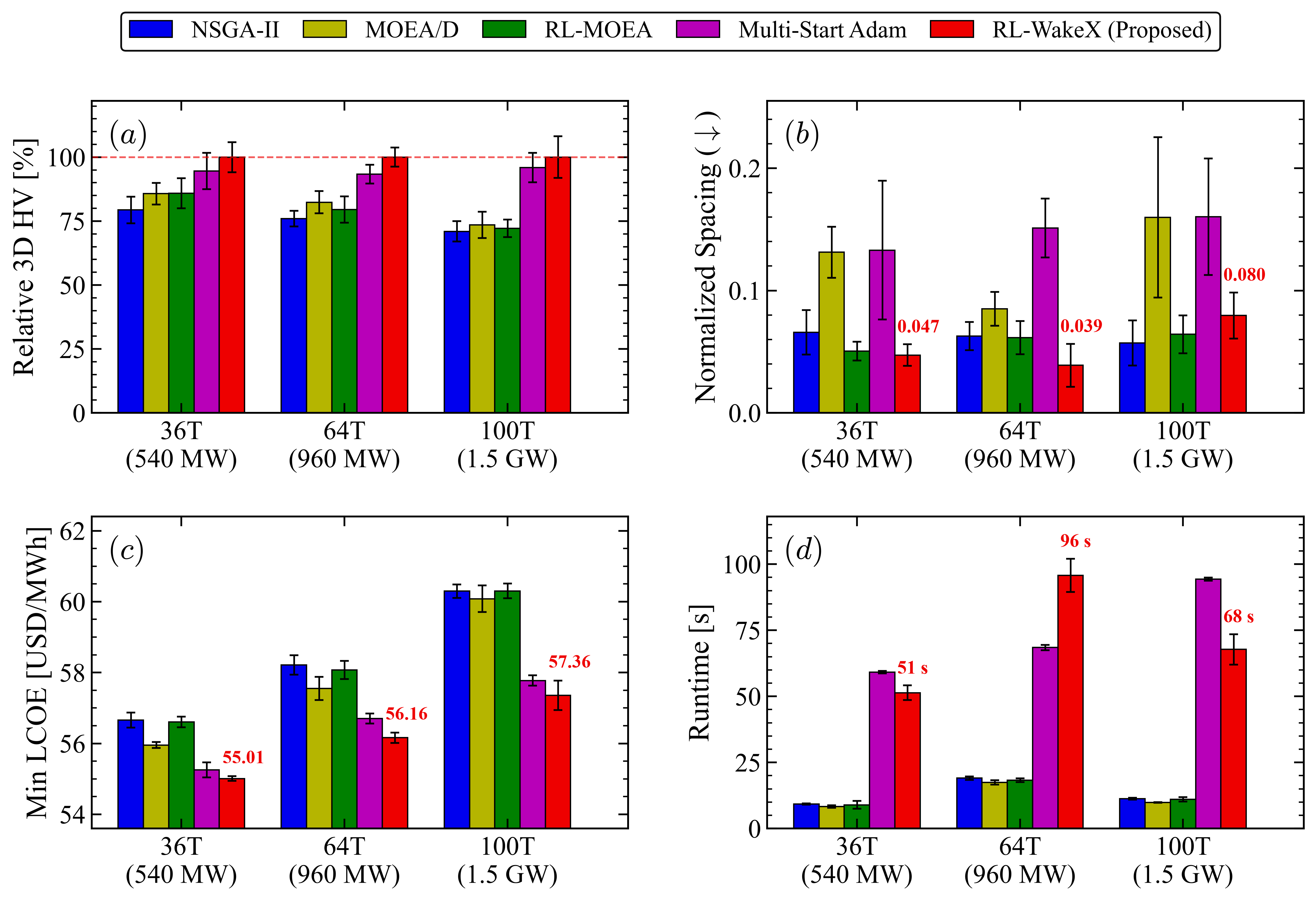}
    \caption{Multi-objective performance comparison across 36T (540~MW), 64T (960~MW), and 100T (1.5~GW) IEA~15~MW FOWFs: (a) relative 3D hypervolume, (b) Schott's normalized Pareto spacing, (c) minimum feasible LCOE, and (d) end-to-end GPU optimization runtime.}
    \label{fig:multiscale_5090d}
\end{figure}

Having established single-GPU computational feasibility up to 1.5~GW, we next test whether RL-WakeX preserves its multi-objective optimization advantage as the decision space expands from 72 to 200 continuous variables and pairwise mooring constraints rise to 4,950. Table~\ref{tab:multiscale_5090d} and Fig.~\ref{fig:multiscale_5090d} compare five optimization algorithms across 36T (population size $P=64$, $G=80$ generations), 64T ($P=128$, $G=100$), and 100T ($P=64$, $G=60$) sloped-seabed FOWFs. Each algorithm is repeated over five independent random seeds ($42$ to $46$) starting from identical initial populations with shared four-step lightweight spacing repair, ensuring $100.0\%$ feasibility across all methods even at 100 turbines. In Table~\ref{tab:multiscale_5090d}, Pareto front size (PF Size) denotes the number of feasible non-dominated rank-0 layouts out of population size $P$, $\mathrm{HV}_{3\mathrm{D}}$ and vs.\ NSGA-II report exact 3D hypervolume and its percentage gain over NSGA-II, IGD and Spacing quantify front convergence and uniformity, and $p$-val reports the one-sided paired Wilcoxon test against RL-WakeX. Under this fair comparison, gradient-free RL-MOEA consistently improves 3D hypervolume over NSGA-II across all three scales ($+8.21\%$ at 36T, $+4.67\%$ at 64T, and $+1.73\%$ at 100T), showing that adaptive operator selection aids evolutionary search even without gradients. Integrating differentiable local refinement in RL-WakeX widens the 3D hypervolume gain over NSGA-II to $+25.98\%$ at 36T, $+31.63\%$ at 64T, and $+40.87\%$ at 100T (Fig.~\ref{fig:multiscale_5090d}a, with $p = 0.0312$ against NSGA-II, MOEA/D, and RL-MOEA at all three scales), while lowering minimum LCOE by $1.65$ to $2.94~\mathrm{\$/MWh}$ (Fig.~\ref{fig:multiscale_5090d}c). This widening margin confirms that exact reverse-mode gradients become increasingly valuable as farm dimensionality grows and purely stochastic crossover stalls.

Across all three utility scales, RL-WakeX also outperforms equal-budget Multi-Start Adam (MS-Adam) on every aggregate indicator simultaneously. It raises 3D hypervolume by $+5.70\%$ at 36T and $+7.11\%$ at 64T ($p = 0.0312$), and by $+4.27\%$ at 100T ($p = 0.0625$). It also reduces normalized IGD by $1.6\times$ to $10.5\times$ ($0.129$ vs.\ $0.208$ at 36T, $0.022$ vs.\ $0.235$ at 64T, and $0.068$ vs.\ $0.205$ at 100T, all $p = 0.0312$), produces $2.5\times$ to $5.4\times$ denser Pareto fronts ($63.4/64$ vs.\ $24.0/64$ at 36T, $124.8/128$ vs.\ $23.2/128$ at 64T, and $58.2/64$ vs.\ $23.6/64$ at 100T), and cuts Pareto spacing by $50\%$ to $74\%$ (Fig.~\ref{fig:multiscale_5090d}b, $p = 0.0312$ at all three scales), indicating that global evolutionary coordination prevents gradient search from collapsing into sparse extreme corners and provides designers with a continuous spectrum of trade-off layouts.

At 64 turbines, RL-WakeX achieves the theoretical minimum paired Wilcoxon $p = 0.0312$ (five out of five runs) over NSGA-II, MOEA/D, and MS-Adam simultaneously across all six evaluated metrics (HV, IGD, Spacing, Max AEP, Min DEL, and Min LCOE). At 100 turbines (1.5~GW), RL-WakeX delivers $+74.7~\mathrm{GWh/yr}$ higher Max AEP ($9454.1$ vs.\ $9379.4~\mathrm{GWh}$), lower Min BoS ($711.0$ vs.\ $714.7~\mathrm{M\$}$), lower Min DEL ($1.849$ vs.\ $1.859$), and lower Min LCOE ($57.36$ vs.\ $57.77~\mathrm{\$/MWh}$) while running $28\%$ faster than equal-budget MS-Adam ($67.8~\mathrm{s}$ vs.\ $94.3~\mathrm{s}$, Fig.~\ref{fig:multiscale_5090d}d), demonstrating simultaneous improvements in energy yield, capital cost, structural fatigue, and wall-clock efficiency at gigawatt scale.

\begin{table}[pos=htbp]
\centering
\caption{Multi-objective optimization results across 36T (540~MW), 64T (960~MW), and 100T (1.5~GW) IEA~15~MW sloped-seabed FOWFs (mean $\pm$ standard deviation over five runs; best values per scale in \textbf{bold}).}
\label{tab:multiscale_5090d}
\scriptsize
\setlength{\tabcolsep}{2.2pt}
\resizebox{\textwidth}{!}{%
\begin{tabular}{llccccccccccc}
\toprule
Scale & Algorithm & PF Size & $\mathrm{HV}_{3\mathrm{D}}$ & vs.\ NSGA-II & $p$-val & IGD & Spacing & Max AEP & Min DEL & Min LCOE & Time \\
 & & & [$\times 10^6$] & [\%] & & ($\downarrow$) & ($\downarrow$) & [GWh] & ($\downarrow$) & [\$/MWh] & [s] \\
\midrule
\multirow{5}{*}{\shortstack[l]{36T\\$P=64$\\$G=80$}}
 & NSGA-II & 58.4/64 & $108.7\!\pm\!7.1$ & $+0.00$ & 0.0312 & $0.380\!\pm\!0.083$ & $0.066\!\pm\!0.018$ & $3445.0\!\pm\!9.6$ & $1.838\!\pm\!0.018$ & $56.66\!\pm\!0.21$ & $9.2\!\pm\!0.2$ \\
 & MOEA/D & 43.0/64 & $117.4\!\pm\!5.7$ & $+7.98$ & 0.0312 & $0.305\!\pm\!0.066$ & $0.131\!\pm\!0.021$ & $3485.3\!\pm\!10.1$ & $1.772\!\pm\!0.022$ & $55.96\!\pm\!0.09$ & $8.3\!\pm\!0.4$ \\
 & RL-MOEA & 63.0/64 & $117.7\!\pm\!8.1$ & $+8.21$ & 0.0312 & $0.280\!\pm\!0.064$ & $0.051\!\pm\!0.008$ & $3450.4\!\pm\!7.4$ & $1.830\!\pm\!0.010$ & $56.60\!\pm\!0.15$ & $8.9\!\pm\!1.5$ \\
 & MS-Adam & 24.0/64 & $129.6\!\pm\!9.8$ & $+19.19$ & 0.0312 & $0.208\!\pm\!0.038$ & $0.133\!\pm\!0.057$ & $3531.6\!\pm\!13.2$ & $1.713\!\pm\!0.011$ & $55.25\!\pm\!0.21$ & $59.1\!\pm\!0.4$ \\
 & \textbf{RL-WakeX} & \textbf{63.4/64} & $\mathbf{137.0\!\pm\!8.1}$ & $\mathbf{+25.98}$ & --- & $\mathbf{0.129\!\pm\!0.034}$ & $\mathbf{0.047\!\pm\!0.009}$ & $\mathbf{3549.1\!\pm\!6.2}$ & $\mathbf{1.674\!\pm\!0.017}$ & $\mathbf{55.01\!\pm\!0.07}$ & $51.4\!\pm\!2.7$ \\
\midrule
\multirow{5}{*}{\shortstack[l]{64T\\$P=128$\\$G=100$}}
 & NSGA-II & 84.6/128 & $314.7\!\pm\!12.7$ & $+0.00$ & 0.0312 & $0.657\!\pm\!0.182$ & $0.063\!\pm\!0.011$ & $5959.7\!\pm\!22.1$ & $1.956\!\pm\!0.020$ & $58.21\!\pm\!0.28$ & $19.1\!\pm\!0.6$ \\
 & MOEA/D & 69.2/128 & $341.3\!\pm\!18.2$ & $+8.45$ & 0.0312 & $0.421\!\pm\!0.080$ & $0.085\!\pm\!0.014$ & $6020.3\!\pm\!35.0$ & $1.877\!\pm\!0.013$ & $57.55\!\pm\!0.33$ & $17.4\!\pm\!0.8$ \\
 & RL-MOEA & 83.6/128 & $329.4\!\pm\!21.1$ & $+4.67$ & 0.0312 & $0.585\!\pm\!0.137$ & $0.062\!\pm\!0.014$ & $5974.7\!\pm\!25.3$ & $1.919\!\pm\!0.021$ & $58.07\!\pm\!0.26$ & $18.3\!\pm\!0.7$ \\
 & MS-Adam & 23.2/128 & $386.8\!\pm\!15.1$ & $+22.89$ & 0.0312 & $0.235\!\pm\!0.064$ & $0.151\!\pm\!0.024$ & $6118.9\!\pm\!11.9$ & $1.796\!\pm\!0.012$ & $56.70\!\pm\!0.14$ & $68.5\!\pm\!1.0$ \\
 & \textbf{RL-WakeX} & \textbf{124.8/128} & $\mathbf{414.3\!\pm\!15.6}$ & $\mathbf{+31.63}$ & --- & $\mathbf{0.022\!\pm\!0.014}$ & $\mathbf{0.039\!\pm\!0.018}$ & $\mathbf{6177.3\!\pm\!16.8}$ & $\mathbf{1.761\!\pm\!0.010}$ & $\mathbf{56.16\!\pm\!0.15}$ & $95.8\!\pm\!6.3$ \\
\midrule
\multirow{5}{*}{\shortstack[l]{100T\\$P=64$\\$G=60$}}
 & NSGA-II & 55.0/64 & $612.3\!\pm\!34.0$ & $+0.00$ & 0.0312 & $0.744\!\pm\!0.208$ & $\mathbf{0.057\!\pm\!0.019}$ & $8989.8\!\pm\!26.1$ & $2.057\!\pm\!0.005$ & $60.30\!\pm\!0.19$ & $11.3\!\pm\!0.4$ \\
 & MOEA/D & 38.4/64 & $634.2\!\pm\!44.1$ & $+3.57$ & 0.0312 & $0.676\!\pm\!0.210$ & $0.160\!\pm\!0.066$ & $9020.2\!\pm\!56.1$ & $2.020\!\pm\!0.011$ & $60.08\!\pm\!0.38$ & $9.8\!\pm\!0.1$ \\
 & RL-MOEA & 57.4/64 & $622.9\!\pm\!29.5$ & $+1.73$ & 0.0312 & $0.760\!\pm\!0.235$ & $0.064\!\pm\!0.016$ & $8993.4\!\pm\!32.8$ & $2.043\!\pm\!0.022$ & $60.30\!\pm\!0.21$ & $11.0\!\pm\!0.8$ \\
 & MS-Adam & 23.6/64 & $827.3\!\pm\!49.5$ & $+35.11$ & 0.0625 & $0.205\!\pm\!0.052$ & $0.160\!\pm\!0.048$ & $9379.4\!\pm\!24.0$ & $1.859\!\pm\!0.011$ & $57.77\!\pm\!0.14$ & $94.3\!\pm\!0.5$ \\
 & \textbf{RL-WakeX} & \textbf{58.2/64} & $\mathbf{862.6\!\pm\!70.1}$ & $\mathbf{+40.87}$ & --- & $\mathbf{0.068\!\pm\!0.030}$ & $0.080\!\pm\!0.019$ & $\mathbf{9454.1\!\pm\!62.4}$ & $\mathbf{1.849\!\pm\!0.015}$ & $\mathbf{57.36\!\pm\!0.41}$ & $67.8\!\pm\!5.7$ \\
\bottomrule
\end{tabular}%
}
\end{table}

\begin{figure}[pos=htbp]
    \centering
    \includegraphics[width=0.92\textwidth]{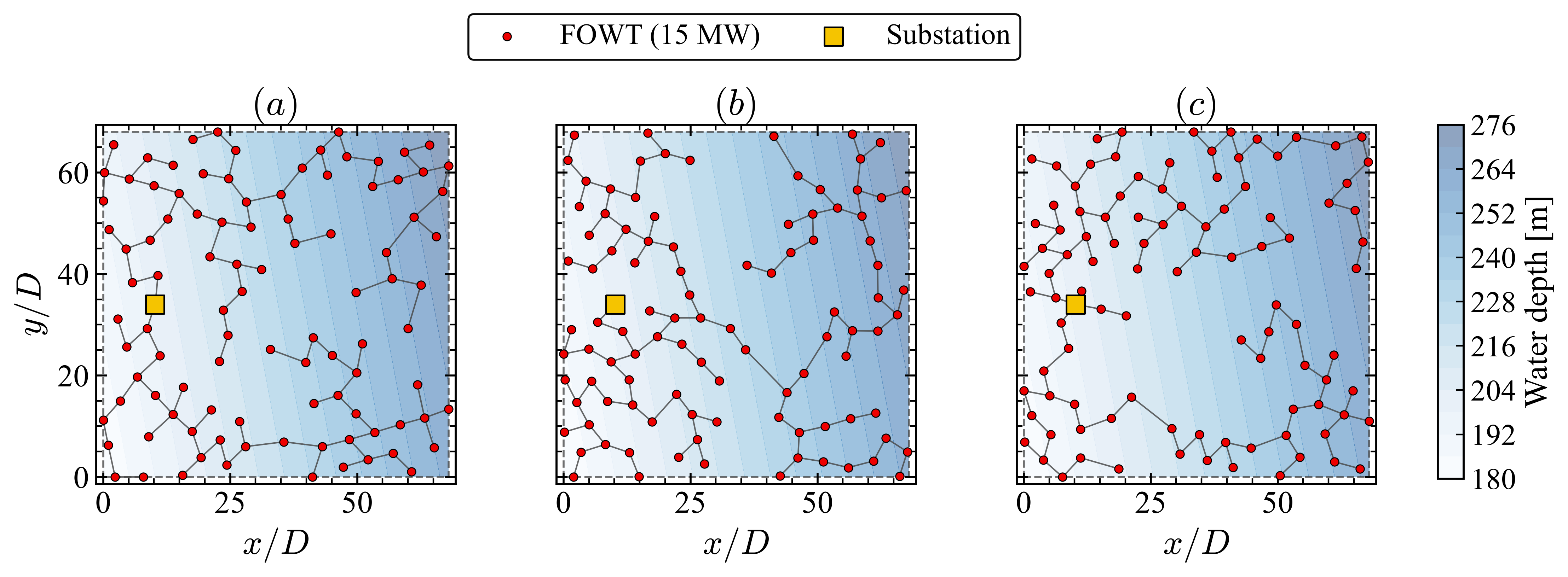}
    \caption{Representative Pareto-optimal 100-turbine (1.5~GW) IEA~15~MW FOWF layouts obtained by RL-WakeX with exact Prim MST dynamic cable routing over sloped bathymetry ($180$ to $276~\mathrm{m}$): (a) Max-AEP extreme, (b) Min-BoS-Cost extreme, and (c) Balanced Knee layout.}
    \label{fig:pareto_100t}
\end{figure}

To translate these aggregate performance metrics into physical wind farm geometry, Fig.~\ref{fig:pareto_100t} illustrates three representative Pareto-optimal 100-turbine (1.5~GW) floating layouts and their exact Prim MST dynamic cable topologies discovered by RL-WakeX in $67.8~\mathrm{s}$, all with zero mooring-buffer collisions. Even at 100 turbines, the optimizer cleanly resolves the spatial trade-off across the sloped seabed (where lighter to darker blue shading indicates water depth increasing from $180$ to $276~\mathrm{m}$). The \emph{Max-AEP} layout (Fig.~\ref{fig:pareto_100t}a) disperses turbines across the lease to minimize wake overlap, reaching $9521.6~\mathrm{GWh}$, a BoS cost of $720.9~\mathrm{M\$}$, $\mathrm{DEL} = 1.936$, and $\mathrm{LCOE} = 56.9~\mathrm{\$/MWh}$. By contrast, the \emph{Min-BoS-Cost} layout (Fig.~\ref{fig:pareto_100t}b) concentrates turbines over the shallower western seabed near the substation, cutting BoS CAPEX by $\$13.4\mathrm{M}$ to $707.5~\mathrm{M\$}$ at the expense of lower yield ($9009.5~\mathrm{GWh}$), elevated fatigue ($\mathrm{DEL} = 2.056$), and higher LCOE ($60.0~\mathrm{\$/MWh}$). Between these extremes, the \emph{Balanced Knee} layout (Fig.~\ref{fig:pareto_100t}c) mitigates wake-added turbulence to achieve the lowest fatigue load ($\mathrm{DEL} = 1.910$) alongside intermediate AEP ($9341.4~\mathrm{GWh}$), BoS cost ($716.6~\mathrm{M\$}$), and LCOE ($57.9~\mathrm{\$/MWh}$).

To confirm that these large-scale energy and fatigue gains do not rely on internal modeling artifacts, all 641 Pareto solutions from 16 to 100 turbines were independently cross-evaluated using PyWake, IEC~61400-1 Frandsen effective turbulence, SciPy MST, and independent clearance checks (Appendix~\ref{subsec:external_verif}). That external audit verifies $-0.60\%$ to $+0.17\%$ AEP parity with PyWake, strong fatigue rank correlation ($\rho_s = 0.955$ to $0.982$), and zero mooring-buffer violations. Controlled ablations isolating the engineering risks of fixed-bottom assumptions versus floating-coupled optimization (16T and 64T) and the role of the RL operator scheduler (64T) are likewise documented in Appendices~\ref{subsec:fixed_vs_float} and~\ref{subsec:rl_ablation}.
\FloatBarrier

\subsection{Impact of Wake Model Choice and Pitch-Induced Wake Lift on 64-Turbine Layouts}
\label{subsec:multi_wake}

Whereas Section~\ref{subsec:scalability_5090d} relies on the baseline GCH wake model, practical offshore wind layout projections depend heavily on the assumed wake physics. Leveraging \texttt{WakeX}'s unified differentiable wake library and fast GPU turnaround, this subsection addresses three engineering questions on the 64-turbine (960~MW) sloped-seabed FOWF ($P=64$, $G=60$, seabed depth $180$ to $275~\mathrm{m}$, 12-sector bimodal wind rose): whether RL-WakeX converges reliably across distinct wake formulations, how analytical wake models and steady pitch-induced vertical wake lift alter optimal spacing and LCOE, and how much AEP is lost when a layout optimized under one wake model is evaluated under another. Starting from identical initial populations, RL-WakeX optimizes the full tri-objective Pareto front under five wake configurations: Bastankhah--Gaussian, baseline GCH, GCH augmented with steady pitch-induced vertical wake lift ($g_z = 0.25$, motivated by recent floating pitch-wake studies~\citep{he2025novel,wenfeng2025investigation}), TurbOPark (deep-array slow recovery), and Ishihara--Qian.

\begin{figure}[pos=htbp]
    \centering
    \includegraphics[width=0.90\textwidth]{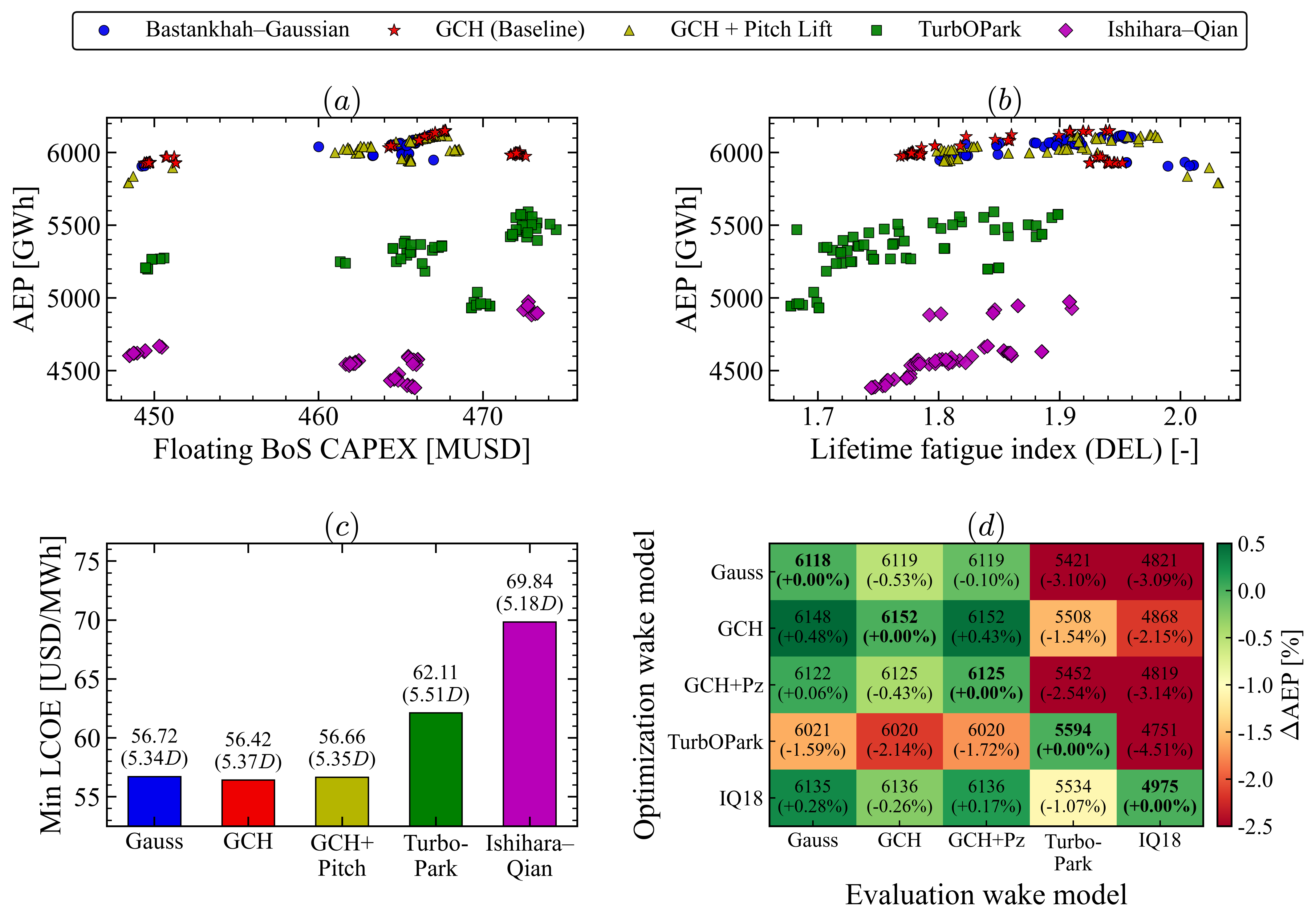}
    \caption{Impact of wake-model choice and pitch-induced vertical wake lift on the 64-turbine (960~MW) IEA~15~MW FOWF using RL-WakeX: (a) AEP versus floating BoS CAPEX fronts, (b) AEP versus lifetime DEL fronts, (c) minimum feasible LCOE and mean nearest-neighbor spacing, and (d) cross-model Max-AEP transferability matrix.}
    \label{fig:multi_wake_64t}
\end{figure}

As summarized in Table~\ref{tab:multi_wake_64t} and Fig.~\ref{fig:multi_wake_64t}, RL-WakeX achieves $100.0\%$ feasibility and full $64/64$ Pareto fronts across all five wake formulations in $39.8$ to $57.8~\mathrm{s}$ on the RTX~5090D GPU, confirming that the hybrid optimizer is robust and wake-model agnostic. In Table~\ref{tab:multi_wake_64t}, Min BoS denotes the lowest floating balance of system capital expenditure along the feasible Pareto front, and Mean NN reports the average nearest-neighbor turbine spacing across the layout in rotor diameters ($D$). Comparing the three Gaussian-family configurations, Bastankhah--Gaussian, baseline GCH, and GCH + Pitch Lift yield closely aligned Pareto fronts in both AEP--BoS space (Fig.~\ref{fig:multi_wake_64t}a) and AEP--DEL space (Fig.~\ref{fig:multi_wake_64t}b). Their Max AEP ($6118.26$ to $6151.78~\mathrm{GWh}$), Min LCOE ($\$56.42$ to $\$56.72/\mathrm{MWh}$), and mean nearest-neighbor spacing ($5.34D$ to $5.37D$, Fig.~\ref{fig:multi_wake_64t}c) remain tightly clustered, indicating that under greedy operation ($\gamma = 0$) steady pitch-induced vertical wake lift introduces only minor changes to optimal 64-turbine layout geometry.

By contrast, switching to deep-array slow-recovery or wide-deficit formulations substantially shifts both farm economics and optimal array geometry. TurbOPark predicts slower deep-array wake recovery, lowering Max AEP by $9.1\%$ to $5594.32~\mathrm{GWh}$, raising Min LCOE to $\$62.11/\mathrm{MWh}$, and prompting RL-WakeX to spread turbines farther apart ($5.51D$ mean nearest-neighbor spacing, Fig.~\ref{fig:multi_wake_64t}c) to mitigate multi-row wake accumulation. Ishihara--Qian produces even wider far-wake deficits ($4975.32~\mathrm{GWh}$, Min LCOE $\$69.84/\mathrm{MWh}$), shifting its entire Pareto front downward in Fig.~\ref{fig:multi_wake_64t}a--b. To quantify the engineering penalty of wake-model mismatch, Fig.~\ref{fig:multi_wake_64t}d cross-evaluates each configuration's Max-AEP layout across all five wake models. Layouts optimized under Bastankhah--Gaussian, GCH, and GCH + Pitch Lift transfer among one another within $-0.53\%$ to $+0.48\%$, confirming strong interchangeability within the Gaussian family. Evaluating those same layouts under TurbOPark or Ishihara--Qian, however, reveals $-1.54\%$ to $-3.14\%$ AEP shortfalls relative to self-optimization, and transferring TurbOPark layouts back to GCH incurs a $-2.14\%$ penalty. Completing each 64-turbine multi-objective sweep in under one minute on a single GPU therefore enables project developers to run rapid multi-model envelopes during early-stage siting and hedge against single-model wake bias.

\begin{table}[pos=htbp]
\centering
\caption{Impact of wake-model choice and pitch-induced vertical wake lift on 64-turbine (960~MW) IEA~15~MW floating layout optimization ($P=64, G=60$, RL-WakeX).}
\label{tab:multi_wake_64t}
\footnotesize
\setlength{\tabcolsep}{3.0pt}
\begin{tabular}{lcccccccc}
\toprule
Wake Configuration & PF Size & Spacing & Max AEP & Min BoS & Min DEL & Min LCOE & Mean NN & Time \\
 & & ($\downarrow$) & [GWh] & [M\$] & ($\downarrow$) & [\$/MWh] & [$D$] & [s] \\
\midrule
Bastankhah--Gaussian & 64/64 & 0.0656 & 6118.26 & 449.24 & 1.8007 & 56.72 & 5.34 & 44.0 \\
GCH (Baseline) & 64/64 & 0.0475 & 6151.78 & 449.39 & 1.7680 & 56.42 & 5.37 & 57.8 \\
GCH + Pitch Lift & 64/64 & 0.0614 & 6125.45 & 448.41 & 1.7984 & 56.66 & 5.35 & 54.5 \\
TurbOPark (Deep-Array) & 64/64 & 0.0563 & 5594.32 & 449.46 & 1.6776 & 62.11 & 5.51 & 39.8 \\
Ishihara--Qian & 64/64 & 0.0288 & 4975.32 & 448.49 & 1.7440 & 69.84 & 5.18 & 43.2 \\
\bottomrule
\end{tabular}
\end{table}

\FloatBarrier

\subsection{Application to a Complex Nonconvex Offshore Site and 22~MW Turbine Upscaling}
\label{subsec:complex_site}

Moving beyond the rectangular leases and linearly sloping seabeds studied in Sections~\ref{subsec:scalability_5090d} and~\ref{subsec:multi_wake}, real deep-water offshore leases feature irregular boundaries, marine exclusion zones, nonlinear seabed topography, and fine directional wind roses, while developers increasingly evaluate upscaling from 15~MW to 22~MW floating turbines. To test real-world engineering applicability, this subsection constructs a nonconvex deep-water site with a $15.6 \times 15.6~\mathrm{km}$ concave L-shaped lease (removing a $6.0 \times 6.0~\mathrm{km}$ northeast exclusion notch), an internal $1.6~\mathrm{km}$-radius circular marine sanctuary, undulating seabed bathymetry ($175$ to $315~\mathrm{m}$), and a 36-sector ($10^\circ$) bimodal multi-speed wind rose. On this constrained lease, we investigate two practical engineering questions for an equal-capacity ($\sim 960~\mathrm{MW}$) development ($P=64$, $G=60$ on the RTX~5090D GPU): first, whether RL-WakeX maintains feasibility and superiority over evolutionary and pure-gradient baselines under nonconvex geometric barriers (64$\times$IEA~15~MW, comparing fair NSGA-II, MS-Adam, and RL-WakeX); second, how upscaling from 64$\times$15~MW (960~MW) to 44$\times$22~MW (968~MW) reshapes floating BoS cost, structural fatigue, LCOE, and physical array routing.

\begin{figure}[pos=htbp]
    \centering
    \includegraphics[width=0.90\textwidth]{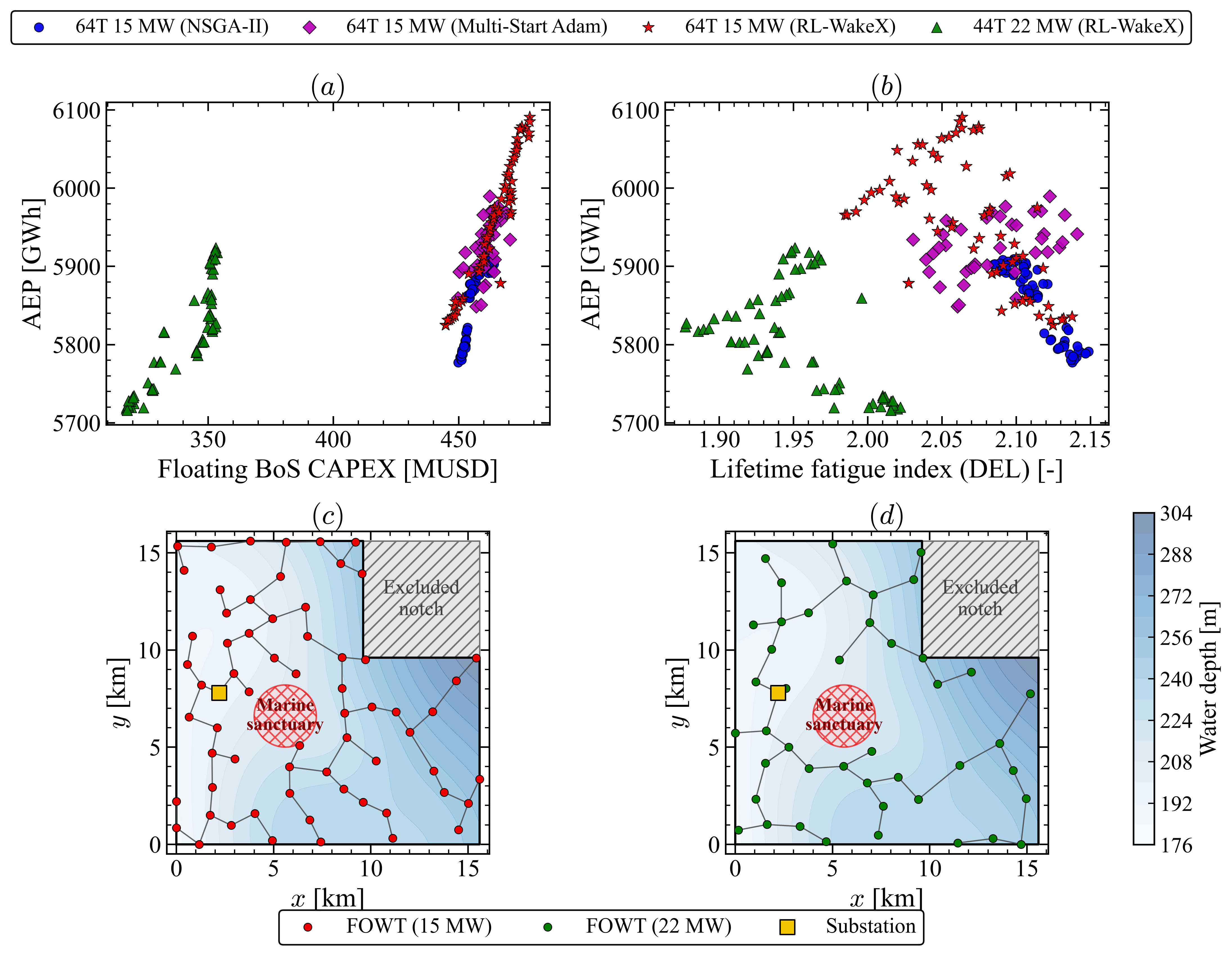}
    \caption{Nonconvex 36-direction offshore site study comparing 64$\times$15~MW baselines against 44$\times$22~MW upscaling: (a) AEP versus floating BoS CAPEX fronts, (b) AEP versus fatigue DEL fronts, and (c, d) balanced-knee layouts with exact Prim MST dynamic cables respecting the concave lease notch, circular marine sanctuary, and undulating bathymetry ($176$ to $304~\mathrm{m}$).}
    \label{fig:complex_site}
\end{figure}

Table~\ref{tab:complex_site} and Fig.~\ref{fig:complex_site} compare the resulting Pareto front size, 3D hypervolume (with the 44-turbine 22~MW hypervolume evaluated against its own initial-population reference point, marked by superscript $^{\mathrm{a}}$), spacing, extreme objectives, and runtime. For the 64-turbine 15~MW baseline comparison, nonconvex siting barriers clearly expose the limitations of standalone local gradient search (Fig.~\ref{fig:complex_site}a--b). Because projected gradients struggle to move turbines across the circular sanctuary or concave corner without hitting boundary constraints, MS-Adam collapses to a sparse front ($38/64$ solutions) with uneven spacing ($0.0951$). By coordinating global evolutionary exploration across the fragmented lease with local gradient refinement, RL-WakeX achieves a full $64/64$ clash-free front and outperforms both fair NSGA-II and MS-Adam across every primary techno-economic objective simultaneously. It raises 3D hypervolume to $148.08 \times 10^6$ ($+29.2\%$ over NSGA-II and $+15.1\%$ over MS-Adam), yields $+94.55~\mathrm{GWh/yr}$ higher Max AEP than MS-Adam ($6084.37$ vs.\ $5989.82~\mathrm{GWh}$), lowers Min BoS CAPEX by $\$5.52\mathrm{M}$ ($444.22$ vs.\ $449.74~\mathrm{M\$}$), reduces Min DEL ($1.9807$ vs.\ $2.0306$) and Min LCOE ($57.16$ vs.\ $57.88~\mathrm{\$/MWh}$), and improves Pareto spacing by $38\%$ ($0.0593$ vs.\ $0.0951$) while running $32\%$ faster ($55.8~\mathrm{s}$ vs.\ $81.8~\mathrm{s}$).

Turning to turbine upscaling on the same $\sim 960~\mathrm{MW}$ nonconvex lease, replacing 64$\times$15~MW turbines with 44$\times$22~MW turbines shifts the entire Pareto front sharply toward lower capital expenditure and lower structural fatigue (Fig.~\ref{fig:complex_site}a--b). Specifically, floating BoS CAPEX drops by $\$126.80\mathrm{M}$ ($-28.5\%$, from $444.22$ to $317.42~\mathrm{M\$}$) because 20 fewer deep-water mooring spreads and shorter dynamic inter-array cables are needed, while lifetime fatigue DEL decreases by $4.0\%$ ($1.9016$ vs.\ $1.9807$) owing to sparser array wake turbulence. Note that this screening comparison retains identical baseline per-turbine mooring and cable unit costs ($c_{\mathrm{moor},0}$ and $c_{\mathrm{cab}}$ in Eq.~\eqref{eq:bos}) for both turbine classes, so the $-28.5\%$ BoS reduction isolates the unit-count and array-length benefit of 22~MW upscaling. In detailed engineering design, heavier mooring lines and higher-capacity cables required by 22~MW platforms would partially offset this saving. Although the slightly higher rated wind speed of the 22~MW rotor ($10.90$ vs.\ $10.59~\mathrm{m/s}$) yields moderately lower Max AEP ($5901.02$ vs.\ $6084.37~\mathrm{GWh}$), the large BoS savings keep LCOE closely comparable ($57.78$ vs.\ $57.16~\mathrm{\$/MWh}$), indicating strong capital-efficiency advantages for ultra-large floating turbines at deep-water sites. Finally, translating these fronts into physical engineering geometry, the balanced-knee layouts in Fig.~\ref{fig:complex_site}c (64$\times$15~MW) and Fig.~\ref{fig:complex_site}d (44$\times$22~MW) verify that RL-WakeX cleanly places all turbines outside both the northeast exclusion notch and the circular marine sanctuary while steering installations away from the deepest seabed ridges, with exact Prim MST providing a macro-level cable topology lower bound prior to detailed exclusion-aware electrical routing.

\begin{table}[pos=htbp]
\centering
\caption{Optimization results for the complex nonconvex 36-direction offshore site comparing 64$\times$15~MW and 44$\times$22~MW deployments ($P=64, G=60$; superscript $^{\mathrm{a}}$ denotes hypervolume computed relative to the 44T 22~MW initial-population reference point).}
\label{tab:complex_site}
\footnotesize
\setlength{\tabcolsep}{2.8pt}
\begin{tabular}{lcccccccc}
\toprule
Case ($\sim 960~\mathrm{MW}$ Capacity) & PF Size & $\mathrm{HV}_{3\mathrm{D}}$ & Spacing & Max AEP & Min BoS & Min DEL & Min LCOE & Time \\
 & & [$\times 10^6$] & ($\downarrow$) & [GWh] & [M\$] & ($\downarrow$) & [\$/MWh] & [s] \\
\midrule
64T 15~MW, NSGA-II & 64/64 & 114.61 & $\mathbf{0.0495}$ & 5923.86 & 450.79 & 2.0704 & 58.56 & 16.4 \\
64T 15~MW, MS-Adam & 38/64 & 128.63 & 0.0951 & 5989.82 & 449.74 & 2.0306 & 57.88 & 81.8 \\
\textbf{64T 15~MW, RL-WakeX} & \textbf{64/64} & \textbf{148.08} & 0.0593 & \textbf{6084.37} & \textbf{444.22} & \textbf{1.9807} & \textbf{57.16} & 55.8 \\
\midrule
44T 22~MW, RL-WakeX & 64/64 & 99.36$^{\mathrm{a}}$ & 0.0472 & 5901.02 & \textbf{317.42} & \textbf{1.9016} & 57.78 & 38.2 \\
\bottomrule
\end{tabular}
\end{table}

Taken together, the four studies in this section establish a coherent engineering case for differentiable floating wind farm optimization. Accounting for two-way platform coupling is physically essential because yaw-induced sway alters wake steering across 5~MW to 22~MW rotors and neglecting floating motion leads to unbuildable layouts with severely underestimated fatigue loads. On this coupled physical foundation, GPU-accelerated RL-WakeX delivers minute-scale multi-objective optimization from 16 to 100 turbines with consistent convergence across diverse wake formulations, while generalizing directly to nonconvex offshore leases, marine exclusion zones, and 22~MW turbine upscaling.

%% ============================================================================
\section{Conclusions}
\label{sec:Conclusions}
%% ============================================================================

This study developed a GPU-accelerated differentiable floating wake library (\texttt{WakeX}) and a reinforcement learning-guided hybrid multi-objective optimization framework (RL-WakeX) for deep-water floating offshore wind farm layout design. Following verification against FLORIS, PyWake, IEA Wind Task~37, IEC~61400-1 fatigue standards, and SciPy cable routing, systematic investigations across 5~MW to 22~MW turbines, 16- to 100-turbine farms, five wake formulations, and a realistic nonconvex offshore lease yield four main conclusions:
\begin{enumerate}
    \item Two-way aerodynamic and platform coupling is physically indispensable for deep-water floating wind farm planning and wake steering. Across 5~MW, 15~MW, and 22~MW floating turbines, yaw-induced lateral platform sway ($-2.57$ to $-4.41~\mathrm{m}$ at $25^\circ$ yaw) partially offsets wake deflection and reduces two-turbine steering power gain by $1.4$ to $1.6$ percentage points. At the farm scale, optimizing layouts under conventional fixed-bottom assumptions leaves $100\%$ of candidate designs unbuildable at both 16 and 64 turbines due to mooring-buffer clashes, while true lifetime fatigue DEL exceeds fixed-bottom predictions by $30.8\%$ to $36.7\%$. By contrast, coupled floating optimization eliminates all clashes and achieves lower true LCOE.
    \item End-to-end GPU differentiability combined with reinforcement learning-guided hybrid search overcomes the dimensionality bottleneck of gigawatt-scale multi-objective layout optimization. Formulating coupled floating wake physics and dual-track cable and fatigue evaluation natively in JAX achieves a $95.7\times$ CPU speedup over FLORIS alongside up to $35.1\times$ forward and $33.9\times$ reverse-mode automatic differentiation speedup at 100 turbines on an RTX~5090D GPU ($7.60~\mathrm{GB}$ peak memory). Coordinating global evolutionary search with preference-weighted projected Adam refinement via online Q-learning and UCB scheduling increases 3D hypervolume over fair NSGA-II by $23.37\%$ to $40.87\%$ across 16 to 100 turbines ($0.24$ to $1.5~\mathrm{GW}$, $p = 0.0312$ at all scales), solving 100-turbine optimization in $67.8~\mathrm{s}$ ($28\%$ faster than equal-budget Multi-Start Adam). Across 36 to 100 turbines, this hybrid coordination delivers $1.6\times$ to $10.5\times$ lower IGD and $2.5\times$ to $5.4\times$ denser, $50\%$ to $74\%$ more uniform Pareto fronts than Multi-Start Adam.
    \item In large floating arrays under greedy operation, wake-model selection influences optimal layout geometry and economics far more strongly than steady pitch-induced vertical wake lift. At 64 turbines, RL-WakeX converges to full clash-free fronts across all five wake configurations in $39.8$ to $57.8~\mathrm{s}$. Layouts optimized under Bastankhah--Gaussian, baseline GCH, and GCH with steady pitch lift remain closely aligned in spacing ($5.34D$ to $5.37D$), minimum LCOE ($\$56.42$ to $\$56.72/\mathrm{MWh}$), and cross-model AEP transferability ($-0.53\%$ to $+0.48\%$). By contrast, slow-recovery deep-array physics in TurbOPark lowers predicted AEP by $9.1\%$, widens optimal spacing to $5.51D$, and exposes Gaussian-optimized layouts to $-1.54\%$ to $-3.14\%$ cross-model shortfalls, highlighting the practical value of minute-scale multi-model envelopes for hedging wake-model uncertainty during early-stage siting.
    \item Hybrid global and local search remains resilient under realistic nonconvex siting barriers, while upscaling to 22~MW turbines delivers substantial balance-of-system and fatigue benefits. On the nonconvex 36-direction lease with a concave boundary notch, circular marine sanctuary, and undulating bathymetry ($175$ to $315~\mathrm{m}$), RL-WakeX avoids the boundary trapping that degrades standalone gradient search and outperforms both fair NSGA-II ($+29.2\%$ HV) and Multi-Start Adam ($+15.1\%$ HV, $32\%$ faster) across all primary objectives in $55.8~\mathrm{s}$. At matched $\sim 960~\mathrm{MW}$ capacity, upscaling from 64$\times$15~MW to 44$\times$22~MW turbines lowers layout-dependent floating BoS CAPEX by $\$126.80\mathrm{M}$ ($-28.5\%$ under identical per-turbine unit cost rates) and lifetime DEL by $4.0\%$ at closely comparable LCOE ($\$57.78$ vs.\ $\$57.16/\mathrm{MWh}$), underscoring strong capital-efficiency and structural-load advantages for next-generation ultra-large floating turbines.
\end{enumerate}

Building on this layout framework, future work will calibrate the differentiable platform and fatigue parameters against coupled aero-hydro-servo-elastic solvers~\citep{hall2024floating,singh2025probabilistic}, extend the formulation to unsteady coupled surge--pitch wake dynamics~\citep{wenfeng2025investigation,dong2027wake} and neural-operator wake prediction~\citep{dong2026multiscale}, and refine pitch-deflection modeling~\citep{he2025novel}. Coupling these differentiable dynamic wake capabilities with online wind farm control will further enable real-time active wake steering and joint layout and control co-design for gigawatt-scale floating wind farms.

\appendix
\section{Ablation Studies and Independent External Verification}
\label{sec:Appendix}
\subsection{Physics Ablation: Fixed-Bottom Assumption vs.\ Floating-Coupled Optimization}
\label{subsec:fixed_vs_float}

\begin{figure}[pos=htbp]
    \centering
    \includegraphics[width=0.90\textwidth]{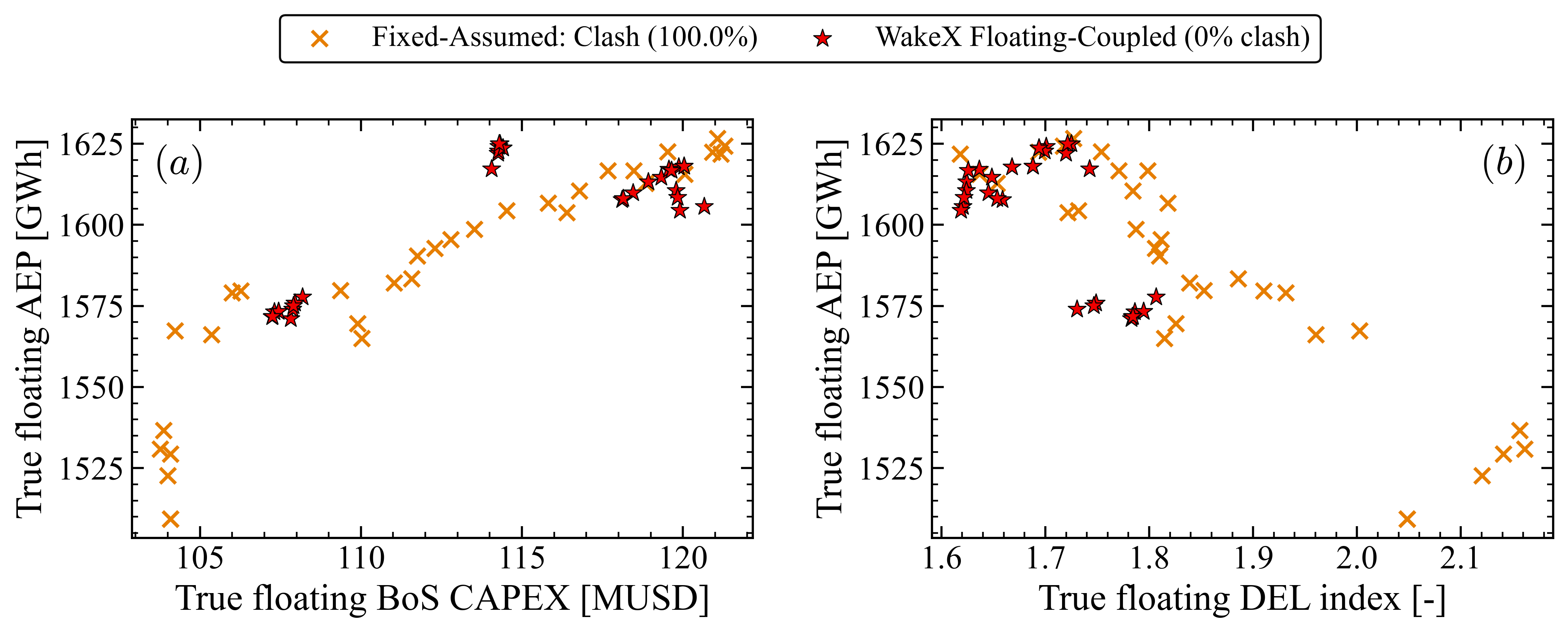}
    \caption{Fixed-bottom assumption versus floating-coupled optimization on the 16-turbine IEA~15~MW FOWF under true floating deployment: (a) AEP versus BoS CAPEX and (b) AEP versus lifetime DEL, where orange crosses denote fixed-assumed layouts violating mooring clearance ($100.0\%$ clash rate) and red stars denote clash-free \texttt{WakeX} floating-coupled layouts.}
    \label{fig:fixed_vs_float}
\end{figure}

To quantify the engineering risk of designing a floating farm with a fixed-bottom optimizer, we optimize both the 16-turbine (240~MW) and 64-turbine (960~MW) IEA~15~MW farms under conventional fixed-bottom assumptions (infinite mooring stiffness, zero motion mixing, no mooring buffer, and a standard $3.5D$ minimum turbine spacing) and re-evaluate the resulting Pareto fronts under true coupled floating physics. In Table~\ref{tab:fixed_vs_float}, Fixed-Assumed (Predicted) reports the nominal metrics predicted under the fixed-bottom assumption (where nom.\ denotes nominal feasibility under $3.5D$ spacing), while Fixed-Assumed (Floating Eval.) re-evaluates those same layouts under true floating physics. True Feas.\ gives the percentage of Pareto layouts remaining clash-free under floating mooring-buffer clearances, and True $\mathrm{HV}_{3\mathrm{D}}$ computes 3D hypervolume strictly over the truly feasible floating subset. As shown in Table~\ref{tab:fixed_vs_float} and Fig.~\ref{fig:fixed_vs_float}, $100.0\%$ of the naive fixed-bottom Pareto layouts at both 16 turbines and 64 turbines violate mooring-buffer collision clearances upon floating deployment, collapsing true feasible 3D hypervolume to $0.000$ at both scales. Simultaneously, true lifetime fatigue DEL jumps by $+36.7\%$ at 16 turbines ($1.6181$ vs.\ $1.1837$) and $+30.8\%$ at 64 turbines ($1.8558$ vs.\ $1.4188$) relative to the naive fixed-bottom prediction because unmodeled platform pitch, watch-circle excursion, and motion-enhanced wake turbulence intensify structural loading. At 16 turbines, \texttt{WakeX} floating-coupled optimization guarantees $0\%$ mooring clash ($\mathrm{True\ HV}_{3\mathrm{D}} = 8.917 \times 10^6$) and achieves lower true LCOE ($53.28$ vs.\ $53.53~\mathrm{\$/MWh}$). At 64 turbines, floating-coupled design guarantees full feasibility ($\mathrm{True\ HV}_{3\mathrm{D}} = 77.094 \times 10^6$) and achieves higher Max AEP ($6163.58$ vs.\ $6140.48~\mathrm{GWh}$), lower true fatigue DEL ($1.8433$ vs.\ $1.8558$), and lower true LCOE ($56.46$ vs.\ $56.59~\mathrm{\$/MWh}$), whereas the lower nominal BoS cost of the fixed-assumed front ($430.19$ vs.\ $456.70~\mathrm{M\$}$) stems solely from illegal sub-$5D$ turbine packing that renders every candidate unbuildable.

\begin{table}[pos=htbp]
\centering
\caption{Physics ablation across 16-turbine (240~MW) and 64-turbine (960~MW) IEA~15~MW FOWFs: naive fixed-bottom optimization re-evaluated under true floating deployment vs.\ \texttt{WakeX} floating-coupled optimization.}
\label{tab:fixed_vs_float}
\scriptsize
\setlength{\tabcolsep}{3.5pt}
\begin{tabular}{llcccccc}
\toprule
Scale & Formulation & True Feas. & True $\mathrm{HV}_{3\mathrm{D}}$ & Max AEP & Min BoS & Min DEL & Min LCOE \\
 & & [\%] & [$\times 10^6$] & [GWh] & [M\$] & & [\$/MWh] \\
\midrule
\multirow{3}{*}{16T (240~MW)} & Fixed-Assumed (Predicted) & 100.0 (nom.) & --- & 1627.68 & 103.76 & 1.1837 & 53.50 \\
 & Fixed-Assumed (Floating Eval.) & 0.0 (100\% clash) & 0.000 & 1626.67 & 103.76 & 1.6181 & 53.53 \\
 & \textbf{\texttt{WakeX} Floating-Coupled} & \textbf{100.0 (0\% clash)} & \textbf{8.917} & 1624.98 & 107.24 & 1.6186 & \textbf{53.28} \\
\midrule
\multirow{3}{*}{64T (960~MW)} & Fixed-Assumed (Predicted) & 100.0 (nom.) & --- & 6125.42 & 430.19 & 1.4188 & 56.72 \\
 & Fixed-Assumed (Floating Eval.) & 0.0 (100\% clash) & 0.000 & 6140.48 & 430.19 & 1.8558 & 56.59 \\
 & \textbf{\texttt{WakeX} Floating-Coupled} & \textbf{100.0 (0\% clash)} & \textbf{77.094} & \textbf{6163.58} & 456.70 & \textbf{1.8433} & \textbf{56.46} \\
\bottomrule
\end{tabular}
\end{table}

\subsection{RL Operator Scheduling Ablation}
\label{subsec:rl_ablation}

\begin{figure}[pos=htbp]
    \centering
    \includegraphics[width=0.92\textwidth]{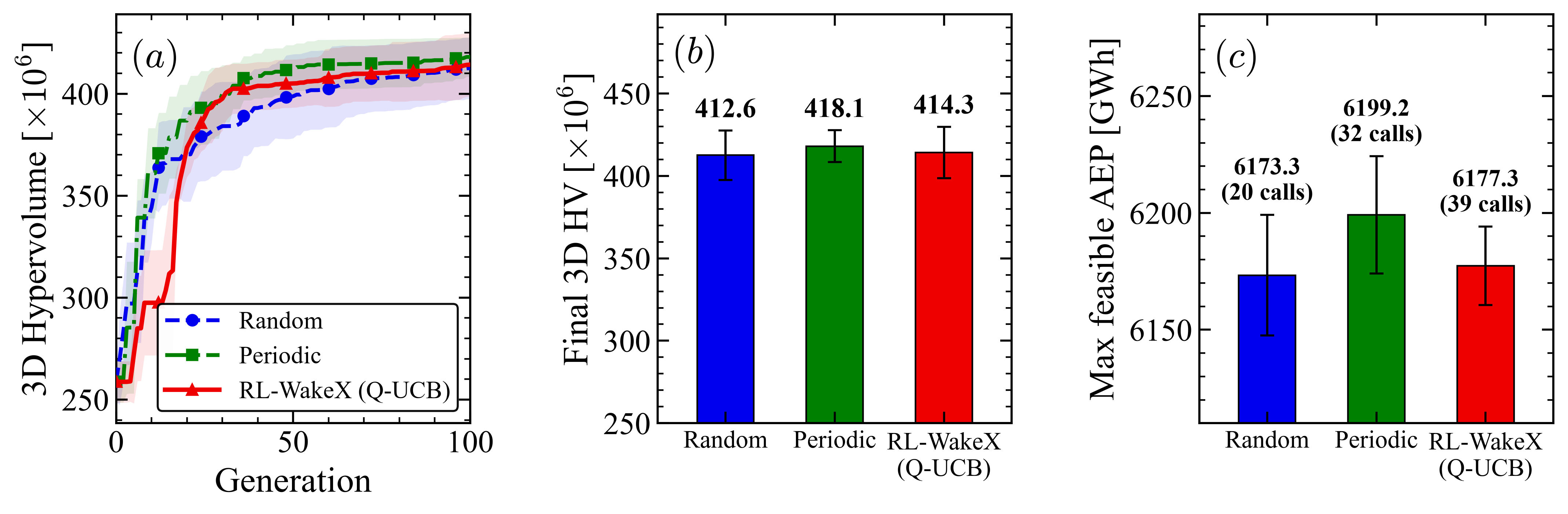}
    \caption{Controlled RL operator scheduling ablation on the 64-turbine IEA~15~MW FOWF: (a) 3D hypervolume convergence, (b) final 3D hypervolume comparison, and (c) maximum feasible AEP and gradient call allocation across random, periodic, and Q-learning and UCB schedulers.}
    \label{fig:rl_ablation}
\end{figure}

To isolate the contribution of the 12-state Q-learning and UCB scheduler from the underlying five-operator memetic pool, we run a controlled five-seed ablation on the 64-turbine IEA~15~MW farm ($P=128, G=100$, identical initial populations and reference points) comparing two non-adaptive hybrid baselines against RL-WakeX: uniform random operator selection (MOEA-Grad (Random)) and a deterministic rule-based schedule (MOEA-Grad (Periodic), invoking repair when feasibility $<80\%$ and gradient refinement every third generation). In Table~\ref{tab:rl_ablation}, Grad Calls denotes the number of generations out of $G=100$ in which the gradient-refinement operator is selected, and $p_{\mathrm{HV}}$ reports the one-sided paired Wilcoxon $p$-value comparing each non-adaptive scheduler against RL-WakeX in 3D hypervolume. As reported in Table~\ref{tab:rl_ablation} and Fig.~\ref{fig:rl_ablation}, all three hybrid schedules outperform standalone NSGA-II ($314.7 \times 10^6$) and Multi-Start Adam ($386.8 \times 10^6$) by wide margins, confirming that the primary performance leap originates from coupling evolutionary global search with GPU reverse-mode gradient refinement. Comparing the schedulers directly, RL-WakeX surpasses uniform random selection in mean 3D HV ($414.3$ vs.\ $412.6 \times 10^6$), spacing ($0.039$ vs.\ $0.043$), Max AEP ($6177.3$ vs.\ $6173.3~\mathrm{GWh}$), and Min LCOE ($56.16$ vs.\ $56.18~\mathrm{\$/MWh}$), while performing statistically comparably to the hand-tuned periodic rule ($418.1 \times 10^6$) with $33\%$ lower cross-seed variance on Max AEP ($\pm 16.8$ vs.\ $\pm 25.0~\mathrm{GWh}$) and Min LCOE ($\pm 0.15$ vs.\ $\pm 0.22~\mathrm{\$/MWh}$). Crucially, whereas a periodic schedule requires manual selection of the gradient cadence and feasibility threshold for each site and turbine count, closed-loop RL adapts operator allocation online without site-specific rule tuning.

\begin{table}[pos=htbp]
\centering
\caption{Controlled RL operator scheduling ablation on the 64-turbine IEA~15~MW FOWF ($P=128, G=100$).}
\label{tab:rl_ablation}
\scriptsize
\setlength{\tabcolsep}{2.5pt}
\begin{tabular}{lccccccccc}
\toprule
Scheduler & Grad & $\mathrm{HV}_{3\mathrm{D}}$ & $p_{\mathrm{HV}}$ & IGD & Spacing & Max AEP & Min DEL & Min LCOE & Time \\
 & Calls & [$\times 10^6$] & & ($\downarrow$) & ($\downarrow$) & [GWh] & ($\downarrow$) & [\$/MWh] & [s] \\
\midrule
MOEA-Grad (Random) & $20.0\!\pm\!2.6$ & $412.6\!\pm\!15.0$ & 0.2188 & $\mathbf{0.111\!\pm\!0.053}$ & $0.043\!\pm\!0.012$ & $6173.3\!\pm\!25.8$ & $1.759\!\pm\!0.011$ & $56.18\!\pm\!0.22$ & $80.0\!\pm\!3.8$ \\
MOEA-Grad (Periodic) & $32.4\!\pm\!0.5$ & $\mathbf{418.1\!\pm\!9.6}$ & 0.9062 & $0.112\!\pm\!0.059$ & $\mathbf{0.030\!\pm\!0.011}$ & $\mathbf{6199.2\!\pm\!25.0}$ & $\mathbf{1.749\!\pm\!0.012}$ & $\mathbf{55.98\!\pm\!0.22}$ & $94.7\!\pm\!0.7$ \\
\textbf{RL-WakeX (Q-UCB)} & $38.6\!\pm\!3.6$ & $414.3\!\pm\!15.6$ & --- & $0.127\!\pm\!0.051$ & $0.039\!\pm\!0.018$ & $6177.3\!\pm\!16.8$ & $1.761\!\pm\!0.010$ & $56.16\!\pm\!0.15$ & $95.8\!\pm\!6.3$ \\
\bottomrule
\end{tabular}
\end{table}

\FloatBarrier

\subsection{Independent External Verification of Optimized Pareto Fronts}
\label{subsec:external_verif}

\begin{figure}[pos=htbp]
    \centering
    \includegraphics[width=0.94\textwidth]{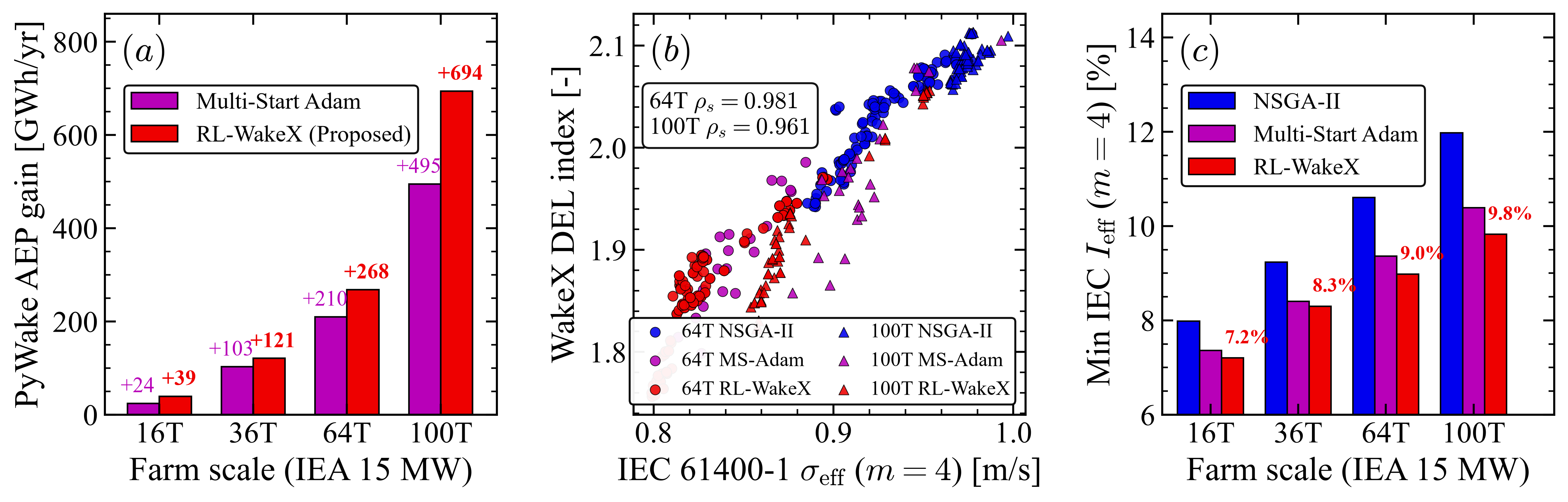}
    \caption{Independent verification of FOWF Pareto layouts (16 to 100 turbines) in PyWake: (a) PyWake-verified Max-AEP gain over NSGA-II, (b) \texttt{WakeX} floating DEL versus IEC~61400-1 Frandsen effective turbulence fatigue $\sigma_{\mathrm{eff}}$ ($m=4$) across 64T and 100T Pareto fronts ($\rho_s = 0.981$ and $0.961$), and (c) minimum IEC~61400-1 effective turbulence intensity $I_{\mathrm{eff}}$ across algorithms.}
    \label{fig:external_verif}
\end{figure}

To independently verify the optimized floating layouts and fatigue rankings outside \texttt{WakeX}, we cross-evaluated all 641 Pareto solutions from the representative run (random seed~42) of NSGA-II, Multi-Start Adam, and RL-WakeX across 16T to 100T using three external checks: (i) PyWake (Bastankhah--Gaussian wake deficit, sum-of-squares superposition, and the IEC~61400-1 Ed.~4 Frandsen effective turbulence model~\citep{frandsen2007turbulence}) for both AEP at converged floating rotor coordinates and standard effective turbulence fatigue ($I_{\mathrm{eff}}$ and $\sigma_{\mathrm{eff}} = I_{\mathrm{eff}} U_{\mathrm{eff}}$, aggregated via Palmgren--Miner $m=4$ and $m=10$), (ii) SciPy's minimum spanning tree routine for cable length, and (iii) independent pairwise clearance checks across all $N(N-1)/2$ turbine pairs. In Table~\ref{tab:external_verif}, \texttt{WakeX} AEP and PyWake AEP compare the maximum-AEP layout yield across both solvers, Diff reports their percentage discrepancy, IEC Min $I_{\mathrm{eff}}$ denotes the lowest farm-mean IEC~61400-1 effective turbulence intensity along each Pareto front, Spearman $\rho_s$ ($\sigma_{\mathrm{eff}}$) measures rank correlation between \texttt{WakeX} DEL and IEC~61400-1 fatigue $\sigma_{\mathrm{eff}}$ across all $n$ pooled Pareto layouts at each scale, Max MST Err records the maximum relative cable-length difference between GPU Prim MST and SciPy MST, and Min $d_{ij}$ gives the smallest pairwise turbine separation across all verified layouts. As shown in Table~\ref{tab:external_verif} and Fig.~\ref{fig:external_verif}a, RL-WakeX Gaussian AEP agrees with PyWake within $-0.60\%$ to $+0.17\%$ ($-0.12\%$ at 64T and $+0.17\%$ at 100T), confirming that the optimized floating layouts retain their predicted energy gains under an independent wake solver without overfitting. Moreover, independent PyWake evaluation preserves RL-WakeX's energy gains over both NSGA-II ($+39.3$, $+120.8$, $+268.2$, and $+694.3~\mathrm{GWh/yr}$ at 16T, 36T, 64T, and 100T) and Multi-Start Adam ($+15.1$, $+18.0$, $+58.3$, and $+199.6~\mathrm{GWh/yr}$).

For structural loading, the \texttt{WakeX} floating DEL index agrees closely in rank order with the independent IEC~61400-1 Frandsen effective turbulence fatigue metric $\sigma_{\mathrm{eff}}$ ($m=4$, Fig.~\ref{fig:external_verif}b), reaching Spearman rank correlations of $\rho_s = 0.9548$ (16T), $0.9818$ (36T), $0.9808$ (64T), and $0.9614$ (100T, all $p < 10^{-28}$). Minimizing the differentiable \texttt{WakeX} DEL index therefore consistently reduces turbulence-driven fatigue loads under the IEC~61400-1 standard. Across every scale, RL-WakeX strictly achieves the lowest independent IEC~61400-1 effective turbulence intensity (Fig.~\ref{fig:external_verif}c), reaching $7.202\%$, $8.298\%$, $8.981\%$, and $9.823\%$ compared with $7.984\%$, $9.233\%$, $10.605\%$, and $11.975\%$ for fair NSGA-II and $7.365\%$, $8.406\%$, $9.365\%$, and $10.390\%$ for Multi-Start Adam. Furthermore, changing the DEL W\"ohler slope from steel tower and mooring structures ($m=4$) to composite blades ($m=10$), or varying the wind-speed exponent ($0.20$ to $0.60$) and pitch-sensitivity coefficient ($0.75$ to $2.50$) in Eq.~\eqref{eq:del_inst} across the 64T and 100T fronts, preserves rank ordering with $\rho_s \ge 0.9936$. Finally, GPU Prim MST cable lengths match SciPy within $4.0 \times 10^{-7}$ relative error, and every layout satisfies $d_{ij} \ge 1200.0~\mathrm{m}$ with $0.0000~\mathrm{m}$ boundary violation.

\begin{table}[pos=htbp]
\centering
\caption{Independent post-optimization verification of representative-seed floating WFLO layouts (16T to 100T) using PyWake (Bastankhah--Gaussian wake and IEC~61400-1 Frandsen turbulence), SciPy MST, and independent pairwise clearance checks.}
\label{tab:external_verif}
\footnotesize
\setlength{\tabcolsep}{3.0pt}
\begin{tabular}{llccccccc}
\toprule
Scale & Algorithm & \texttt{WakeX} AEP & PyWake AEP & Diff & IEC Min $I_{\mathrm{eff}}$ & Spearman $\rho_s$ & Max MST Err & Min $d_{ij}$ \\
 & & [GWh] & [GWh] & [\%] & [\%] & ($\sigma_{\mathrm{eff}}$) & & [m] \\
\midrule
\multirow{3}{*}{16T} & NSGA-II & 1590.90 & 1595.47 & $-0.29$ & 7.984 & \multirow{3}{*}{0.9548 ($n=96$)} & $1.34\times 10^{-7}$ & 1204.0 \\
 & MS-Adam & 1613.59 & 1619.68 & $-0.38$ & 7.365 &  & $1.63\times 10^{-7}$ & 1201.0 \\
 & \textbf{RL-WakeX} & \textbf{1625.06} & \textbf{1634.80} & $-0.60$ & \textbf{7.202} &  & $1.30\times 10^{-7}$ & 1201.1 \\
\midrule
\multirow{3}{*}{36T} & NSGA-II & 3441.68 & 3444.45 & $-0.08$ & 9.233 & \multirow{3}{*}{0.9818 ($n=140$)} & $1.95\times 10^{-7}$ & 1200.2 \\
 & MS-Adam & 3536.42 & 3547.18 & $-0.30$ & 8.406 &  & $1.50\times 10^{-7}$ & 1204.9 \\
 & \textbf{RL-WakeX} & \textbf{3554.39} & \textbf{3565.22} & $-0.30$ & \textbf{8.298} &  & $2.23\times 10^{-7}$ & 1200.3 \\
\midrule
\multirow{3}{*}{64T} & NSGA-II & 5932.11 & 5890.68 & $+0.70$ & 10.605 & \multirow{3}{*}{0.9808 ($n=254$)} & $3.96\times 10^{-7}$ & 1200.6 \\
 & MS-Adam & 6107.49 & 6100.60 & $+0.11$ & 9.365 &  & $2.57\times 10^{-7}$ & 1200.6 \\
 & \textbf{RL-WakeX} & \textbf{6151.24} & \textbf{6158.86} & $-0.12$ & \textbf{8.981} &  & $3.17\times 10^{-7}$ & 1200.6 \\
\midrule
\multirow{3}{*}{100T} & NSGA-II & 8951.99 & 8802.71 & $+1.70$ & 11.975 & \multirow{3}{*}{0.9614 ($n=151$)} & $3.69\times 10^{-7}$ & 1200.0 \\
 & MS-Adam & 9342.11 & 9297.43 & $+0.48$ & 10.390 &  & $2.94\times 10^{-7}$ & 1202.5 \\
 & \textbf{RL-WakeX} & \textbf{9513.37} & \textbf{9497.05} & $+0.17$ & \textbf{9.823} &  & $2.68\times 10^{-7}$ & 1200.0 \\
\bottomrule
\end{tabular}
\end{table}

\FloatBarrier

\section*{Acknowledgement}
This work was supported by the National Natural Science Foundation of China (Nos.~52606283, 12202456), the Natural Science Foundation of Jiangsu Province, China (No.~BK20250336), and the China Postdoctoral Science Foundation (No.~2025M773143).

\section*{Declaration of competing interest}
The authors declare that they have no known competing financial interests or personal relationships that could have appeared to influence the work reported in this paper.

\section*{Data availability}
The \texttt{WakeX} source code, turbine configuration files, benchmark scripts, and optimization datasets generated in this study are available from the corresponding author upon reasonable request.

\printcredits

\bibliographystyle{elsarticle-num}
\bibliography{References}

\end{document}